\documentclass{article}
\usepackage{arxiv}

\usepackage{bm}
\usepackage{cite}
\usepackage{amsmath, amssymb, amsfonts}
\usepackage{graphicx}
\usepackage{textcomp}
\usepackage{xcolor}
\usepackage[T1]{fontenc}
\usepackage{flushend}
\usepackage{multirow}
\usepackage{multicol}
\usepackage{array}
\usepackage{hyperref}
\usepackage{booktabs}
\usepackage{algorithm}%
\usepackage{algorithmicx}%
\usepackage{algpseudocode}%
\usepackage{subcaption}
\usepackage[dvipsnames]{xcolor}
\usepackage{csquotes}
\usepackage[table]{xcolor} 
\usepackage{lineno}
\usepackage[range-phrase = --]{siunitx}    

\usepackage[utf8]{inputenc} 
\usepackage{url}            
\usepackage{nicefrac}       
\usepackage{microtype}      
\usepackage{natbib}
\usepackage{doi}

\title{Towards Lightweight Federated Distillation\\ via Post-Hoc Out-of-Distribution Detection}

\author{ Ahmed Mujtaba\\
	Embedded System Division \\
    Silicon Austria Labs \\
	Graz, Austria \\
	\texttt{ahmed.mujtaba@silicon-austria.com} \\
    \And
    Gleb Radchenko\\
	Embedded System Division \\
    Silicon Austria Labs \\
	Graz, Austria \\
	\texttt{gleb.radchenko@silicon-austria.com} \\
    \And
	Marc Masana \\
	Institute of Visual Computing \\
	Graz University of Technology \\ 
    Graz, Austria \\
	\texttt{mmasana@tugraz.at} \\
    \And
	Radu Prodan \\
	Department of Computer Science \\
	University of Innsbruck \\ 
    Innsbruck, Austria \\
	\texttt{radu.prodan@uibk.ac.at} \\
}

\date{}

\renewcommand{\headeright}{}
\renewcommand{\undertitle}{}
\renewcommand{\shorttitle}{This paper is under review in Nature Communications journal.}
\newcommand{\NA}{{\color{gray}N/A}}

\begin{document}
\maketitle

\begin{abstract}
Federated distillation enables collaborative learning across heterogeneous client models by exchanging soft labels on a shared proxy dataset. Advanced methods employ density-ratio estimators to learn each client's data distribution and filter out-of-distribution (OOD) proxy samples, adding a distribution-learning stage whose cost grows from linear to cubic with the number of samples, overloading resource-constrained edge platforms. We propose Fed-OOD, which applies post-hoc OOD detection to proxy data, removing the distribution-learning stage and reducing the filtering overhead by reusing each client's own outputs. Across model initialization regimes and extreme data and model heterogeneity, Fed-OOD achieves the highest performance in \num{14} of \num{20} settings compared to baseline methods, while on-device profiling on an NVIDIA Jetson AGX Orin shows Fed-OOD filtering  consumes substantially fewer computational resources than density-ratio estimators. Overall, our results demonstrate that Fed-OOD is a lightweight framework suitable for edge platforms and maintains competitive distillation performance across heterogeneous edge environments.
\end{abstract}


\begin{figure*}[t]
    \centering
    \begin{subfigure}[b]{0.39\textwidth}
        \centering
        \includegraphics[trim=0 5cm 22cm 0,clip, width=\textwidth]{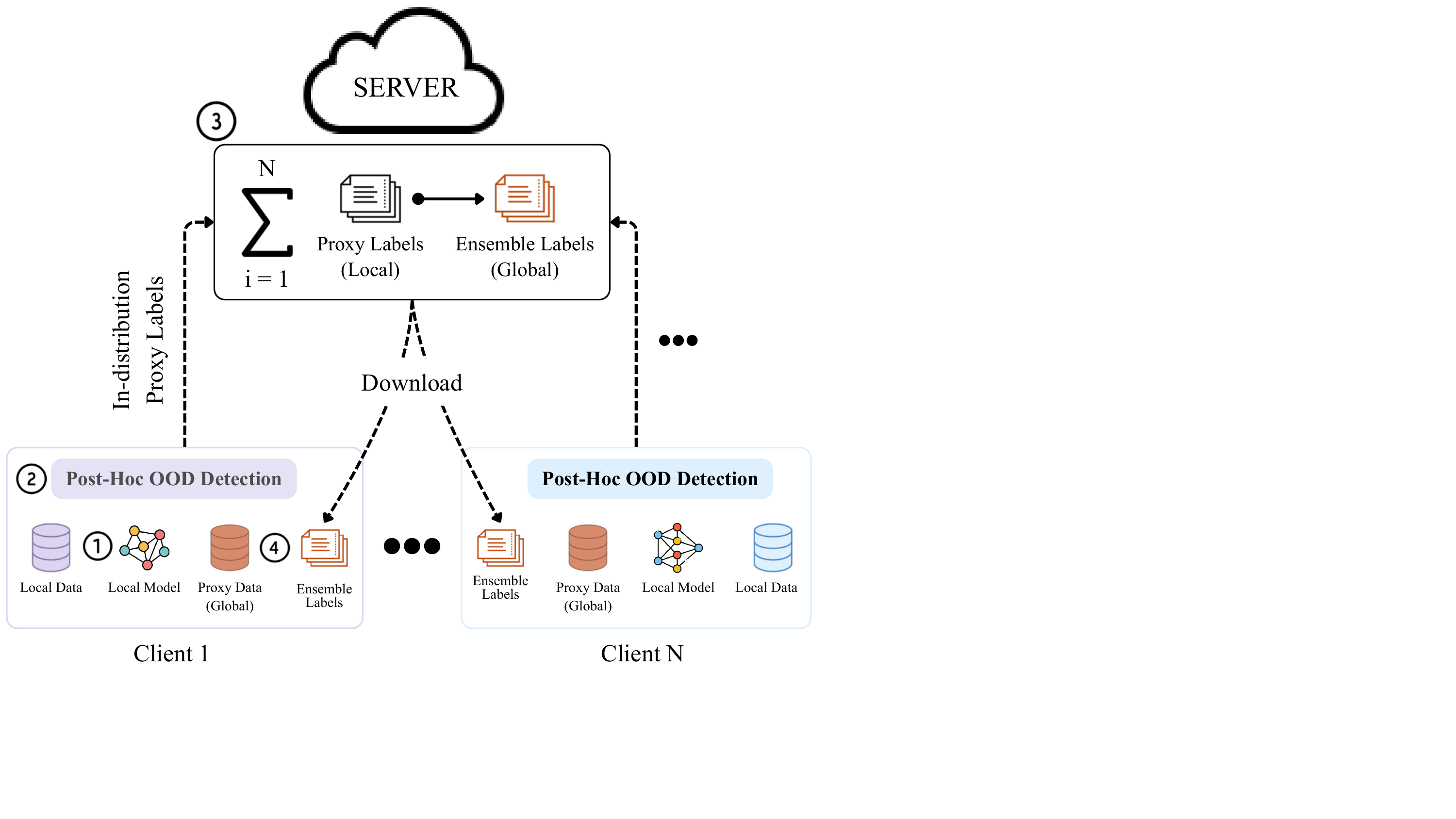}
        \caption{Global View}
    \end{subfigure}
    \hfill
    \begin{subfigure}[b]{0.59\textwidth}
        \centering
        \includegraphics[trim=0 2cm 2cm 0,clip, width=\textwidth]{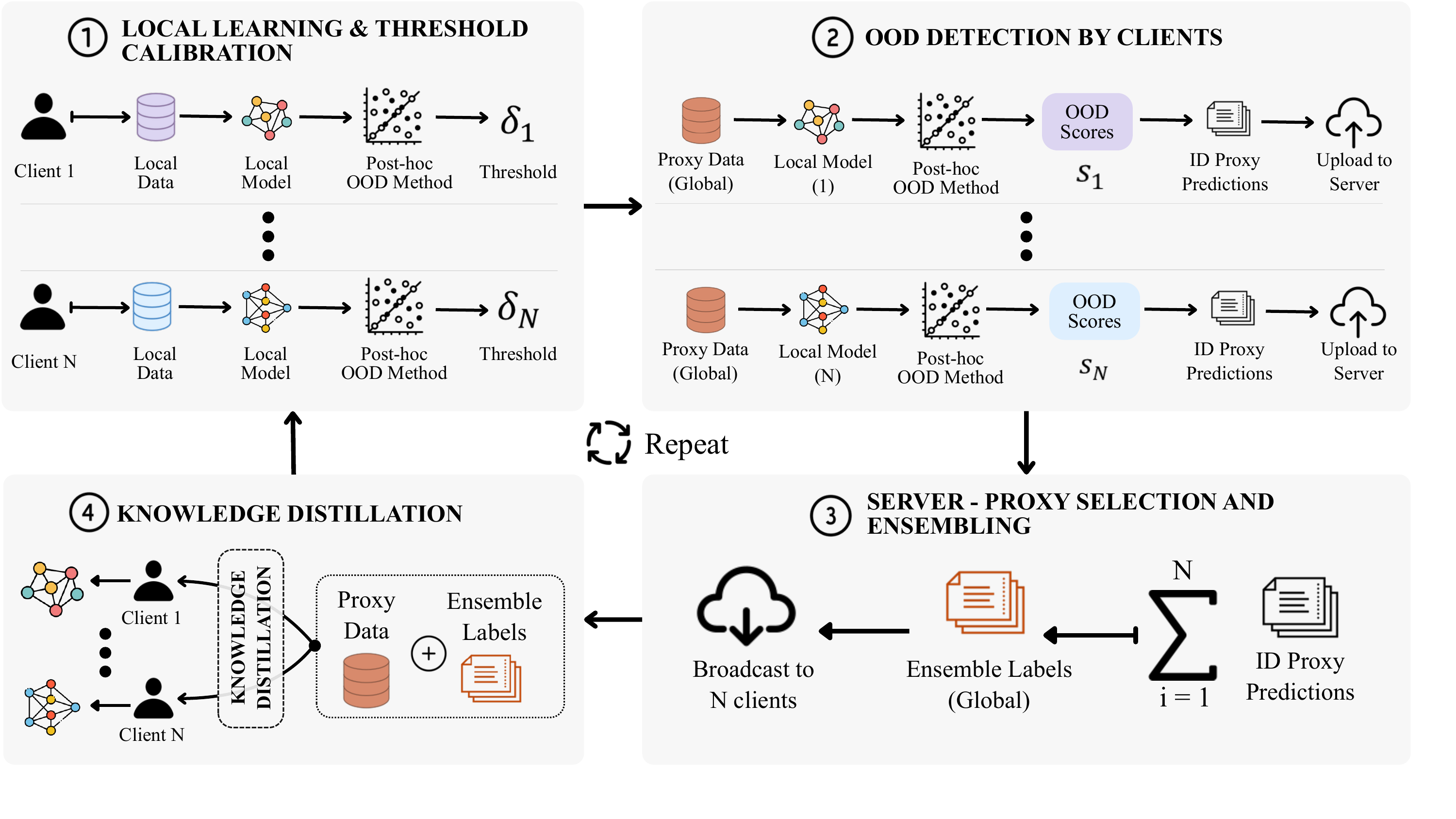}
        \caption{Detailed View}
    \end{subfigure}
    \caption{\textbf{An illustration of the Fed-OOD framework} for collaborative learning among clients without a global teacher model on the server, depicting both global and detailed perspectives. Each \enquote{$i$} client (1) trains its model and calibrates an in-distribution threshold ($\delta_i$) on local data based on the chosen post-hoc OOD method, and (2) performs inference on proxy data to filter ($s_i \geq \delta_i$) and send in-distribution proxy predictions to the server. (3) The server aggregates all proxy predictions to construct the \enquote{ensemble labels}, which are broadcast back to all clients. (4) Each client distills knowledge into their local models using ensemble labels. This cycle repeats until convergence, where model weights never leave clients' devices.}
    \label{fig:fed_ood}
\end{figure*}

\section{Introduction}
Users generate millions of data samples every day using edge devices, which machine learning~(ML) models can learn from to support intelligent decisions and improve user experience~\cite{deng2020edge, jouini2024survey, zhang2025novel}. Federated learning~(FL) enables collaborative learning without directly sharing raw data by exchanging model updates among distributed clients~\cite{mcmahan2017communication, tao2023collaborative, qi2023differentially, kuo2025distributed, truong2025categorical}. However, standard FL faces several challenges in real-world deployment. Parameter aggregation generally requires the same model architectures across clients that do not share the same computational resources; communication overhead scales with model size; performance degrades under non-independent and identically distributed~(non-IID) data; and shared model parameters remain vulnerable to white-box privacy attacks~\cite{GMI}. These limitations are further exacerbated on resource-constrained edge platforms~\cite{mujtaba2022mlops}. Federated distillation~(FD) offers an alternative by exchanging softmax probabilities as knowledge without a global teacher model on the server~\cite{qin2024knowledge}. Clients send softmax predictions on shared unlabeled proxy data to the server, where the server aggregates them into ensemble labels and shares them back with clients. The ensembled labels act as a teacher, and each client distills knowledge from them into its local model~\cite{FedMD}. Therefore, FD naturally supports model heterogeneity and significantly reduces the communication cost associated with parameter exchange~\cite{fedadas}. 

FedMD~\cite{FedMD} established the canonical data-based FD protocol by aggregating client predictions on proxy samples without assessing clients' competence on those samples. DS-FL~\cite{DS-FL} proposed entropy-reduction aggregation to sharpen uncertain ensemble predictions under non-IID data. Although these methods improved the distillation quality, they do not determine whether an individual client's prediction should contribute to a given proxy sample. Related approaches subsequently considered proxy reliability from different perspectives. Fed-DFA~\cite{feddfa} prioritizes informative samples near local decision boundaries using adversarial perturbations, DPS-FD~\cite{dpsfd} performs domain-aware proxy selection based on representation similarity, and UWA~\cite{whototrust2026} models the likelihood of client predictions to down-weight atypical knowledge. Nevertheless, the fundamental issue in FD remains unanswered; \emph{proxy samples that fall out-of-distribution (OOD) with respect to a client’s in-distribution (ID) local data are predicted with overconfidence and add noise to the server's ensemble labels~\cite{nguyen2015deep}.} Selective-FD~\cite{shao2024selective} employs KuLSIF-DRE~\cite{KulSIF}, which first learns the client's data distribution using auxiliary samples and subsequently estimates the density ratio of proxy samples to identify ID samples for server-side aggregation. EdgeFD~\cite{edgefd} removes the need for auxiliary data by learning a K-Means representation of the client's local data distribution and classifying proxy samples as ID or OOD according to their distances from the learned centroids. Although Selective-FD and EdgeFD substantially improve the reliability of knowledge transfer, their DRE-based mechanisms introduce several limitations for resource-constrained edge deployment. KuLSIF-DRE scales cubically with the size $m$ of its auxiliary set, $\mathcal{O}\left(m^3\right)$, whereas KMeans-DRE scales linearly with the number of local samples $n$, $\mathcal{O}(n)$. Both approaches require an explicit representation of the client's local data distribution and may additionally rely on feature extraction to obtain a sufficiently discriminative latent representation when inter-class similarity is high~\cite{edgefd,shao2024selective}. Moreover, their filtering decisions are based on a static density model of the client's local data distribution rather than directly on the client's evolving decision boundary. This distinction becomes particularly relevant in dynamic edge environments, where both the model decision boundary and the underlying data distribution may drift over time~\cite{mujtaba2022mlops}. These limitations motivate a lightweight mechanism that assesses proxy-sample reliability directly from the current client model and lead to two key research questions: (i) can DRE-based filtering be replaced by lightweight OOD detection while retaining or improving FD performance under heterogeneous data distributions, and (ii) can such an approach reduce the additional computational burden associated with proxy-data filtering on resource-constrained edge devices?

To address these questions, we introduce \emph{Fed-OOD}, a lightweight FD framework that fundamentally reformulates how client competence on proxy data is estimated. Rather than explicitly learning a separate representation of each client's data distribution, Fed-OOD couples proxy filtering directly to the client's evolving classifier using three baseline post-hoc OOD detection methods: Maximum Softmax Probability (MSP)~\cite{hendrycks2016baseline}, Energy-based OOD (EBO)~\cite{liu2020energy}, and Rectified Activation (ReAct)~\cite{sun2021react}. At each communication round, each client trains locally, calibrates an ID threshold on its local data, and then applies the same scoring mechanism to filter OOD proxy samples, as illustrated in Figure~\ref{fig:fed_ood}. This eliminates the need for a separate density estimator, auxiliary data, and an additional feature extractor to learn the clients' local distribution. Consequently, the OOD filtering cost is reduced to $\mathcal{O}(K)$ per proxy sample. Importantly, this reduction in computational cost does not come at the expense of distillation performance: Fed-OOD achieves the highest Top-1 accuracy in 14 of the 20 evaluated data distribution configurations while exhibiting substantially lower computation and learning-stage memory than DRE-based alternatives~\cite{KulSIF,edgefd}. Beyond efficiency, our systematic evaluation across five benchmark datasets~\cite{mnist,fashionmnist,cifar10,svhn,imagenette}, multiple levels of non-IID data heterogeneity, and various model-initialization regimes reveals how data heterogeneity, representation learning, and OOD filtering jointly govern the success or failure of federated distillation. Additionally, our profiling of Fed-OOD on NVIDIA Jetson AGX Orin reveals the calibration of its ID threshold is \numrange{20}{130}$\times$ faster than KMeans-DRE and over \num{3500}$\times$ faster than KuLSIF-DRE, and filters proxy samples \numrange{8}{44}$\times$ and \numrange{4900}{69000}$\times$ faster, respectively, while requiring at most \qty{1.11}{\mega\byte} of memory. Unlike KuLSIF-DRE, whose \qtyrange{3.1}{12.3}{\giga\byte} footprint exceeds that of the smallest Jetson modules at the evaluated proxy batch size, Fed-OOD remains deployable across the entire Jetson family.

\begin{table*}[t]
\centering
\caption{Heterogeneous ML architectures deployed across 10 federated clients for each experimental setup.}
\label{tab:client_architectures}

(a) MNIST and FashionMNIST: architectures without pretrained backbones (\texttt{scratch}).
\resizebox{\textwidth}{!}{%
\begin{tabular}{@{}cccccccccc@{}}
\toprule
\emph{Client 1} & 
\emph{Client 2} & 
\emph{Client 3} & 
\emph{Client 4} & 
\emph{Client 5} & 
\emph{Client 6} & 
\emph{Client 7} & 
\emph{Client 8} & 
\emph{Client 9} & 
\emph{Client 10} \\ 
\midrule

\begin{tabular}[c]{@{}c@{}}
Conv2d(1, 10, 5)\\ 
Conv2d(10, 20, 5)\\ 
Linear(320, 50)\\ 
Linear(50, 10)
\end{tabular} &

\begin{tabular}[c]{@{}c@{}}
Conv2d(1, 16, 3)\\ 
Conv2d(16, 32, 3)\\ 
Conv2d(32, 64, 3)\\ 
Linear(576, 50)\\ 
Linear(50, 10)
\end{tabular} &

\begin{tabular}[c]{@{}c@{}}
Conv2d(1, 10, 5)\\ 
Conv2d(10, 20, 5)\\ 
Linear(320, 50)\\ 
Linear(50, 10)
\end{tabular} &

\begin{tabular}[c]{@{}c@{}}
Conv2d(1, 12, 3)\\ 
Conv2d(12, 24, 3)\\ 
Conv2d(24, 48, 3)\\ 
Linear(432, 100)\\ 
Linear(100, 50)\\ 
Linear(50, 10)
\end{tabular} &

\begin{tabular}[c]{@{}c@{}}
Conv2d(1, 8, 5)\\ 
Conv2d(8, 16, 5)\\ 
Linear(256, 100)\\ 
Linear(100, 50)\\ 
Linear(50, 10)
\end{tabular} &

\begin{tabular}[c]{@{}c@{}}
Conv2d(1, 6, 7)\\ 
Conv2d(6, 12, 5)\\ 
Linear(108, 50)\\ 
Linear(50, 10)
\end{tabular} &

\begin{tabular}[c]{@{}c@{}}
Conv2d(1, 32, 3)\\ 
Conv2d(32, 64, 3)\\ 
Linear(50176, 50)\\ 
Linear(50, 10)
\end{tabular} &

\begin{tabular}[c]{@{}c@{}}
Conv2d(1, 20, 5)\\ 
Conv2d(20, 30, 5)\\ 
Linear(480, 50)\\ 
Linear(50, 10)
\end{tabular} &

\begin{tabular}[c]{@{}c@{}}
Conv2d(1, 8, 5)\\ 
Conv2d(8, 16, 5)\\ 
Linear(256, 64)\\ 
Linear(64, 32)\\ 
Linear(32, 10)
\end{tabular} &

\begin{tabular}[c]{@{}c@{}}
Conv2d(1, 16, 3)\\ 
Conv2d(16, 32, 3)\\ 
Conv2d(32, 64, 3)\\ 
Linear(64, 100)\\ 
Linear(100, 10)
\end{tabular} \\

\bottomrule
\end{tabular}}
\vspace{0.1em}

(b) CIFAR-10 and SVHN: architectures without pretrained backbones (\texttt{scratch}).
\resizebox{\textwidth}{!}{%
\begin{tabular}{@{}cccccccccc@{}}
\toprule
\emph{Client 1} & 
\emph{Client 2} & 
\emph{Client 3} & 
\emph{Client 4} & 
\emph{Client 5} & 
\emph{Client 6} & 
\emph{Client 7} & 
\emph{Client 8} & 
\emph{Client 9} & 
\emph{Client 10} \\ 
\midrule

\begin{tabular}[c]{@{}c@{}}
\multirow{3}{*}{
\(\left[
\begin{array}{c}
\!\!\text{Conv2d($\cdot$, 64, 3)}\!\!\\[-.1em]
\text{BatchNorm2d(64)}
\end{array}
\right]\times2\)}\\ \\ \\

\multirow{3}{*}{
\(\left[
\begin{array}{c}
\!\!\text{Conv2d($\cdot$, 128, 3)}\!\!\\[-.1em]
\text{BatchNorm2d(128)}
\end{array}
\right]\times2\)}\\ \\ \\

\multirow{3}{*}{
\(\left[
\begin{array}{c}
\!\!\text{Conv2d($\cdot$, 256, 3)}\!\!\\[-.1em]
\text{BatchNorm2d(256)}
\end{array}
\right]\times3\)}\\ \\ \\

Conv2d(128, 256, 1)\\

\multirow{3}{*}{
\(\left[
\begin{array}{c}
\!\!\text{Conv2d($\cdot$, 512, 3)}\!\!\\[-.1em]
\text{BatchNorm2d(512)}
\end{array}
\right]\times3\)}\\ \\ \\

Linear(2048, 1024)\\
Linear(1024, 512)\\
Linear(512, 10)
\end{tabular} &

\begin{tabular}[c]{@{}c@{}}
Conv2d(3, 64, 3)\\
BatchNorm2d(64)\\
Conv2d(64, 128, 3)\\
BatchNorm2d(128)\\
Conv2d(128, 128, 3)\\
BatchNorm2d(128)\\
Conv2d(128, 256, 3)\\
BatchNorm2d(256)\\
Conv2d(128, 256, 1)\\
Conv2d(256, 512, 3)\\
BatchNorm2d(512)\\
Linear(2048, 1024)\\
Linear(1024, 512)\\
Linear(512, 10)
\end{tabular} &

\begin{tabular}[c]{@{}c@{}}
Conv2d(3, 64, 5)\\
BatchNorm2d(64)\\
Conv2d(64, 128, 5)\\
BatchNorm2d(128)\\
Conv2d(128, 256, 3)\\
BatchNorm2d(256)\\
Linear(16384, 1024)\\
Linear(1024, 512)\\
Linear(512, 10)
\end{tabular} &

\begin{tabular}[c]{@{}c@{}}
Conv2d(3, 64, 5)\\
BatchNorm2d(64)\\
Conv2d(64, 128, 5)\\
BatchNorm2d(128)\\
Conv2d(128, 256, 3)\\
BatchNorm2d(256)\\
Conv2d(256, 512, 3)\\
BatchNorm2d(512)\\
Linear(32768, 512)\\
Linear(512, 10)
\end{tabular} &

\begin{tabular}[c]{@{}c@{}}
Conv2d(3, 32, 3)\\
BatchNorm2d(32)\\
Conv2d(32, 64, 3)\\
BatchNorm2d(64)\\
Conv2d(64, 128, 3)\\
BatchNorm2d(128)\\
Conv2d(128, 128, 3)\\
BatchNorm2d(128)\\
Linear(8192, 512)\\
Linear(512, 10)
\end{tabular} &

\begin{tabular}[c]{@{}c@{}}
Conv2d(3, 32, 3)\\
BatchNorm2d(32)\\
Conv2d(32, 64, 3)\\
BatchNorm2d(64)\\
Conv2d(64, 128, 3)\\
BatchNorm2d(128)\\
Conv2d(64, 128, 1)\\
Conv2d(128, 256, 3)\\
BatchNorm2d(256)\\
Linear(4096, 512)\\
Linear(512, 10)
\end{tabular} &

\begin{tabular}[c]{@{}c@{}}
Conv2d(3, 32, 5)\\
BatchNorm2d(32)\\
Conv2d(32, 64, 5)\\
BatchNorm2d(64)\\
Conv2d(64, 128, 3)\\
BatchNorm2d(128)\\
Conv2d(128, 256, 3)\\
BatchNorm2d(256)\\
Linear(16384, 1024)\\
Linear(1024, 256)\\
Linear(256, 10)
\end{tabular} &

\begin{tabular}[c]{@{}c@{}}
Conv2d(3, 32, 3)\\
BatchNorm2d(32)\\
Conv2d(32, 64, 3)\\
BatchNorm2d(64)\\
Conv2d(64, 128, 3)\\
BatchNorm2d(128)\\
Conv2d(64, 128, 1)\\
Linear(8192, 512)\\
Linear(512, 10)
\end{tabular} &

\begin{tabular}[c]{@{}c@{}}
Conv2d(3, 64, 3)\\
BatchNorm2d(64)\\
Conv2d(64, 128, 3)\\
BatchNorm2d(128)\\
Conv2d(128, 128, 3)\\
BatchNorm2d(128)\\
Linear(8192, 512)\\
Linear(512, 256)\\
Linear(256, 10)
\end{tabular} &

\begin{tabular}[c]{@{}c@{}}
Conv2d(3, 64, 3)\\
BatchNorm2d(64)\\
Conv2d(64, 128, 3)\\
BatchNorm2d(128)\\
Conv2d(128, 256, 3)\\
BatchNorm2d(256)\\
Linear(16384, 1024)\\
Linear(1024, 10)
\end{tabular} \\

\bottomrule
\end{tabular}}
\vspace{0.1em}

(c) CIFAR-10, SVHN, and Imagenette: architectures with ImageNet-1K pretrained backbones, frozen (\texttt{FZ}) and finetuned (\texttt{FT}).
\resizebox{\textwidth}{!}{%
\begin{tabular}{@{}cccccccccc@{}}
\toprule
\emph{Client 1} &
\emph{Client 2} &
\emph{Client 3} &
\emph{Client 4} &
\emph{Client 5} &
\emph{Client 6} &
\emph{Client 7} &
\emph{Client 8} &
\emph{Client 9} &
\emph{Client 10} \\ 
\midrule

\begin{tabular}[c]{@{}c@{}}
ResNet$^\ast$-18\\
Linear(512, 128)\\
ReLU\\
Linear(128, 64)\\
ReLU\\
Linear(64, 10)
\end{tabular} &

\begin{tabular}[c]{@{}c@{}}
ResNet$^\ast$-18\\
Linear(512, 128)\\
ReLU\\
Linear(128, 64)\\
ReLU\\
Linear(64, 10)
\end{tabular} &

\begin{tabular}[c]{@{}c@{}}
ResNet$^\ast$-18\\
Linear(512, 256)\\
ReLU\\
Linear(256, 10)
\end{tabular} &

\begin{tabular}[c]{@{}c@{}}
ResNet$^\ast$-18\\
Linear(512, 256)\\
ReLU\\
Linear(256, 10)
\end{tabular} &

\begin{tabular}[c]{@{}c@{}}
ResNet$^\ast$-34\\
Linear(512, 128)\\
ReLU\\
Linear(128, 64)\\
ReLU\\
Linear(64, 10)
\end{tabular} &

\begin{tabular}[c]{@{}c@{}}
ResNet$^\ast$-34\\
Linear(512, 128)\\
ReLU\\
Linear(128, 64)\\
ReLU\\
Linear(64, 10)
\end{tabular} &

\begin{tabular}[c]{@{}c@{}}
ResNet$^\ast$-34\\
Linear(512, 256)\\
ReLU\\
Linear(256, 10)
\end{tabular} &

\begin{tabular}[c]{@{}c@{}}
ResNet$^\ast$-34\\
Linear(512, 256)\\
ReLU\\
Linear(256, 10)
\end{tabular} &

\begin{tabular}[c]{@{}c@{}}
ResNet$^\ast$-50\\
Linear(2048, 256)\\
ReLU\\
Linear(256, 10)
\end{tabular} &

\begin{tabular}[c]{@{}c@{}}
ResNet$^\ast$-50\\
Linear(2048, 256)\\
ReLU\\
Linear(256, 10)
\end{tabular} \\

\bottomrule
\end{tabular}}

\end{table*}

\begin{figure*}[t]
    \centering

    \begin{subfigure}[b]{0.24\textwidth}
        \centering
        \includegraphics[width=\linewidth]{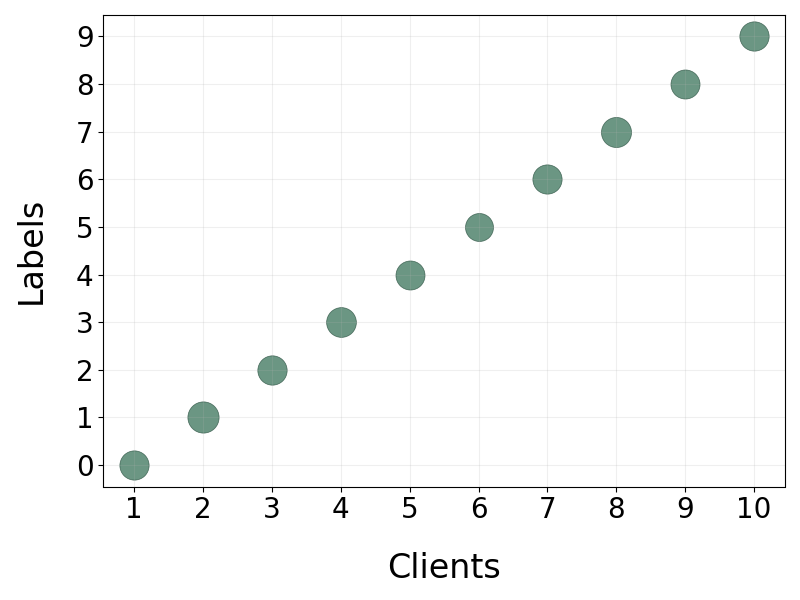}
        \caption{Strict non-IID\\($\alpha \approx 0$)}
        \label{subfig:dist_alpha_0}
    \end{subfigure}
    \hfill
    \begin{subfigure}[b]{0.24\textwidth}
        \centering
        \includegraphics[width=\linewidth]{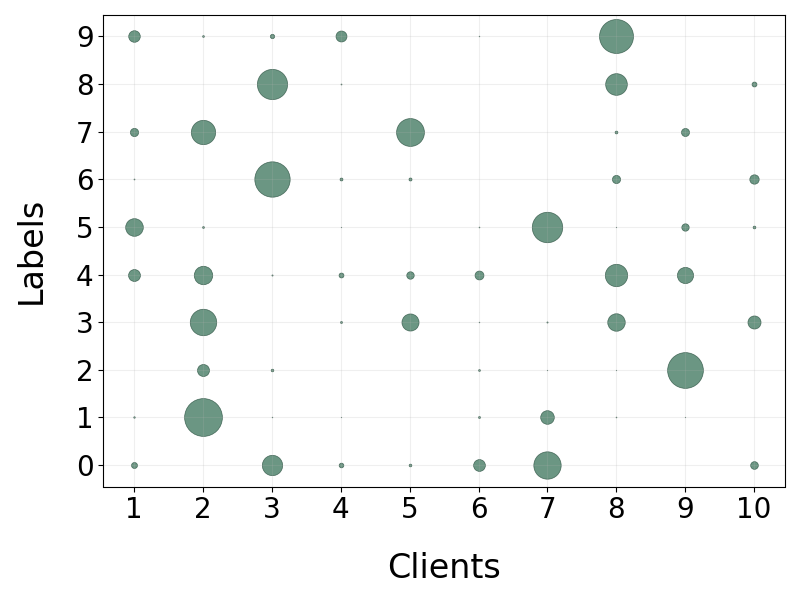}
        \caption{Strong non-IID\\($\alpha = 0.1$)}
        \label{subfig:dist_alpha_01}
    \end{subfigure}
    \hfill
    \begin{subfigure}[b]{0.24\textwidth}
        \centering
        \includegraphics[width=\linewidth]{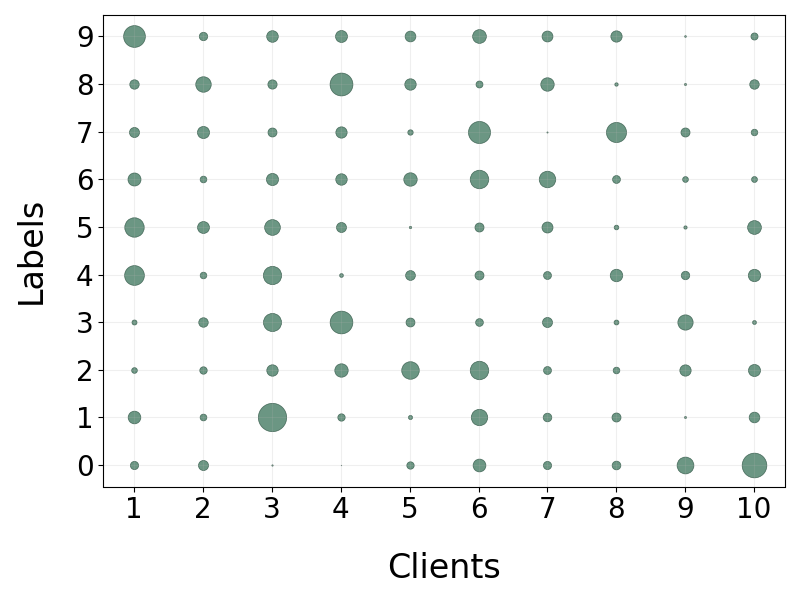}
        \caption{Weak non-IID\\($\alpha = 1.0$)}
        \label{subfig:dist_alpha_1}
    \end{subfigure}
    \hfill
    \begin{subfigure}[b]{0.24\textwidth}
        \centering
        \includegraphics[width=\linewidth]{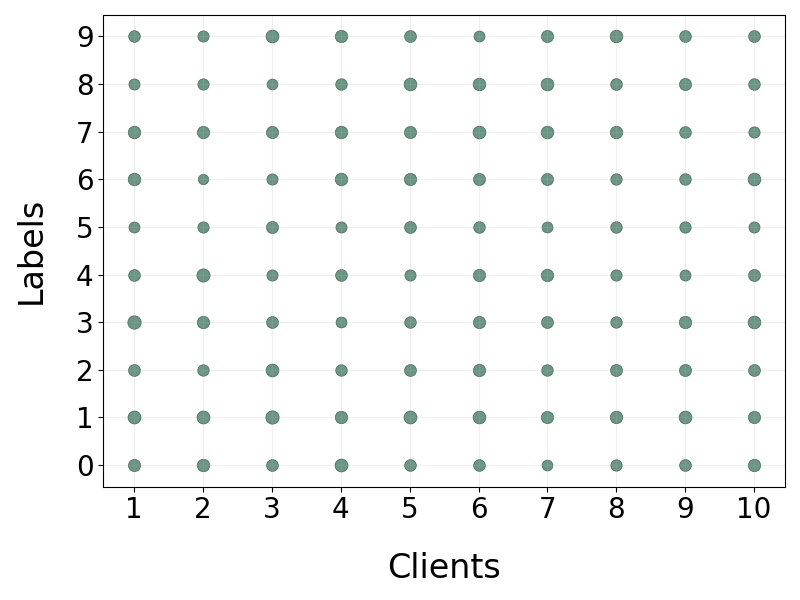}
        \caption{Near-IID\\($\alpha = 100$)}
        \label{subfig:dist_alpha_100}
    \end{subfigure}

    \caption{An illustration of various levels of data heterogeneity using the Dirichlet ($\alpha$) parameter.}
    \label{fig:dirichlet_distributions}
\end{figure*}

\section{Results}
\label{sec:experiments}
We conducted extensive experiments on several image classification datasets: MNIST~\cite{mnist}, FashionMNIST~\cite{fashionmnist}, CIFAR-10~\cite{cifar10}, SVHN~\cite{svhn}, and ImageNette~\cite{imagenette}. We deployed three model-training regimes: from scratch, using an ImageNet-1K pretrained backbone with frozen weights (\texttt{FZ}), and fine-tuning the pretrained backbone (\texttt{FT}). We evaluate the pretrained regimes on the three-channel datasets CIFAR-10, SVHN, and Imagenette, whereas MNIST and FashionMNIST initialize models from \texttt{scratch}. The federated setup involves \num{10} clients with heterogeneous ML architectures (Table \ref{tab:client_architectures}). For \(R=5000\) communication rounds, each client performs \(E_{\text{local}}=5\) SGD update steps on sampled local mini-batches, followed by \(E_{\text{distill}}=6\) SGD update steps on the selected proxy mini-batch for knowledge distillation. During each round, the server selects \num{512} random indices (\(\mathcal{I}_t\)) from the public dataset (\(\mathcal{D}_{\text{pub}}\)) for distillation. We set the learning rate to \num{0.1} for MNIST and FashionMNIST, and \num{0.01} for CIFAR-10, SVHN, and Imagenette. To simulate heterogeneous client data, we partition each class label independently across the $10$ clients by drawing per-class allocation proportions from a symmetric Dirichlet distribution, $\boldsymbol{\pi}_k \sim \text{Dir}(\alpha \cdot \mathbf{1}_N)$, where $\boldsymbol{\pi}_k \in \Delta^{N-1}$ gives the fraction of class-$k$ samples assigned to each client and $\alpha$ controls the degree of imbalance. A small $\alpha$ concentrates a class's samples onto few clients, whereas $\alpha \rightarrow \infty$ yields near-uniform allocation. We also instantiated a strict non-IID distribution ($\alpha \approx 0$) in which each client possesses data samples from unique output labels that do not overlap with those of other clients. Figure~\ref{fig:dirichlet_distributions} shows the resulting data distributions across clients. For proxy-data construction, we follow a common practice in federated distillation studies~\cite{FedMD, FedED, DS-FL, fedaux, sattler22, bistritz2020distributed, edgefd, shao2024selective, fedadas}, in which a randomly selected 20\% subset of each client's local data forms the shared proxy dataset. Prior work has shown that increasing the proxy-data fraction from 20\% to 80\% yields only marginal performance gains~\cite{edgefd}, whereas random sampling remains competitive with more sophisticated \emph{coreset selection} strategies~\cite{guo2022deepcore}. Fed-OOD is evaluated against seven SoTA FD methods where ($\dagger$) marks our reproduced results: $^\dagger$Independent Learning (IndLearn) reports the average test accuracy across clients when each of them train individually on their local data; $^\dagger$FedMD\cite{FedMD} is the baseline FD method; FedED~\cite{FedED} and DS‑FL~\cite{DS-FL} are two advanced FD methods that employ proxy data to transfer knowledge; FKD~\cite{FKD} and PLS~\cite{PLS} are data-free FD methods that share class-wise average predictions among clients; $^\dagger$Selective‑FD~\cite{shao2024selective} and $^\dagger$EdgeFD~\cite{edgefd} utilize DRE techniques to send ID proxy logits to the server by employing KuLSIF~\cite{KulSIF} and KMeans-DRE~\cite{edgefd}, respectively.

\begin{table*}[t]
\centering
\caption{\textbf{Global test accuracy/F1-score} of Fed-OOD compared with existing SoTA methods on five image classification datasets under different non-IID settings. Best results are highlighted in bold.}
\label{tab:sota_comparison}
\begin{tabular}{@{}lccccc@{}}
\toprule
\emph{Strict Non-IID ($\alpha \approx 0$)} & \emph{MNIST} & \emph{FashionMNIST} & \emph{CIFAR-10} & \emph{SVHN} & \emph{Imagenette} \\ \midrule
IndLearn                & 10.00 / 1.82 & 10.00 / 1.82 & 10.00 / 1.82 & 10.00 / 1.82 & 10.34 / 2.76 \\
FedMD (2019)~\cite{FedMD}      & 97.26 / 97.25 & 75.99 / 73.37 & 11.66 / 3.22 & 14.35 / 7.03 & 65.72 / 56.87 \\ 
FedED (2020)~\cite{FedED}      & 11.92 / \NA & 12.52 / \NA & 12.04 / \NA & \NA & \NA \\ 
DS-FL (2021)~\cite{DS-FL}      & 35.25 / \NA & 35.98 / \NA & 12.07 / \NA & \NA & \NA \\ 
FKD (2022)~\cite{FKD}          & 10.00 / \NA & 10.00 / \NA & 10.00 / \NA & \NA & \NA \\ 
PLS (2022)~\cite{PLS}          & 10.00 / \NA & 10.00 / \NA & 10.00 / \NA & \NA & \NA \\ 
Selective-FD (2024)~\cite{shao2024selective} & 93.29 / 93.00 & 79.83 / 80.00 & 32.20 / 29.00 & 58.49 / 60.00 & 96.71 / 97.00 \\ 
EdgeFD (2025)~\cite{edgefd} & 97.69 / 98.00 & 86.45 / 86.00 & \textbf{63.09 / 63.00} & \textbf{85.12 / 85.00} & \textbf{96.98 / 97.00} \\ 
\textbf{Fed-OOD (Ours)} & \textbf{98.50 / 99.00} & \textbf{86.89 / 87.00} & 28.13 / 28.00 & 66.64 / 65.00 & 95.63 / 96.00 \\ \midrule 
\emph{Strong Non-IID ($\alpha = 0.1$)} & \emph{MNIST} & \emph{FashionMNIST} & \emph{CIFAR-10} & \emph{SVHN} & \emph{Imagenette} \\ \midrule
IndLearn                                      & 45.02 / 33.84 & 45.16 / 34.56 & 33.22 / 21.57 & 39.58 / 29.73 & 47.36 / 36.42 \\
FedMD (2019)~\cite{FedMD}                     & 98.55 / 98.55 & 82.85 / 81.62 & 30.13 / 21.80 & 84.79 / 84.91 & \textbf{98.33 / 98.33} \\ 
Selective-FD (2024)~\cite{shao2024selective}  & 97.93 /98.00 & 83.01 / 83.00 & 59.8 / 59.00 & 81.15 / 81.00 & 97.91 / 98.00 \\ 
EdgeFD (2025)~\cite{edgefd}                   & 98.53 / 99.00 & 82.94 / 82.00 & 57.16 / 56.00 & 81.27 / 81.00 & 96.90 / 97.00 \\ 
\textbf{Fed-OOD (Ours)}                       & \textbf{98.58 / 99.00} & \textbf{87.20 / 87.00} & \textbf{64.22 / 64.00} & \textbf{88.57 / 89.00} & 97.80 / 98.00 \\ \midrule 
\emph{Weak Non-IID ($\alpha = 1.0$)} & \emph{MNIST} & \emph{FashionMNIST} & \emph{CIFAR-10} & \emph{SVHN} & \emph{Imagenette} \\ \midrule
IndLearn                                     & 93.35 / 92.70 & 80.05 / 79.11 & 63.07 / 60.62 & 78.57 / 77.12 & 94.59 / 93.40 \\  
FedMD (2019)~\cite{FedMD}                    & 98.59 / 98.59 & 86.14 / 86.01 & 75.50 / 75.42 & \textbf{92.34 / 92.00} & 98.59 / 98.60 \\ 
Selective-FD (2024)~\cite{shao2024selective} & 98.44 / 98.00 & 86.84 / 87.00 & 68.35 / 68.00 & 86.32 / 86.00 & 98.47 / 98.00 \\ 
EdgeFD (2025)~\cite{edgefd}                 & 98.62 / 99.00 & 87.33 / 87.00 & 70.03 / 69.00 & 86.90 / 87.00 & 98.57 / 99.00 \\ 
\textbf{Fed-OOD (Ours)}                     & \textbf{98.66 / 99.00} & \textbf{87.59 / 88.00} & \textbf{78.74 / 79.00} & 92.02 / 92.00 & \textbf{98.61 / 99.00} \\ \midrule 
\emph{IID ($\alpha = 100.0$)} & \emph{MNIST} & \emph{FashionMNIST} & \emph{CIFAR-10} & \emph{SVHN} & \emph{Imagenette} \\ \midrule
IndLearn                                    & 97.37 / 97.37 & 85.74 / 85.70 & 69.78 / 69.75 & 88.70 / 88.70 & 98.50 / 98.50 \\ 
FedMD (2019)~\cite{FedMD}                   & 98.72 / 98.72 & 87.20 / 87.11 & 77.75 / 77.65 & \textbf{92.81 / 92.80} & 98.77 / 98.77 \\ 
Selective-FD (2024)~\cite{shao2024selective} & 98.71 / 99.00 & 87.64 / 88.00 & 69.48 / 69.00  & 86.74 / 87.00 & 98.70 / 99.00 \\ 
EdgeFD (2025)~\cite{edgefd}                 & 98.74 / 99.00 & 87.88 / 88.00 & 74.09 / 74.00 & 87.26 / 87.00 & 98.73 / 99.00 \\ 
\textbf{Fed-OOD (Ours)} & \textbf{98.78 / 99.00}    & \textbf{88.11 / 88.00} & \textbf{79.91 / 80.00} & 92.12 / 92.00 & \textbf{98.78 / 99.00} \\ \bottomrule 
\end{tabular}
\end{table*}

Table~\ref{tab:sota_comparison} reports the optimal results for Fed-OOD, FedMD, Selective-FD, and EdgeFD. For Fed-OOD, we report the best-performing combination of OOD detector, TPR threshold, and training regime; for FedMD, Selective-FD, and EdgeFD, we report the best result across training regimes. Fed-OOD achieves the highest Top-1 accuracy in 14 of the 20 evaluated dataset--distribution configurations and ranks second in three additional cases. Under strict non-IID ($\alpha\approx0$), Fed-OOD achieves the best accuracy on MNIST ($98.50\%$) and FashionMNIST ($86.89\%$), improving over EdgeFD by $0.81$ and $0.44$ percentage points, respectively. However, EdgeFD remains substantially stronger on CIFAR-10 and SVHN, while Fed-OOD ranks second on SVHN and remains close to the leading methods on Imagenette. This represents the most challenging regime for post-hoc filtering, since clients observe highly restricted and non-overlapping class distributions, making reliable confidence-based separation of ID and OOD proxy samples more difficult. Fed-OOD's advantage becomes more consistent under strong non-IID ($\alpha=0.1$), where it achieves the highest accuracy on four of five datasets. The largest gains over the best-performing competing baselines are observed on FashionMNIST, CIFAR-10, and SVHN, with improvements of $4.19$pp vs Selective-FD, $4.42$pp vs Selective-FD, and $3.78$pp vs FedMD, respectively. Fed-OOD remains highly competitive on Imagenette, achieving $97.80\%$, only $0.53$ points below FedMD. Under weak non-IID ($\alpha=1.0$), Fed-OOD again leads on four datasets, including a $3.24$-point improvement on CIFAR-10, while remaining within $0.32$ points of FedMD on SVHN. A similar trend is observed under the near-IID setting ($\alpha=100$), where Fed-OOD achieves the best result on MNIST, FashionMNIST, CIFAR-10, and Imagenette. The largest advantage again appears on CIFAR-10, where Fed-OOD reaches $79.91\%$, exceeding FedMD by $2.16$ points, while SVHN remains within $0.69$ points of the best result. The corresponding F1-scores closely follow the accuracy trends.

\paragraph{Why does EdgeFD perform better under Strict Non-IID for CIFAR-10 and SVHN?}EdgeFD's performance under the strict non-IID scenario is attributed to how it defines client competence on proxy samples. First, EdgeFD explicitly learns the client's local distribution using a K-Means model, and then selects ID proxy samples in two stages. Stage 1 flags a proxy sample as ID if it originates from its own device; otherwise, stage 2 flags the proxy sample as ID if the L2 Distance between the proxy sample and the learned centroid is below the specified threshold. Under strict non-IID, EdgeFD's stage 1 becomes particularly effective for ID filtering due to extreme covariate and concept shifts across clients, while stage 2 further helps identify OOD proxy samples. However, this makes EdgeFD's two-stage filtering strategy dependent on how proxy data is constructed. For methods where proxy data does not originate from a client's device, such as synthetic data or publicly available datasets~\cite{qin2024knowledge}, EdgeFD would rely solely on stage 2. We ran an additional experiment by removing EdgeFD's stage 1 and saw notable performance degradation on CIFAR-10 at ($\alpha \approx 0$); the method achieved 29.96\% global test accuracy.

\section{Discussion}
\label{sec:discussion_and_analysis}
This section analyzes the client-side thresholding in Fed-OOD, key factors governing distillation quality, and the accuracy--efficiency trade-off between DRE-based and post-hoc OOD filtering.

\subsection{Client-side Thresholding in Fed-OOD}
\label{subsec:ablation_tpr}
\begin{figure*}[t]
    \centering
    \begin{subfigure}{0.99\columnwidth}
        \centering
        \includegraphics[width=\linewidth]{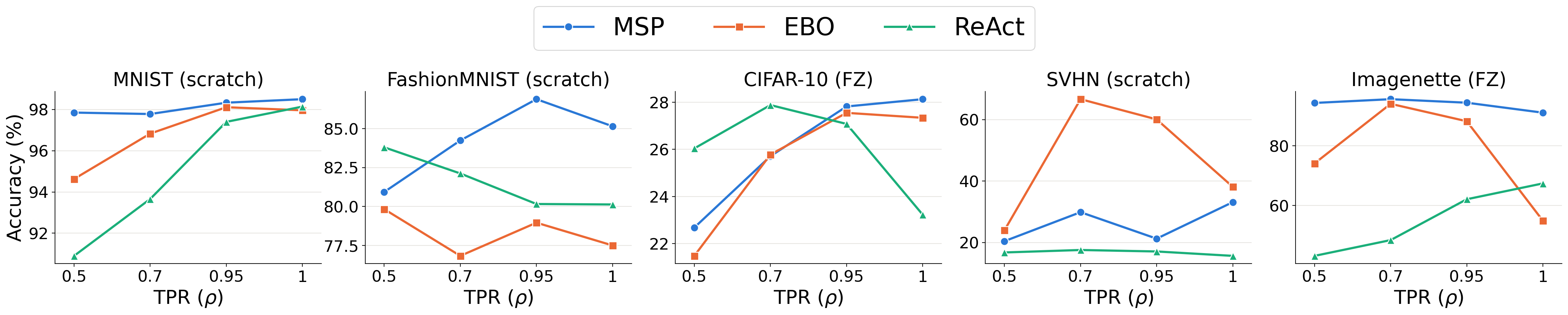}
        \caption{Strict non-IID ($\alpha \approx 0$)}
        \label{fig:ood_main_1}
    \end{subfigure}
    \begin{subfigure}{0.99\columnwidth}
        \centering
        \includegraphics[width=\linewidth, trim={0 0 0 2.8cm},clip]{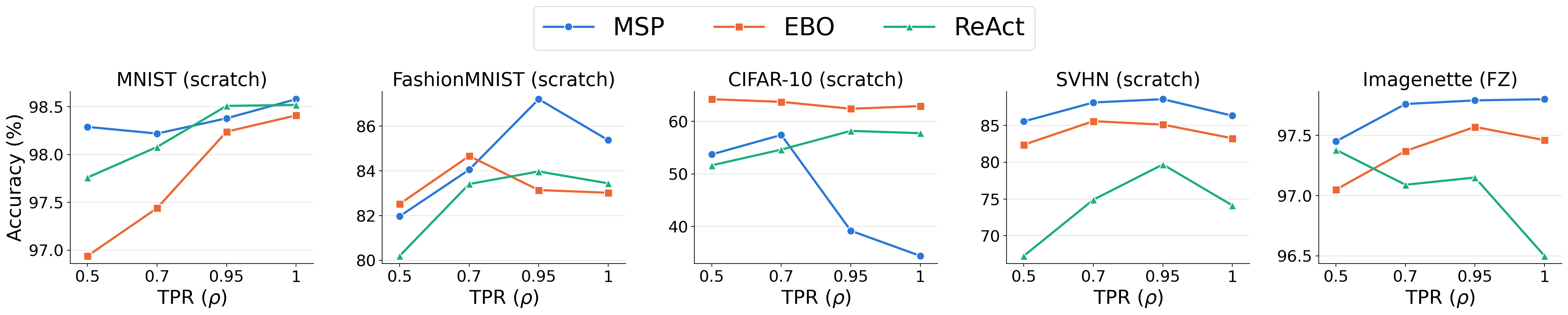}
        \caption{Strong non-IID ($\alpha = 0.1$)}
        \label{fig:ood_main_2}
    \end{subfigure}
    \begin{subfigure}{0.99\columnwidth}
        \centering
        \includegraphics[width=\linewidth, trim={0 0 0 2.8cm},clip]{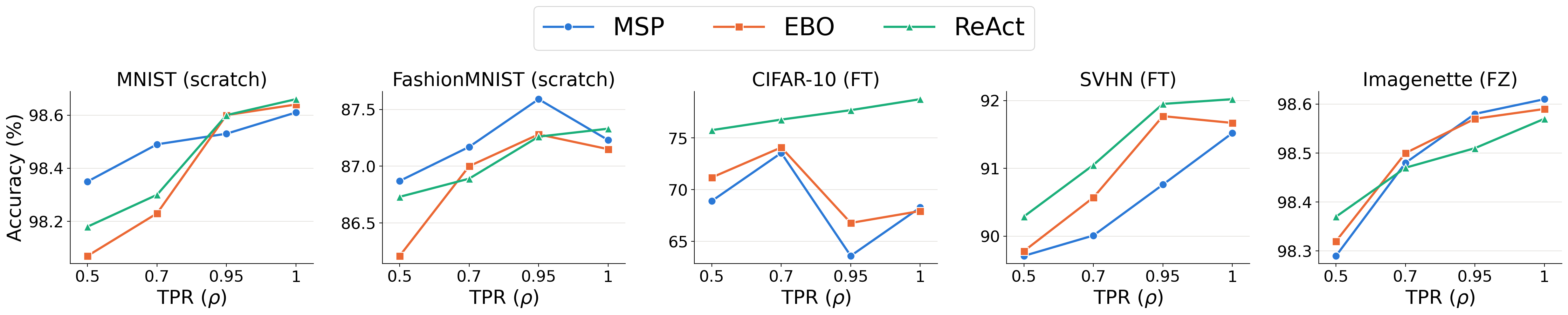}
        \caption{Weak non-IID ($\alpha = 1.0$)}
        \label{fig:ood_main_3}
    \end{subfigure}
    \begin{subfigure}{0.99\columnwidth}
        \centering
        \includegraphics[width=\linewidth, trim={0 0 0 2.8cm},clip]{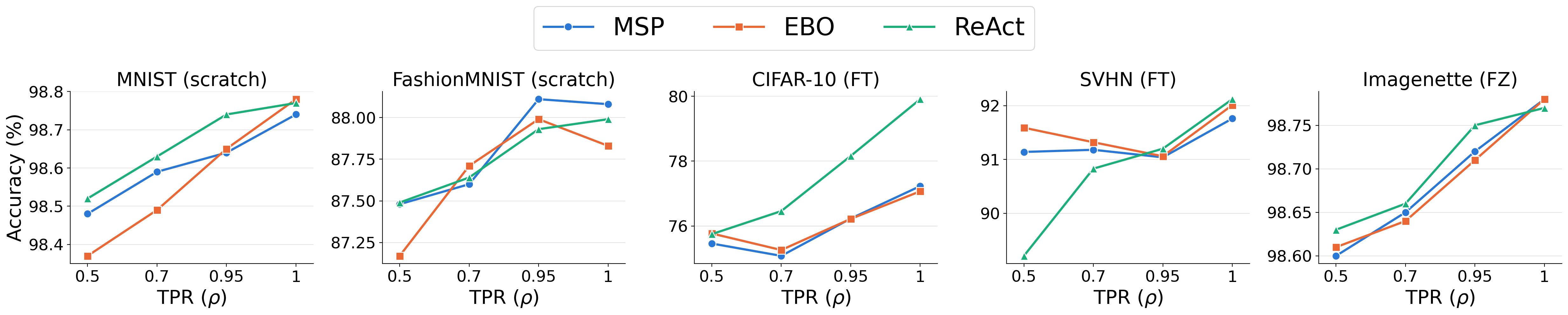}
        \caption{Near-IID ($\alpha = 100$)}
        \label{fig:ood_main_4}
    \end{subfigure}
    \caption{\textbf{Global Top-1 test accuracy of Fed-OOD} across TPR ($\rho$) using MSP, EBO, and ReAct. The panels represent strict non-IID ($\alpha\!\approx\!0$), strong non-IID ($\alpha=0.1$), weak non-IID ($\alpha=1.0$), and near-IID ($\alpha=100$) settings from top to bottom. For each dataset and heterogeneity setting, we report only the best-performing regime.}
    \label{fig:ood_methods_comparison}
\end{figure*}

The client's ID threshold (\(\delta_i\)) is estimated using the local model ($M_i$) over the sampled mini-batches from (\(D_i\)):
\begin{equation}
    \delta_i = \text{Quantile}_{1-\text{TPR}}\left(\{S_{\text{OOD}}(\mathbf{x}; M_i)\}_{\mathbf{x} \in D_i}\right)
    \label{eq:threshold}
\end{equation}

\noindent where $S_\text{OOD}$ refers to the deployed post-hoc OOD method score and $\mathrm{TPR} \in [0, 1]$ denotes the target true positive rate. A proxy sample is classified as ID if its score exceeds the threshold ($\delta_i$), and OOD otherwise. Setting TPR closer to \(1.0\) produces a more permissive threshold that admits most local ID samples, whereas setting TPR closer to \(0.0\) produces a more restrictive threshold that admits only a small fraction of local ID samples. For instance, setting TPR95 places $\delta_i$ at the $5$-th percentile of the ID score distribution, so that $95\%$ of ID local samples are admitted. The optimal TPR value depends on the degree of data heterogeneity ($\alpha$), OOD scoring methods~\cite{hendrycks2016baseline, liu2020energy, sun2021react}, and the model training regime. Figure~\ref{fig:ood_methods_comparison} presents the optimal results.

\subsection{Model Training Regime vs. Data Heterogeneity ($\alpha$):} The preferred training regime changes with ($\alpha$) data heterogeneity. Under strict non-IID data ($\alpha \approx 0$), \texttt{scratch} training performs better on MNIST, FashionMNIST, and SVHN as $\rho$ increases, whereas \texttt{FZ} is preferable for Imagenette. \texttt{FZ} gives the best CIFAR-10 result (28.13\%), however neither pretrained regime (\texttt{FZ, FT}) is effective for CIFAR-10 and SVHN. At $\alpha=0.1$, \texttt{scratch} training becomes preferable for CIFAR-10 and SVHN, while \texttt{FZ} remains optimal for Imagenette. In contrast, for $\alpha\geq1$, \texttt{FT} consistently provides the highest accuracy on CIFAR-10 and SVHN. Imagenette exhibits a different trend and consistently favors \texttt{FZ} since the backbone is already pretrained on ImageNet-1K. Under a strict non-IID scenario, fine-tuning this backbone using a client's restricted class distribution may bias otherwise transferable representations toward the locally observed classes. Freezing the backbone (\texttt{FZ}) instead preserves features learned from the broader ImageNet distribution while adapting only the classification layers. This holds only for Imagenette; the pretrained backbone does not align with the CIFAR-10 and SVHN distributions, and both \texttt{FT} and \texttt{FZ} fail at $\alpha \approx 0$. As $\alpha$ increases and the client's local distribution becomes more representative of the global distribution, the performance gap between \texttt{FT} and \texttt{scratch} narrows.

\subsection{Data Heterogeneity ($\alpha$) vs. TPR ($\rho$):} Under strict non-IID, no single operating point generalizes across datasets: the best configurations use $\rho=1.0$ for MNIST and CIFAR-10, $0.95$ for FashionMNIST, and $0.7$ for SVHN and Imagenette. MSP provides the highest accuracy on four of the five datasets, whereas EBO is markedly superior on SVHN, reaching $66.64\%$ at $\rho=0.7$. The sensitivity to $\rho$ is particularly pronounced in this regime; for example, increasing $\rho$ from $0$ to its optimal value improves FashionMNIST from $45.14\%$ to $86.89\%$ with MSP, SVHN from $17.25\%$ to $66.64\%$ with EBO, and Imagenette from $65.88\%$ to $95.63\%$ with MSP. These results indicate that overly restrictive filtering can suppress substantial useful knowledge when each client's local distribution covers only a small portion of the global label space. A similar but less extreme dependence is observed under strong non-IID. MSP remains optimal for MNIST, FashionMNIST, SVHN, and Imagenette, while EBO performs best on CIFAR-10 ($64.22\%$ at $\rho=0.5$). Hence, under severe heterogeneity, the optimal $\rho$ value depends on the dataset: the filter must reject unreliable OOD predictions while retaining enough proxy samples to construct informative ensemble labels. Toward IID distributions ($\alpha \geq 1.0$), the optimal value shifts consistently toward more permissive filtering. Under weak non-IID, $\rho=1.0$ achieves the highest accuracy on four of the five datasets, with FashionMNIST favoring $\rho=0.95$. ReAct becomes increasingly competitive and provides the best results on MNIST ($98.66\%$), CIFAR-10 ($78.74\%$), and SVHN ($92.02\%$). The same trend persists under the near-IID setting: $\rho=1.0$ is optimal for four datasets, while FashionMNIST again favors $0.95$. ReAct remains strongest on CIFAR-10 and SVHN, whereas performance differences among MSP, EBO, and ReAct shrink on MNIST and Imagenette.

\paragraph{Key Takeaway: Model Training Regime vs. Data Heterogeneity ($\alpha$) vs. TPR ($\rho$)}
Data heterogeneity emerges as a common factor governing the preferred model-training regime, OOD-detector, and optimal TPR value. Under severe non-IID distributions, preserving transferable pretrained representations can be preferable to fine-tuning on highly non-IID local data. At the same time, the optimal $\rho$ remains strongly dataset-dependent, balancing rejection of unreliable OOD predictions with retention of useful ensemble knowledge. As client distributions become more representative of the global distribution, fine-tuning backbones becomes increasingly effective and more permissive $\rho$ values ($0.95$-$1.0$) are consistently favored. These observations suggest that the model-training regime and $\rho$ should not be fixed independently, but conditioned on the degree of data heterogeneity across clients. In practical deployments, where the Dirichlet parameter ($\alpha$) is unknown, federated analytics~\cite{ramage2020federatedanalytics, elkordy2023federated} could provide such prior knowledge by privately aggregating distributional statistics through a secure channel, such as class counts, histograms, or other heterogeneity summaries, without centralizing clients' raw data. Such information could serve as a pre-distillation configuration stage before federated training rounds, guiding the selection of the model backbone and OOD-filtering operating point according to the estimated degree of clients' data heterogeneity.

\begin{figure}[!b]
    \centering
    \setlength{\tabcolsep}{1pt}
    \begin{subfigure}[t]{\columnwidth}
        \centering

        \begin{tabular}{@{}*{5}{c}@{}}

            \textbf{Client 1} &
            \textbf{Client 2} &
            \textbf{Client 4} &
            \textbf{Client 6} &
            \textbf{Ensemble Labels} \\
            [-1mm]

            \begin{minipage}{0.2\columnwidth}
                \centering
                \includegraphics[width=\linewidth]{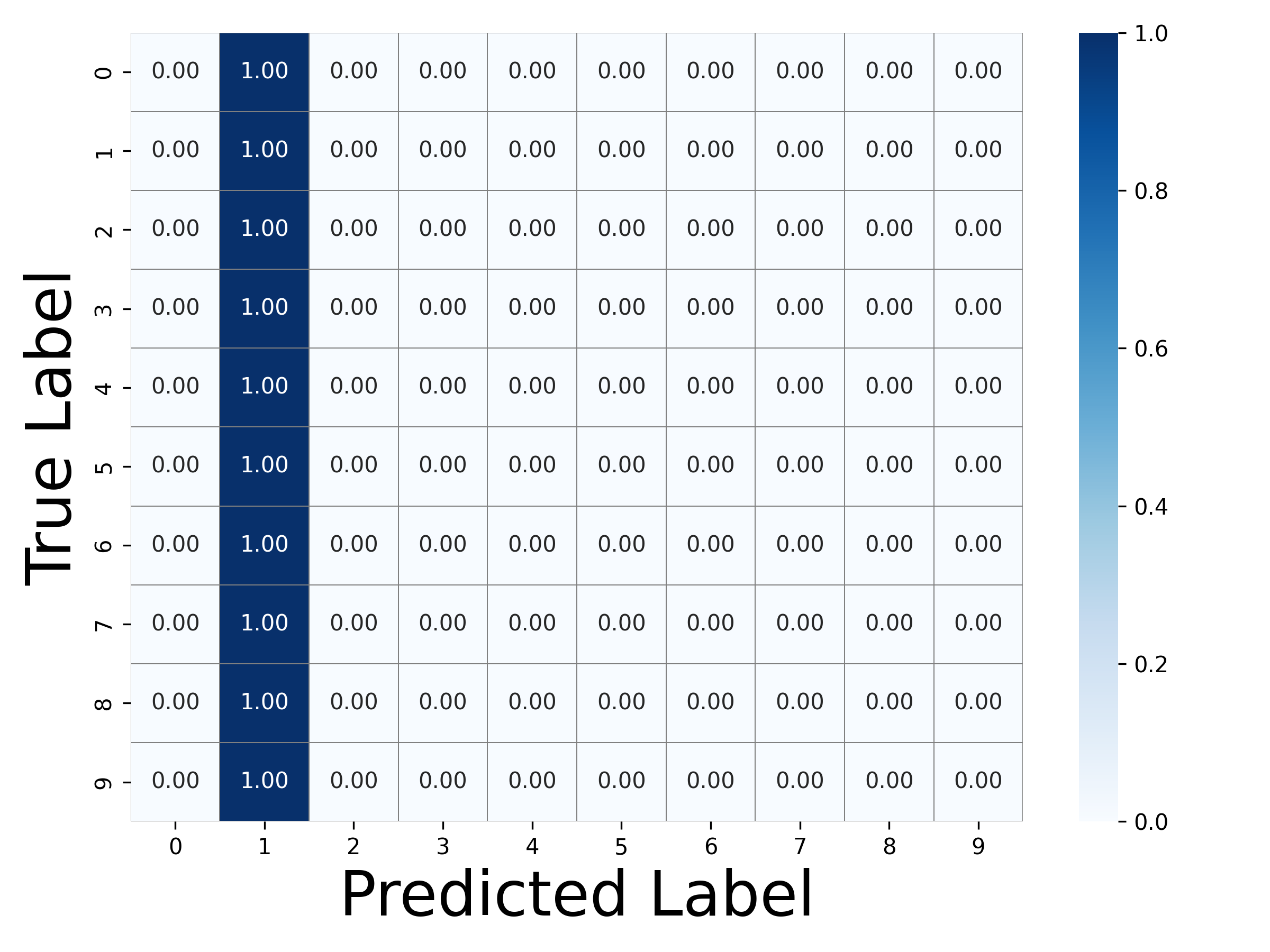}
            \end{minipage}
            &
            \begin{minipage}{0.2\columnwidth}
                \centering
                \includegraphics[width=\linewidth]{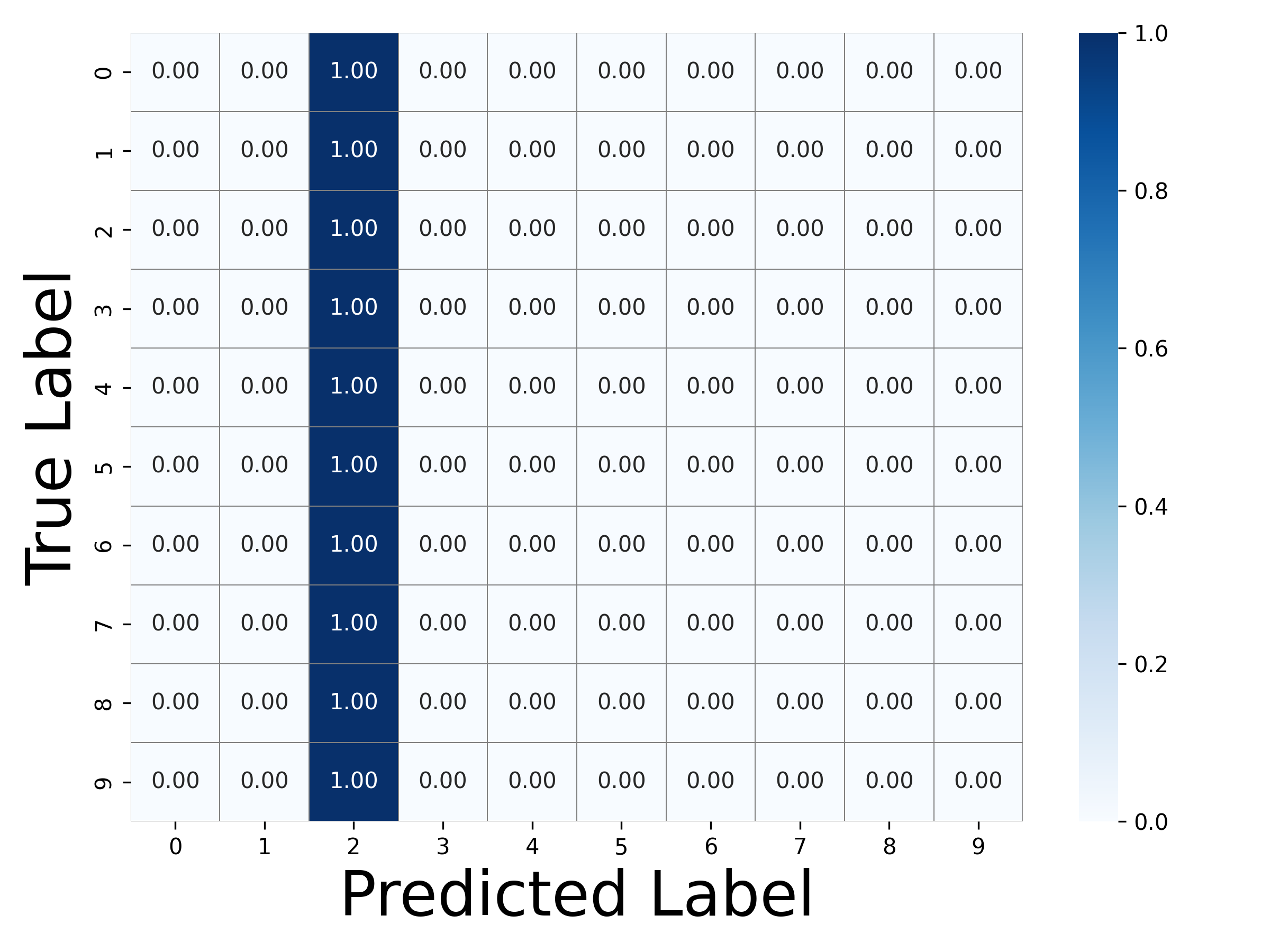}
            \end{minipage}
            &
            \begin{minipage}{0.2\columnwidth}
                \centering
                \includegraphics[width=\linewidth]{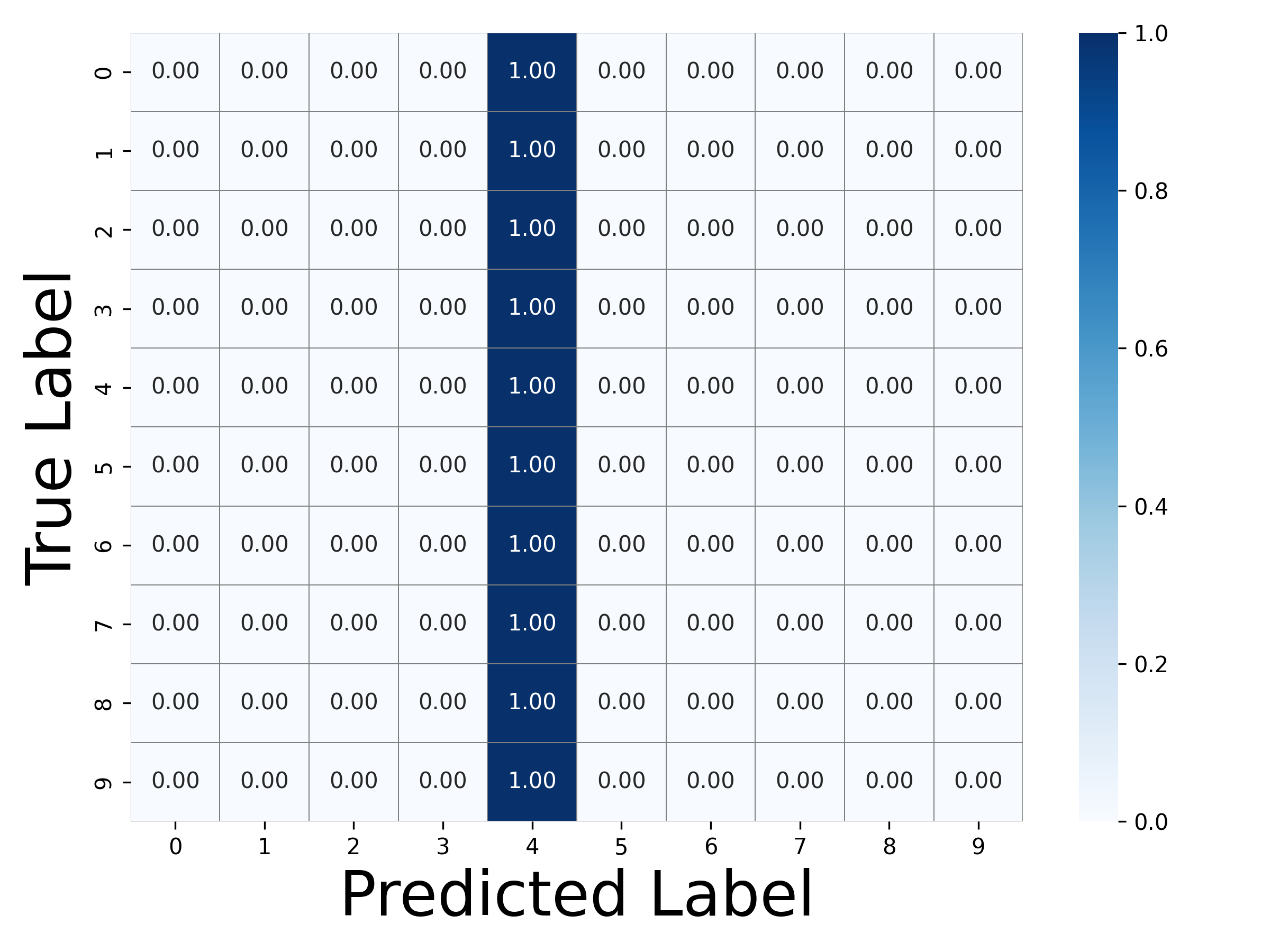}
            \end{minipage}
            &
            \begin{minipage}{0.2\columnwidth}
                \centering
                \includegraphics[width=\linewidth]{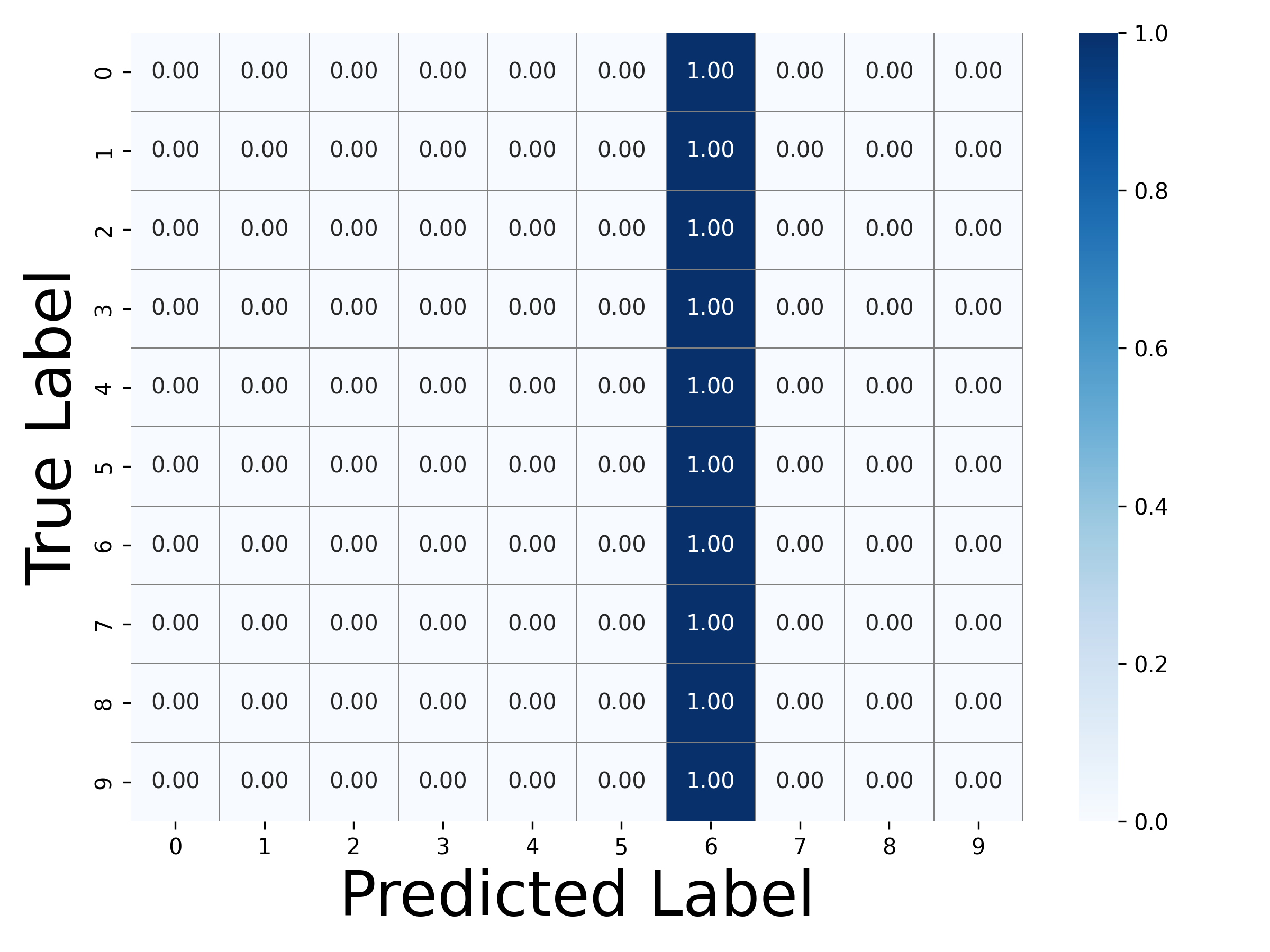}
            \end{minipage}
            &
            \begin{minipage}{0.2\columnwidth}
                \centering
                \includegraphics[width=\linewidth]{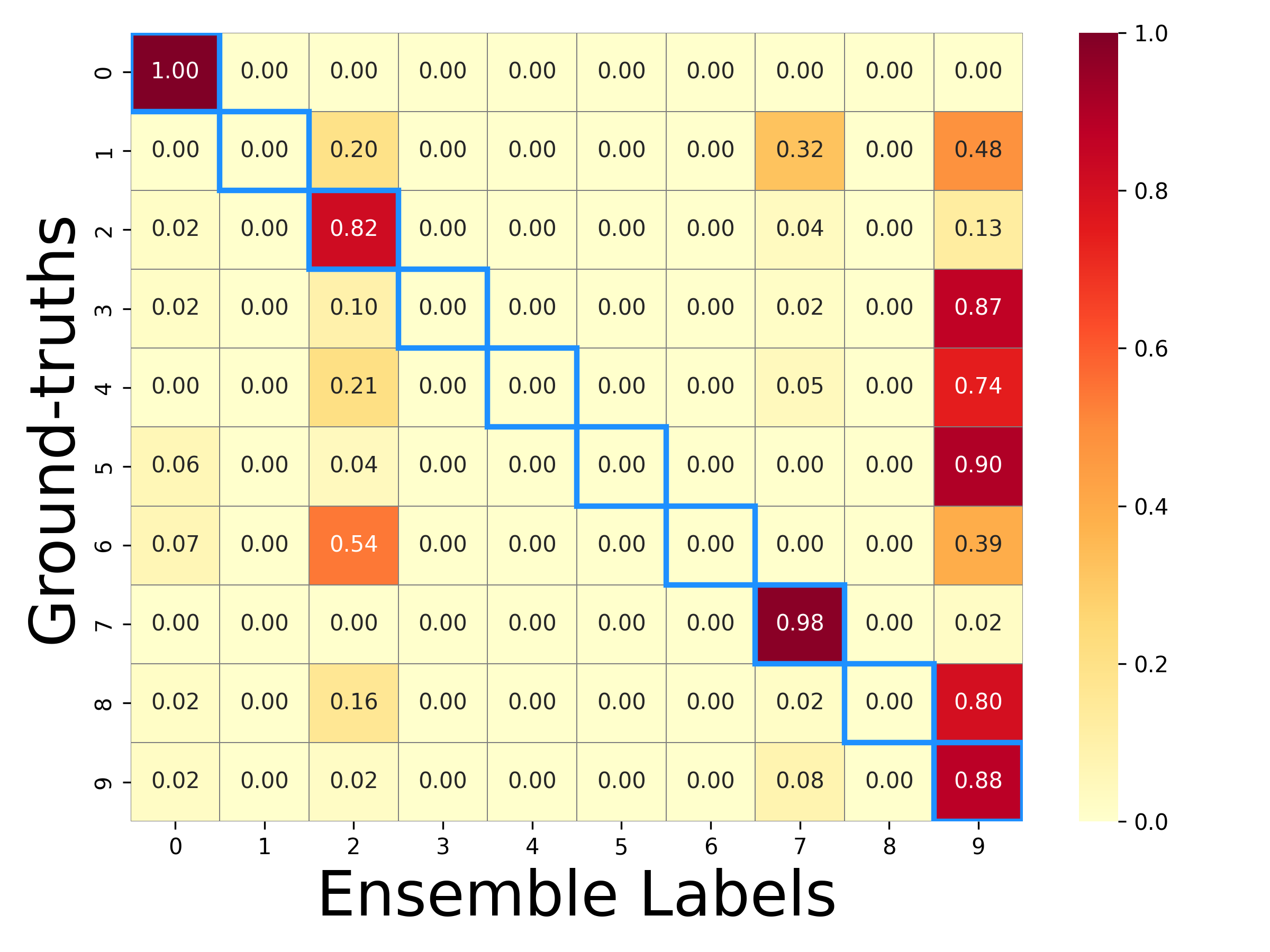}
            \end{minipage}
            \\[1mm]

            \begin{minipage}{0.20\columnwidth}
                \centering
                \includegraphics[width=\linewidth]{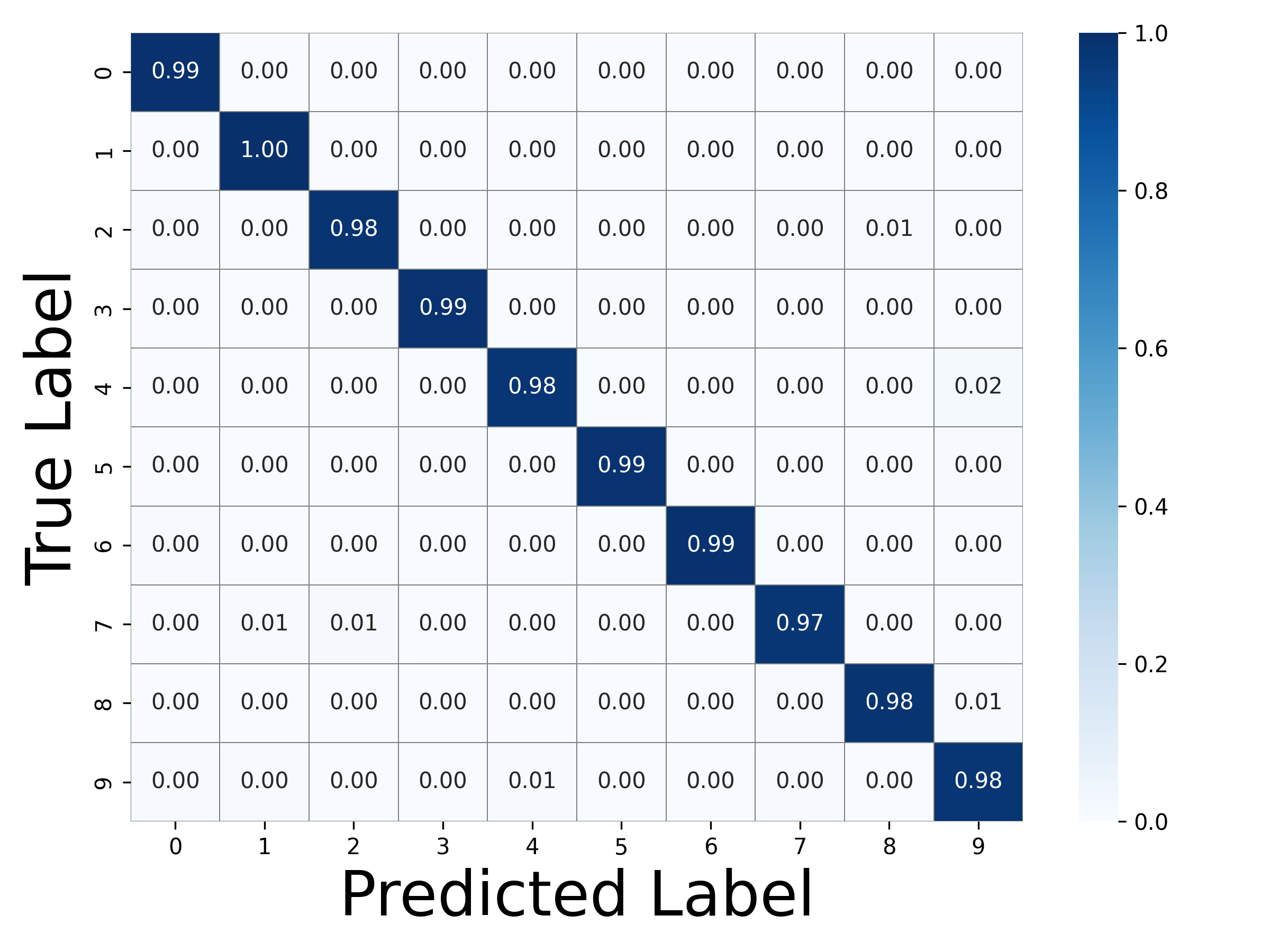}
            \end{minipage}
            &
            \begin{minipage}{0.20\columnwidth}
                \centering
                \includegraphics[width=\linewidth]{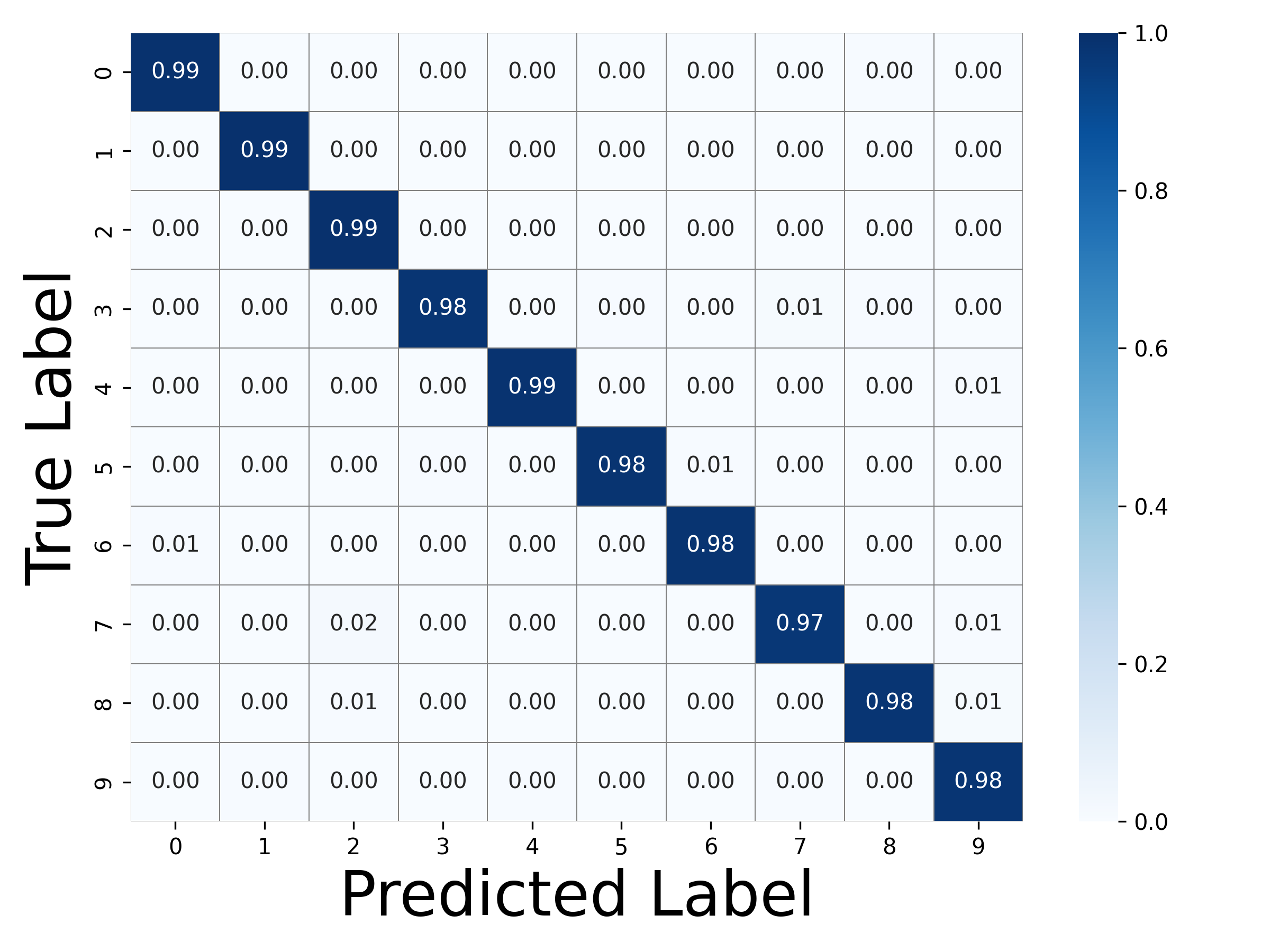}
            \end{minipage}
            &
            \begin{minipage}{0.20\columnwidth}
                \centering
                \includegraphics[width=\linewidth]{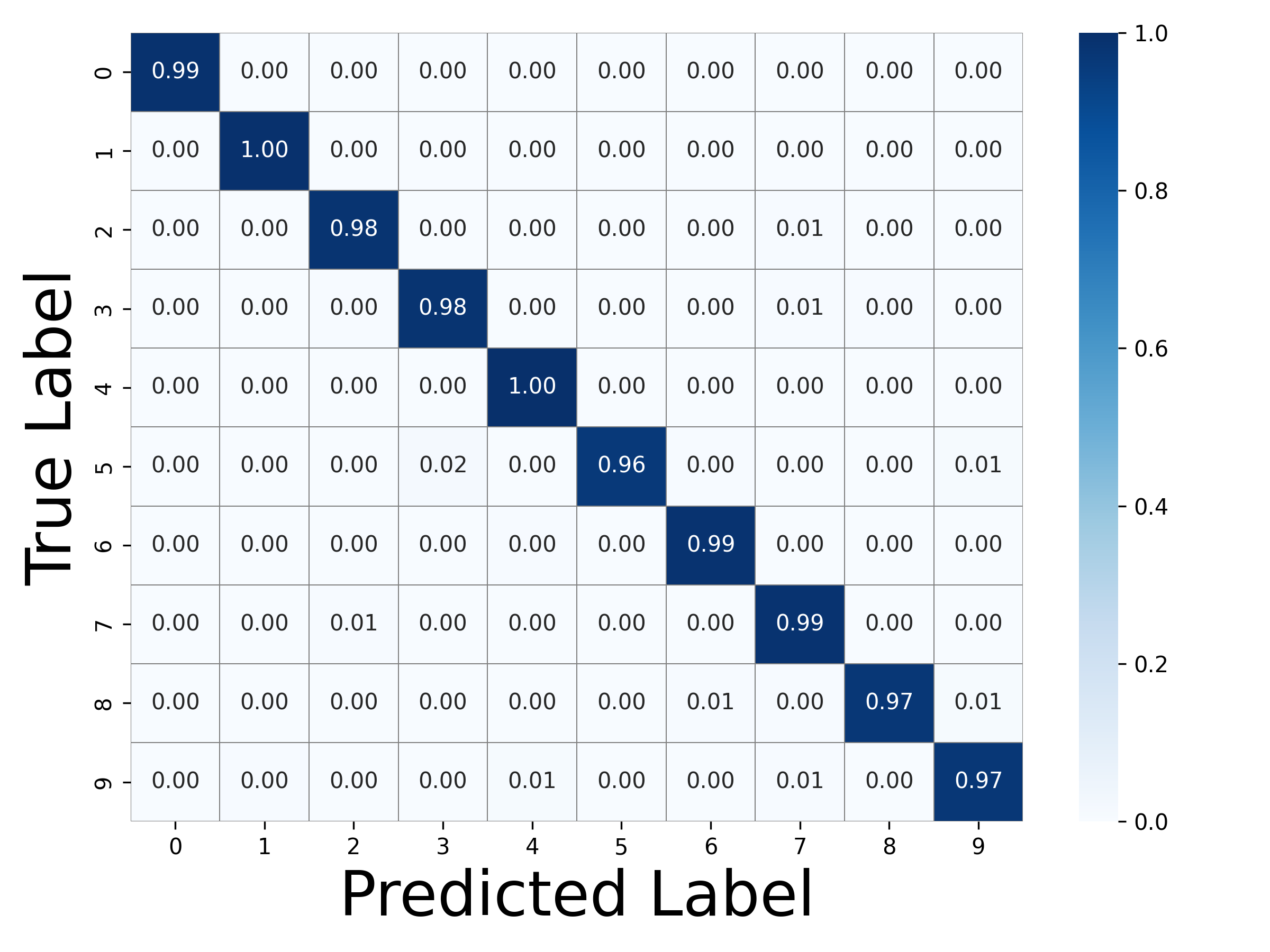}
            \end{minipage}
            &
            \begin{minipage}{0.20\columnwidth}
                \centering
                \includegraphics[width=\linewidth]{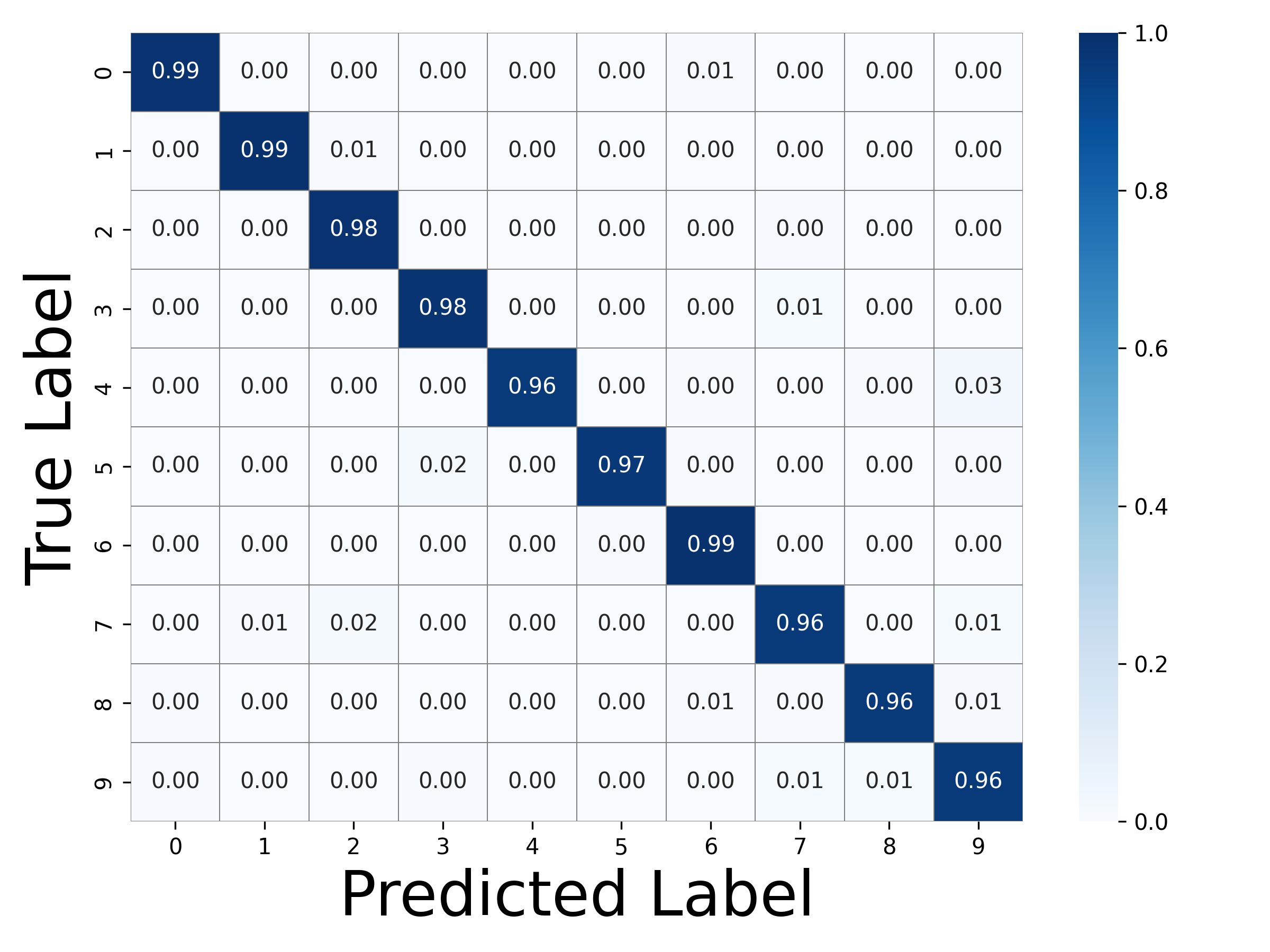}
            \end{minipage}
            &
            \begin{minipage}{0.2\columnwidth}
                \centering
                \includegraphics[width=\linewidth]{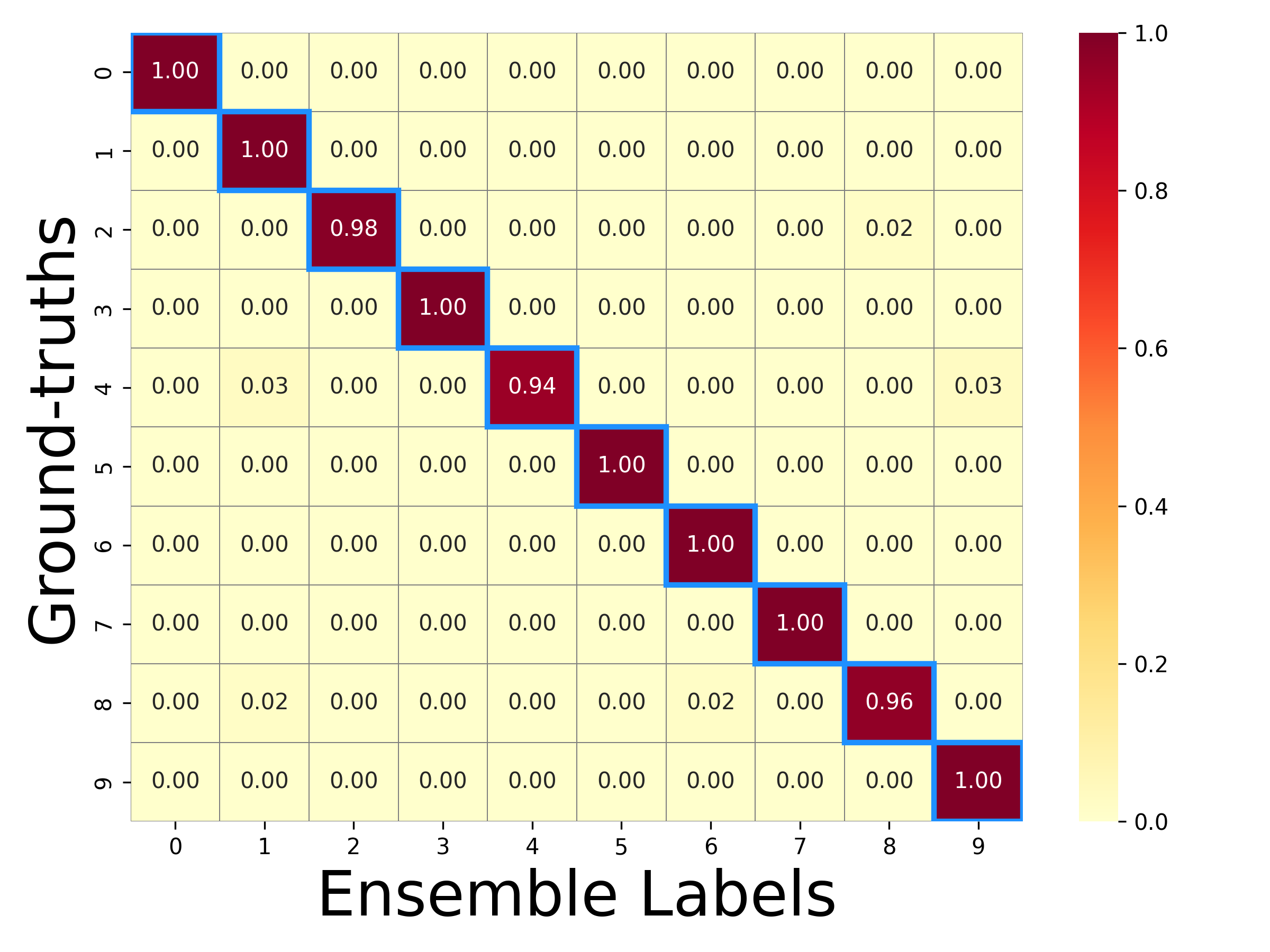}
            \end{minipage}

        \end{tabular}

        \caption{MNIST}
        \label{fig:mnist_client_ensemble_matrix}
    \end{subfigure}
    \vspace{1mm}
    \begin{subfigure}[t]{\columnwidth}
        \centering

        \begin{tabular}{@{}*{5}{c}@{}}

            \begin{minipage}{0.20\columnwidth}
                \centering
                \includegraphics[width=\linewidth]{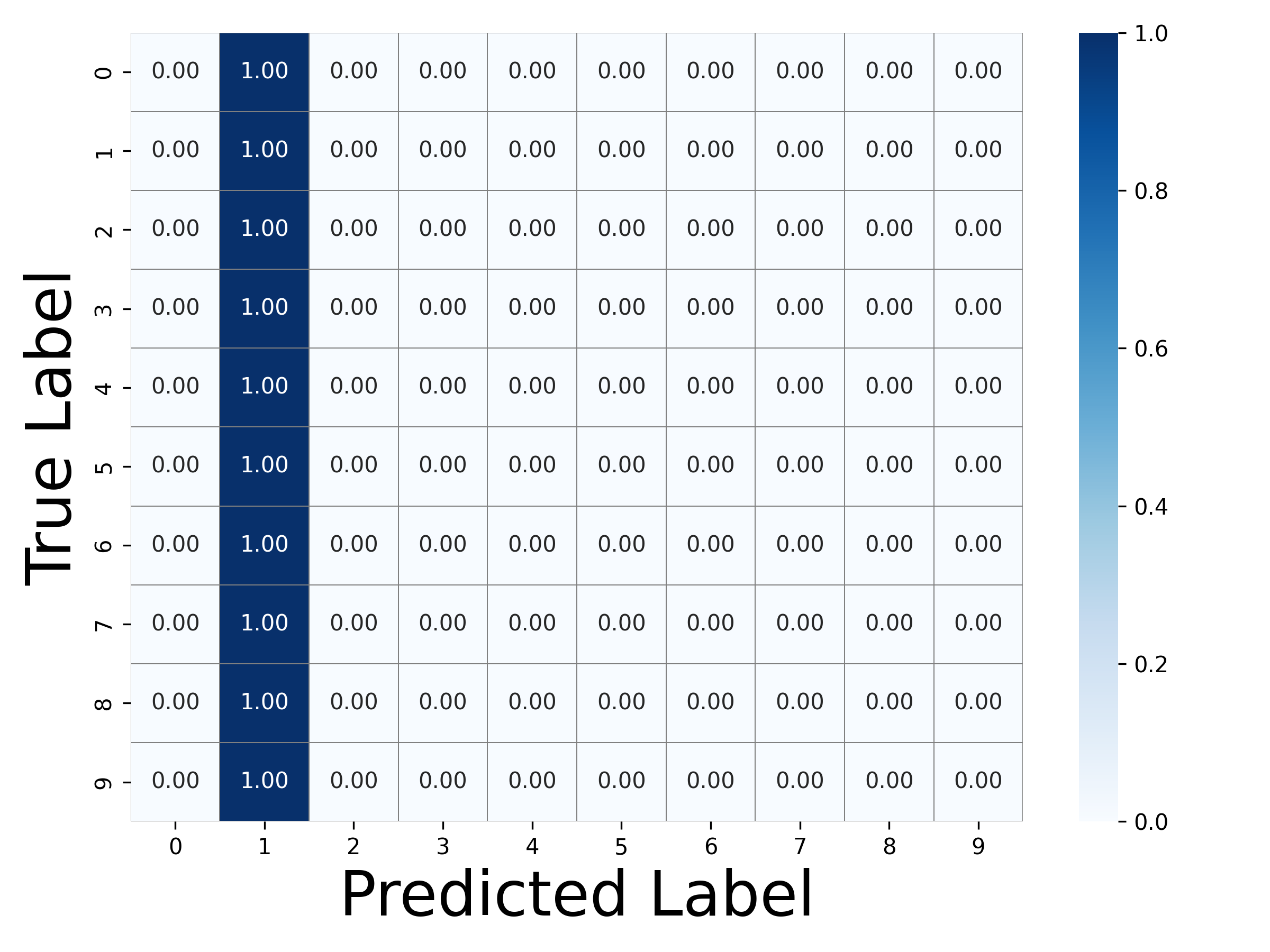}
            \end{minipage}
            &
            \begin{minipage}{0.20\columnwidth}
                \centering
                \includegraphics[width=\linewidth]{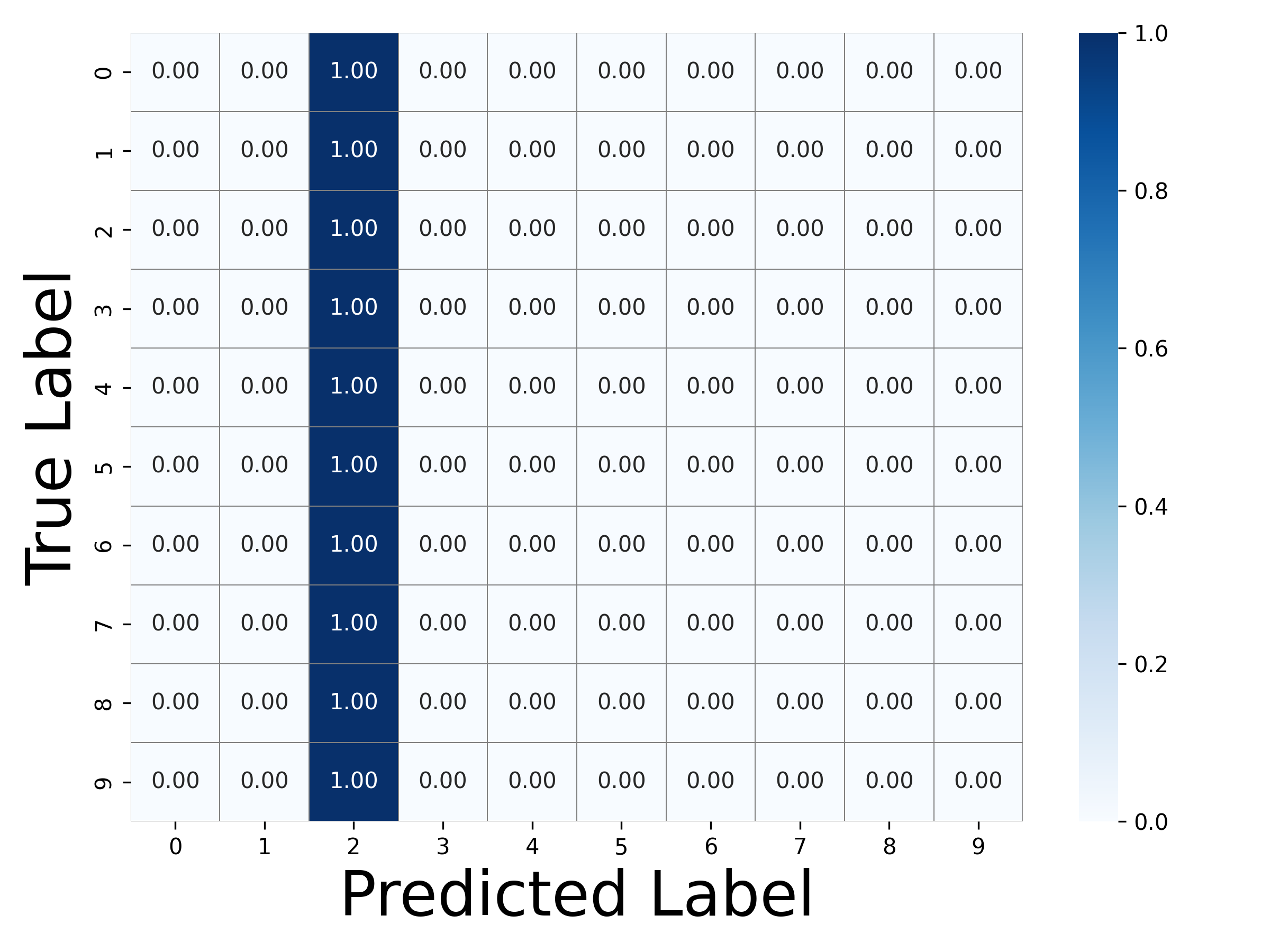}
            \end{minipage}
            &
            \begin{minipage}{0.20\columnwidth}
                \centering
                \includegraphics[width=\linewidth]{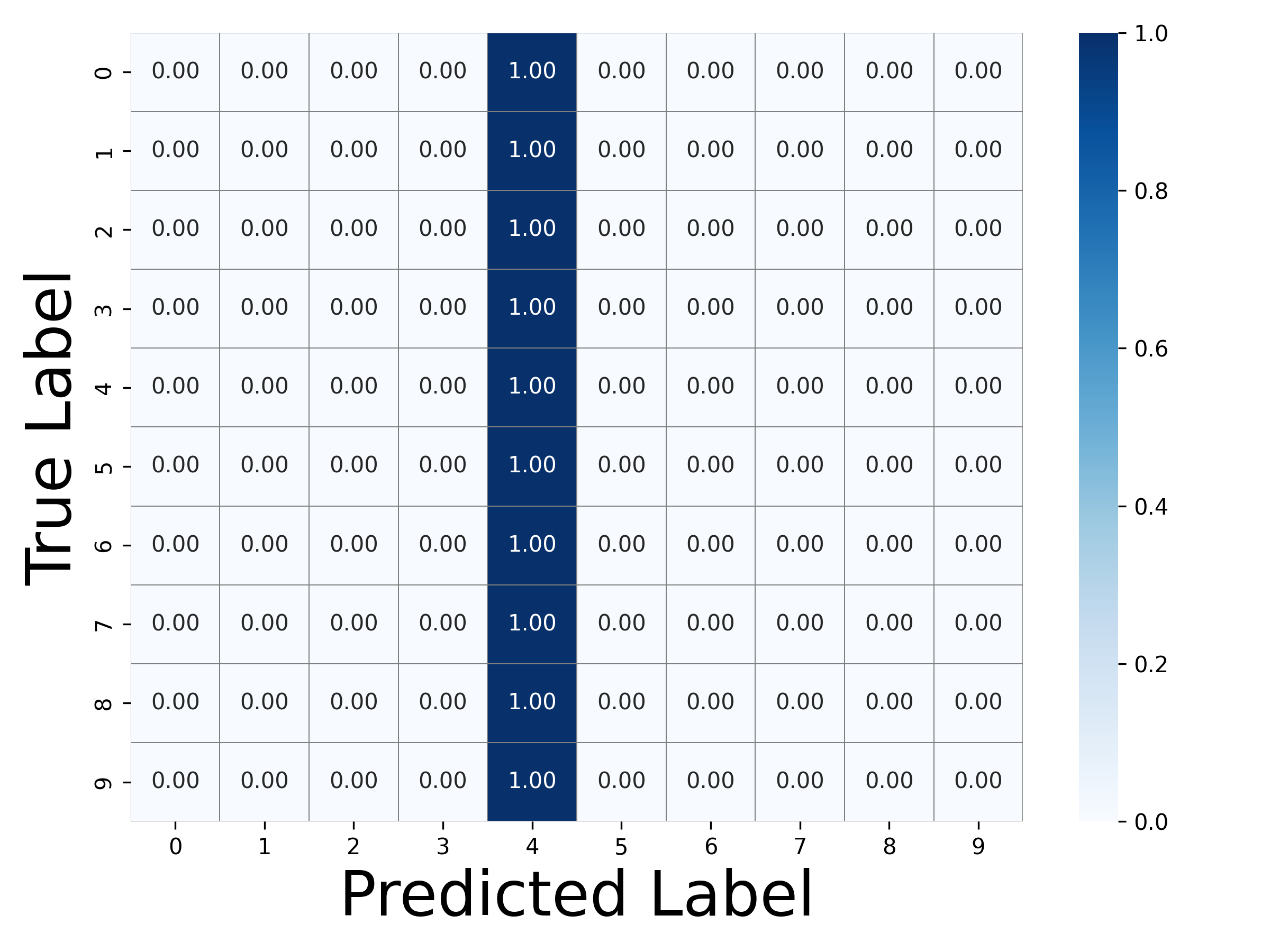}
            \end{minipage}
            &
            \begin{minipage}{0.20\columnwidth}
                \centering
                \includegraphics[width=\linewidth]{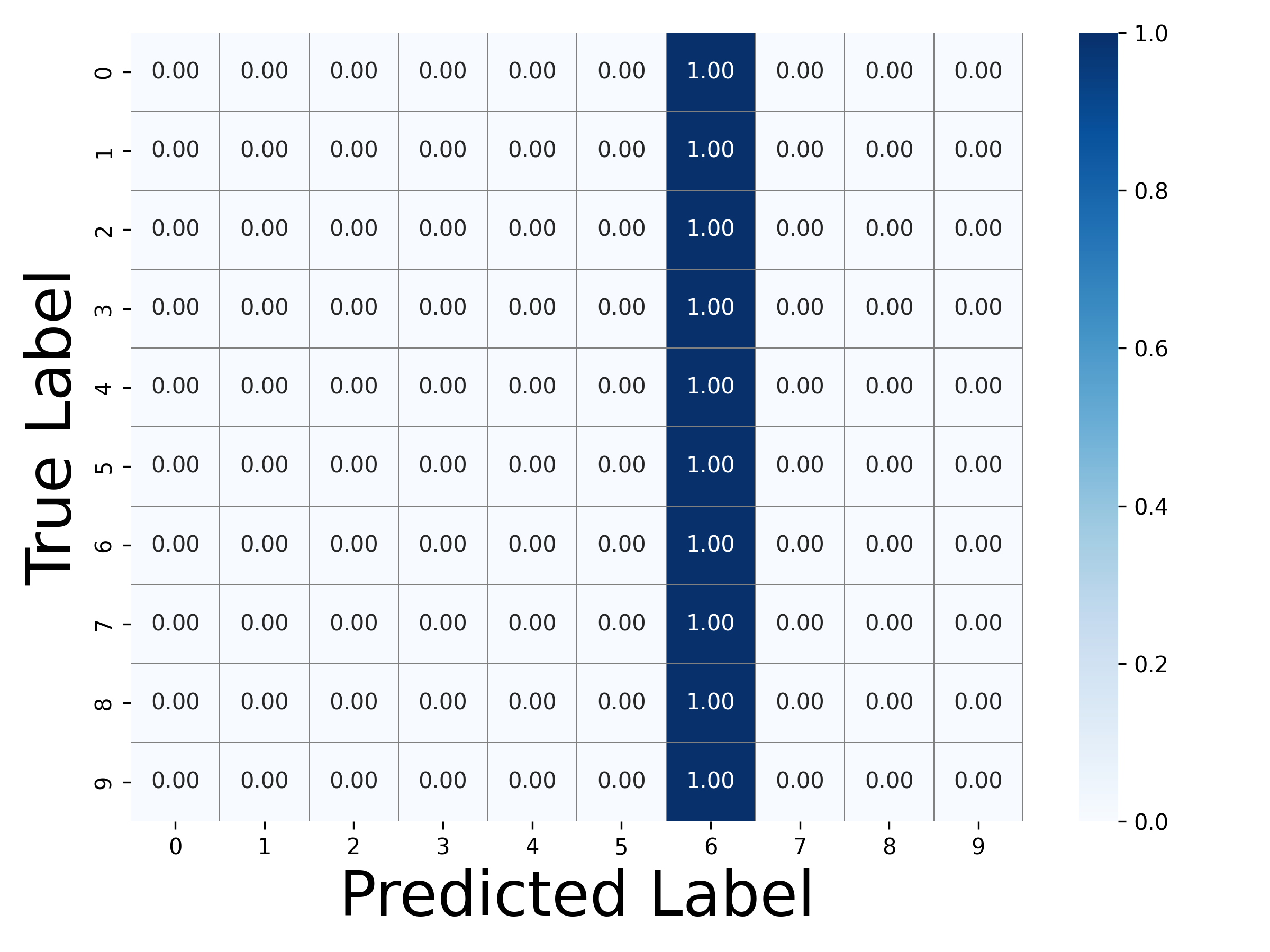}
            \end{minipage}
            &
            \begin{minipage}{0.20\columnwidth}
                \centering
                \includegraphics[width=\linewidth]{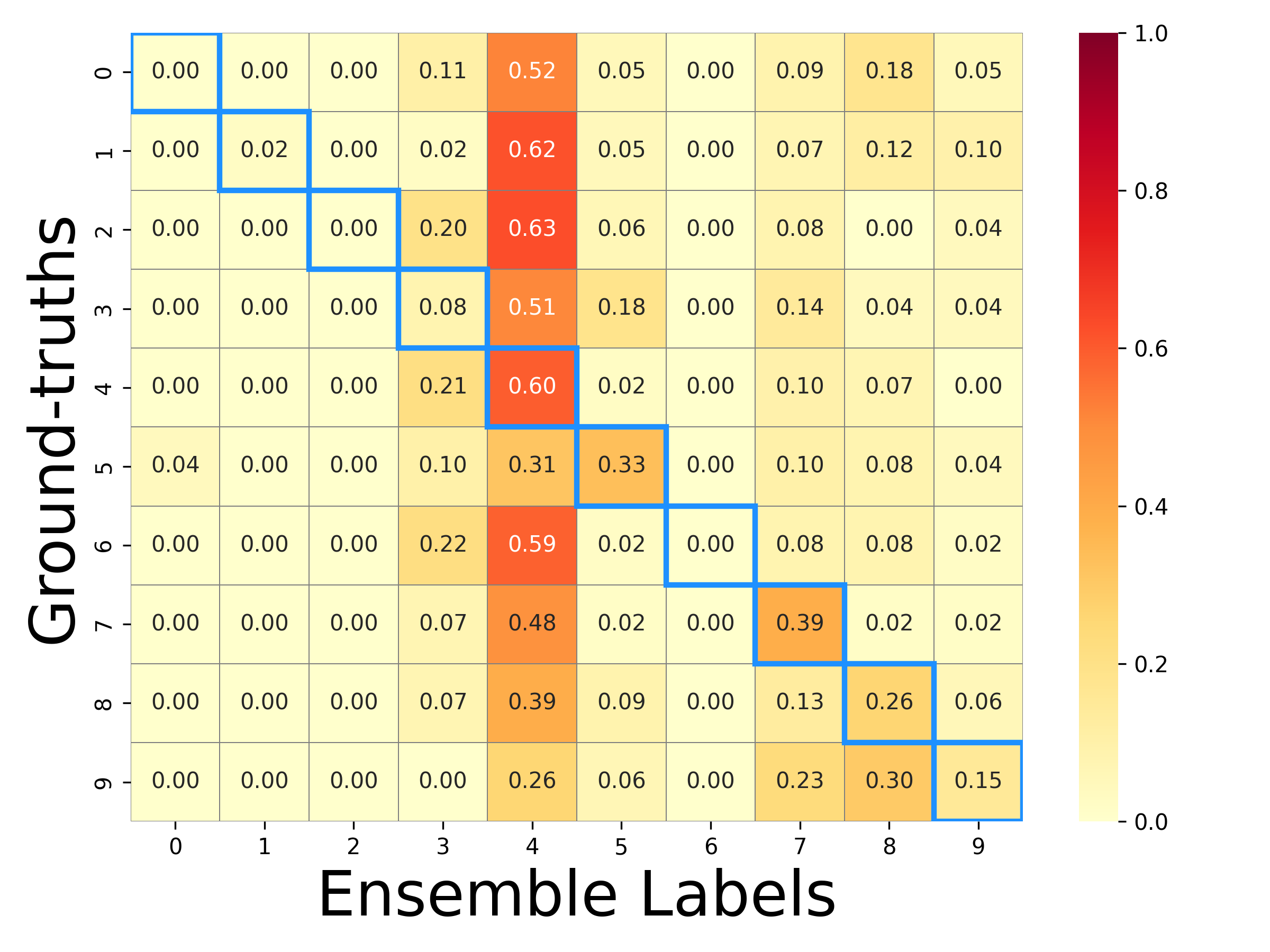}
            \end{minipage}
            \\[1mm]

            \begin{minipage}{0.20\columnwidth}
                \centering
                \includegraphics[width=\linewidth]{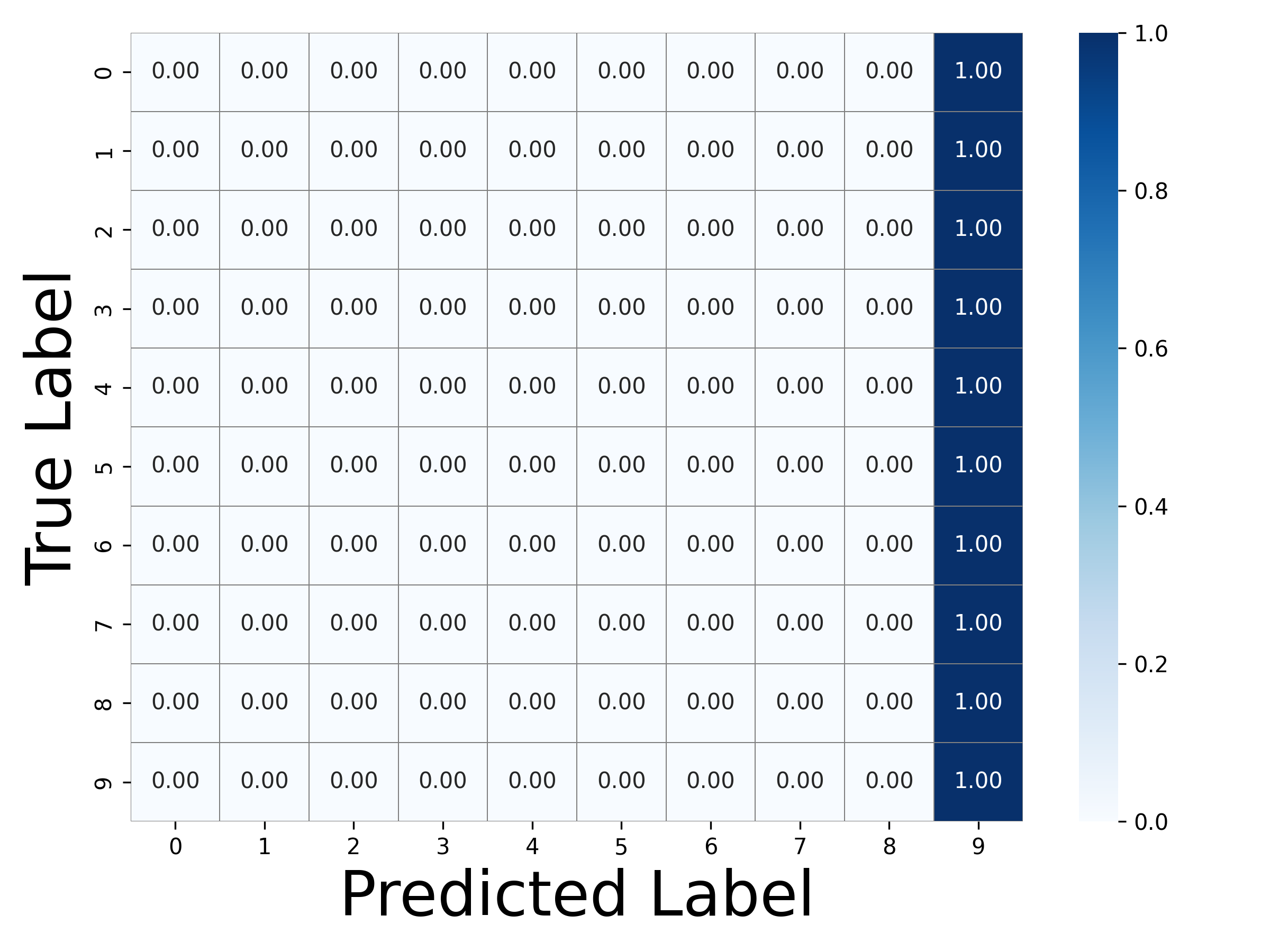}
            \end{minipage}
            &
            \begin{minipage}{0.20\columnwidth}
                \centering
                \includegraphics[width=\linewidth]{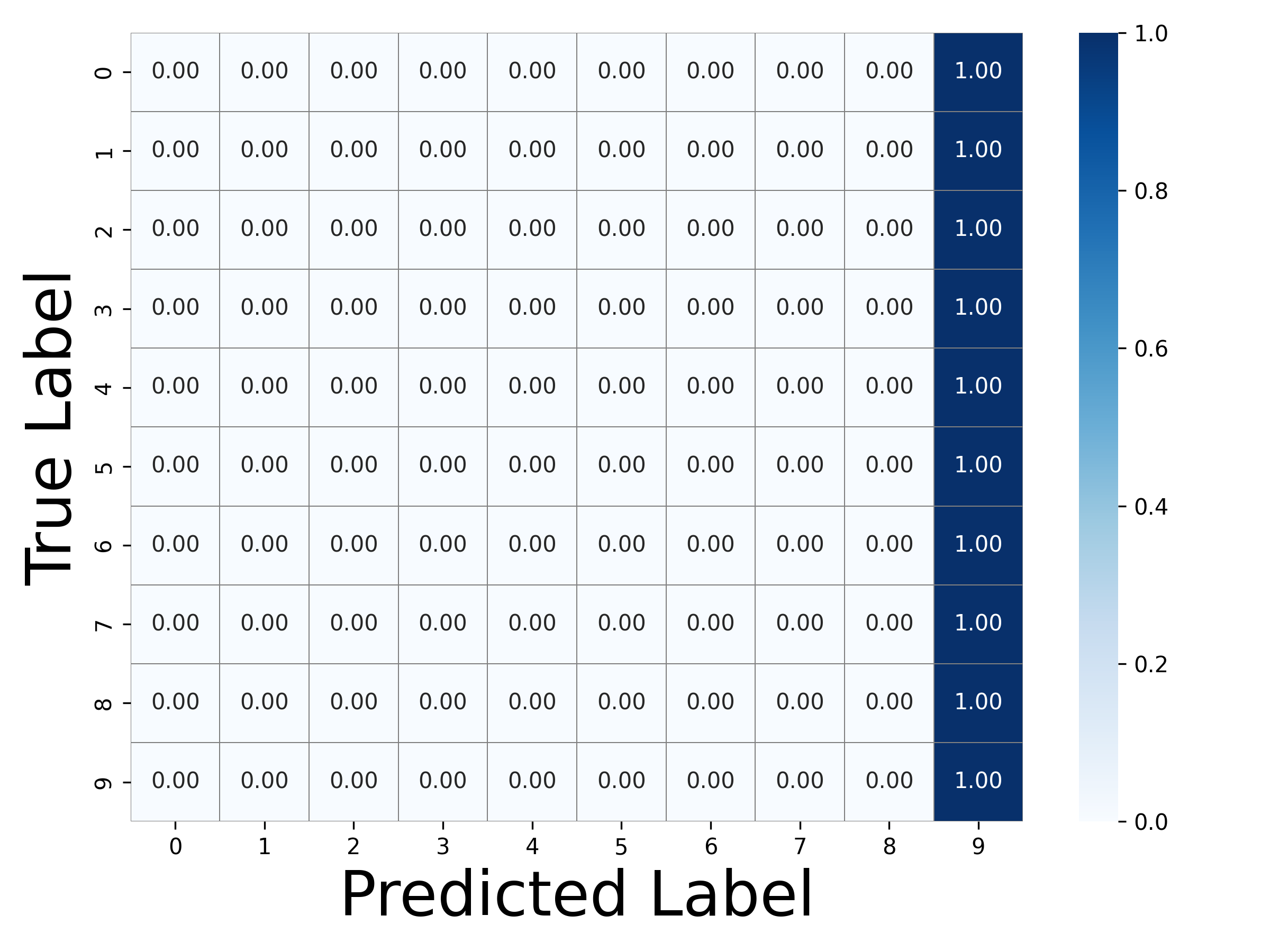}
            \end{minipage}
            &
            \begin{minipage}{0.20\columnwidth}
                \centering
                \includegraphics[width=\linewidth]{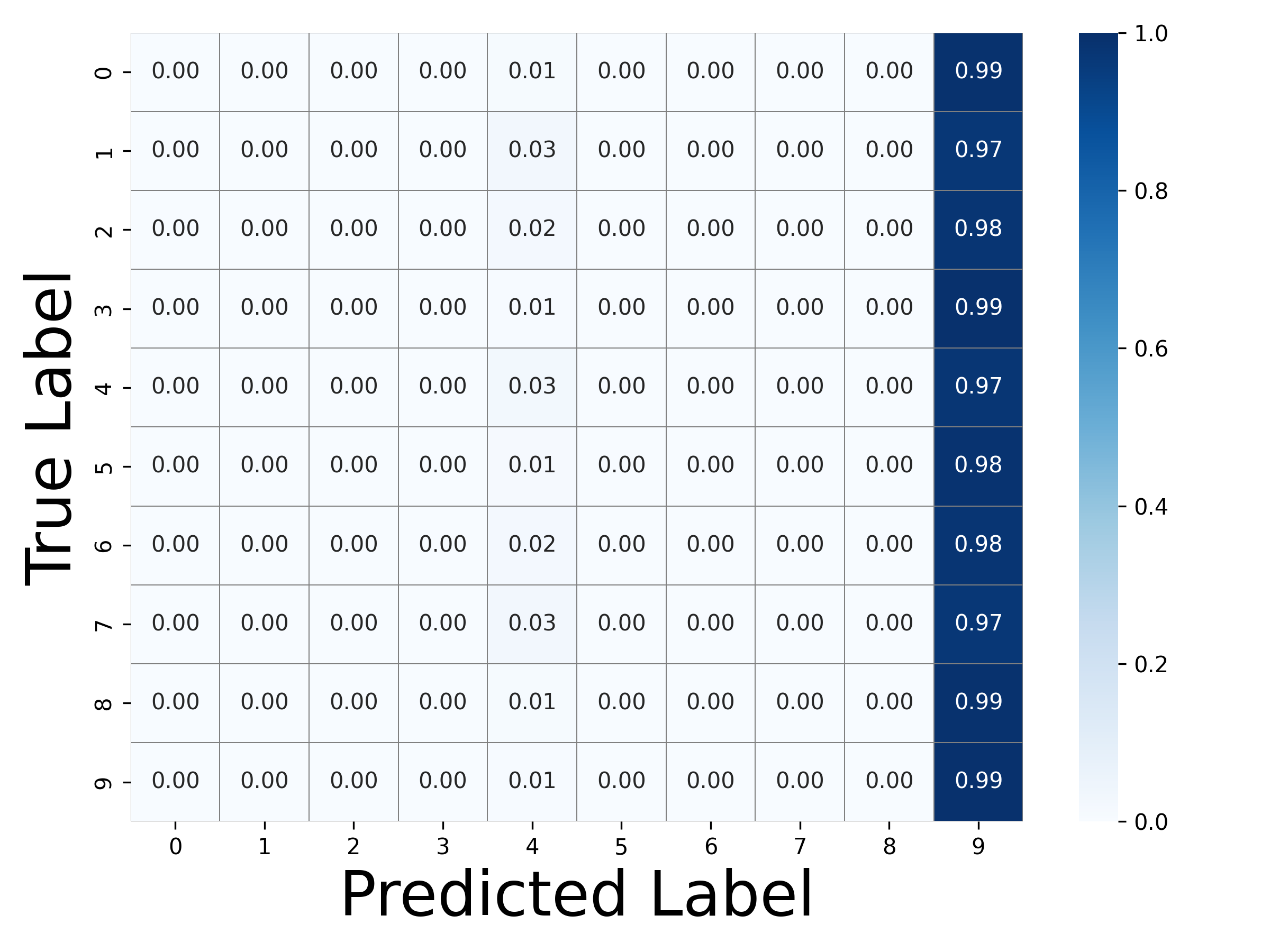}
            \end{minipage}
            &
            \begin{minipage}{0.20\columnwidth}
                \centering
                \includegraphics[width=\linewidth]{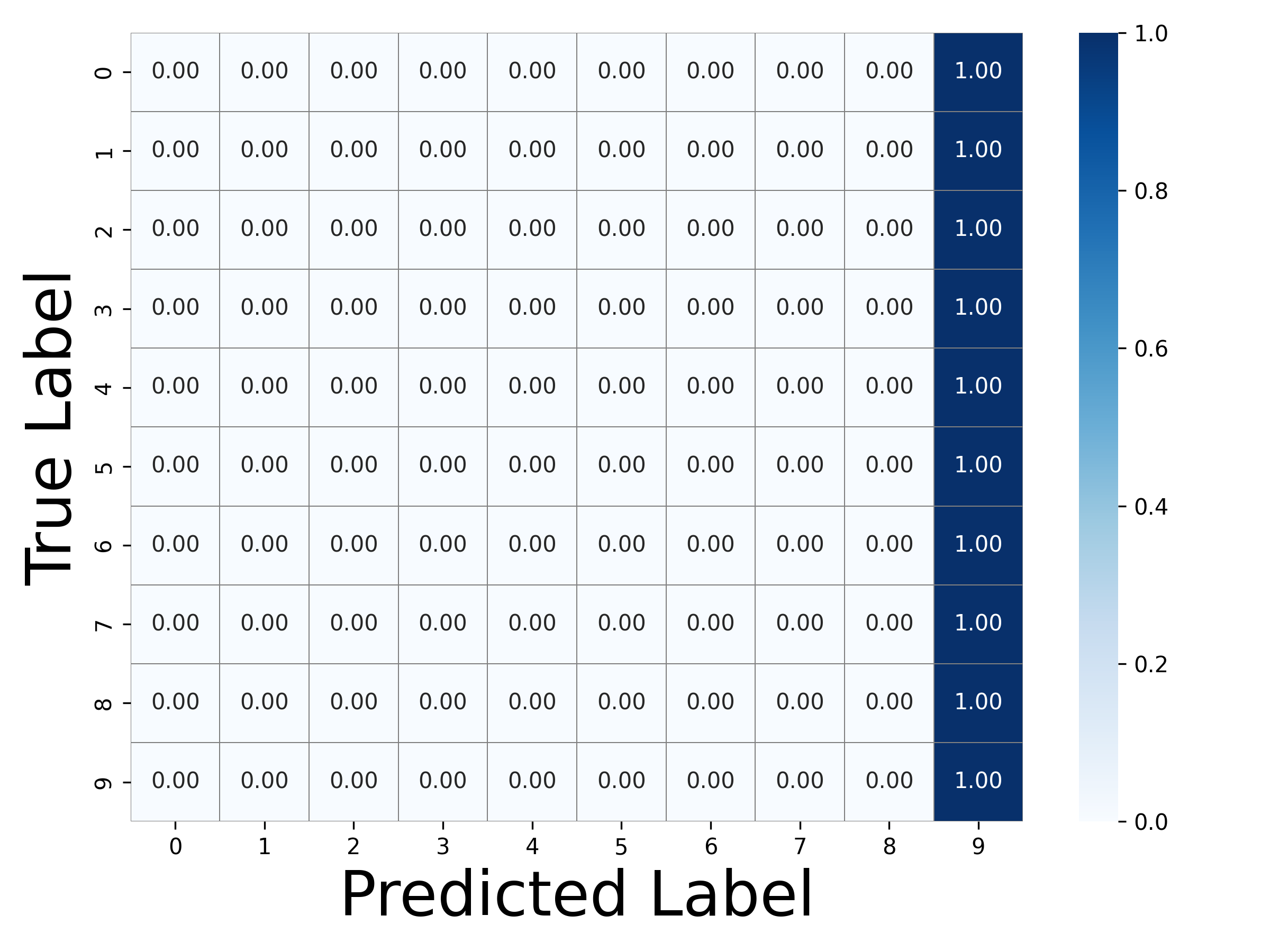}
            \end{minipage}
            &
            \begin{minipage}{0.20\columnwidth}
                \centering
                \includegraphics[width=\linewidth]{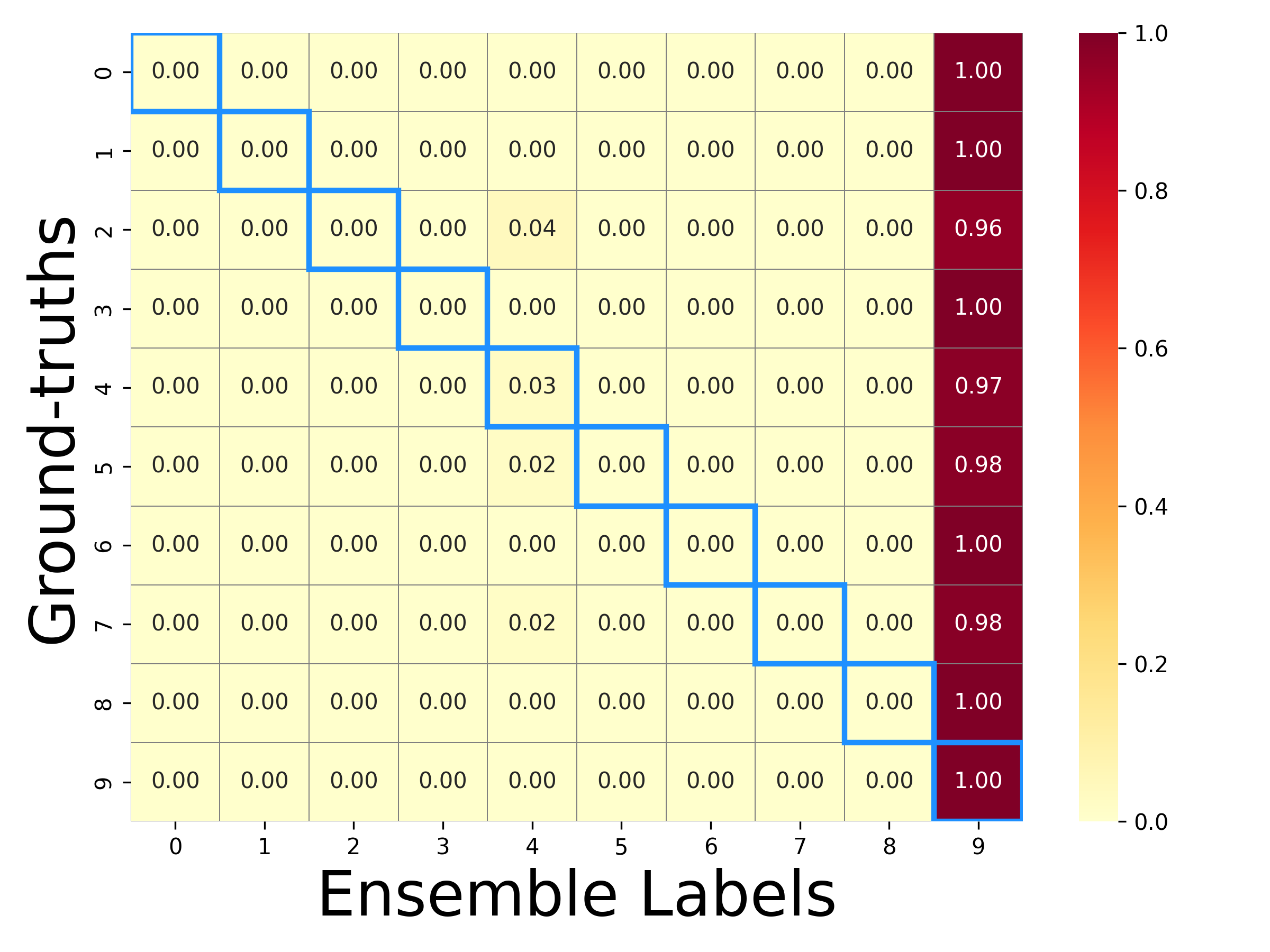}
            \end{minipage}

        \end{tabular}

        \caption{CIFAR-10}
        \label{fig:cifar_client_ensemble_matrix}
    \end{subfigure}

    \caption{\textbf{Evolution of Fed-OOD clients} at MSP@$\rho=0.95$ under the \texttt{scratch} training regime under a strict non-IID ($\alpha \approx 0$) scenario. (a) MNIST and (b) CIFAR-10, where for each subfigure, rows 1 and 2 correspond to communication rounds 10 and 1000, respectively; columns 1 to 4 show the confusion matrices of clients 1, 2, 4, and 6, respectively. Column 5 corresponds to ensemble label fidelity compared against the ground truths of proxy samples for offline analysis only.}
    \label{fig:client_ensemble_matrix}
\end{figure}

\begin{figure*}[!p]
    \centering
    \begin{subfigure}{0.95\columnwidth}\centering\includegraphics[width=\linewidth, trim={0 0 0.6cm 1cm},clip]{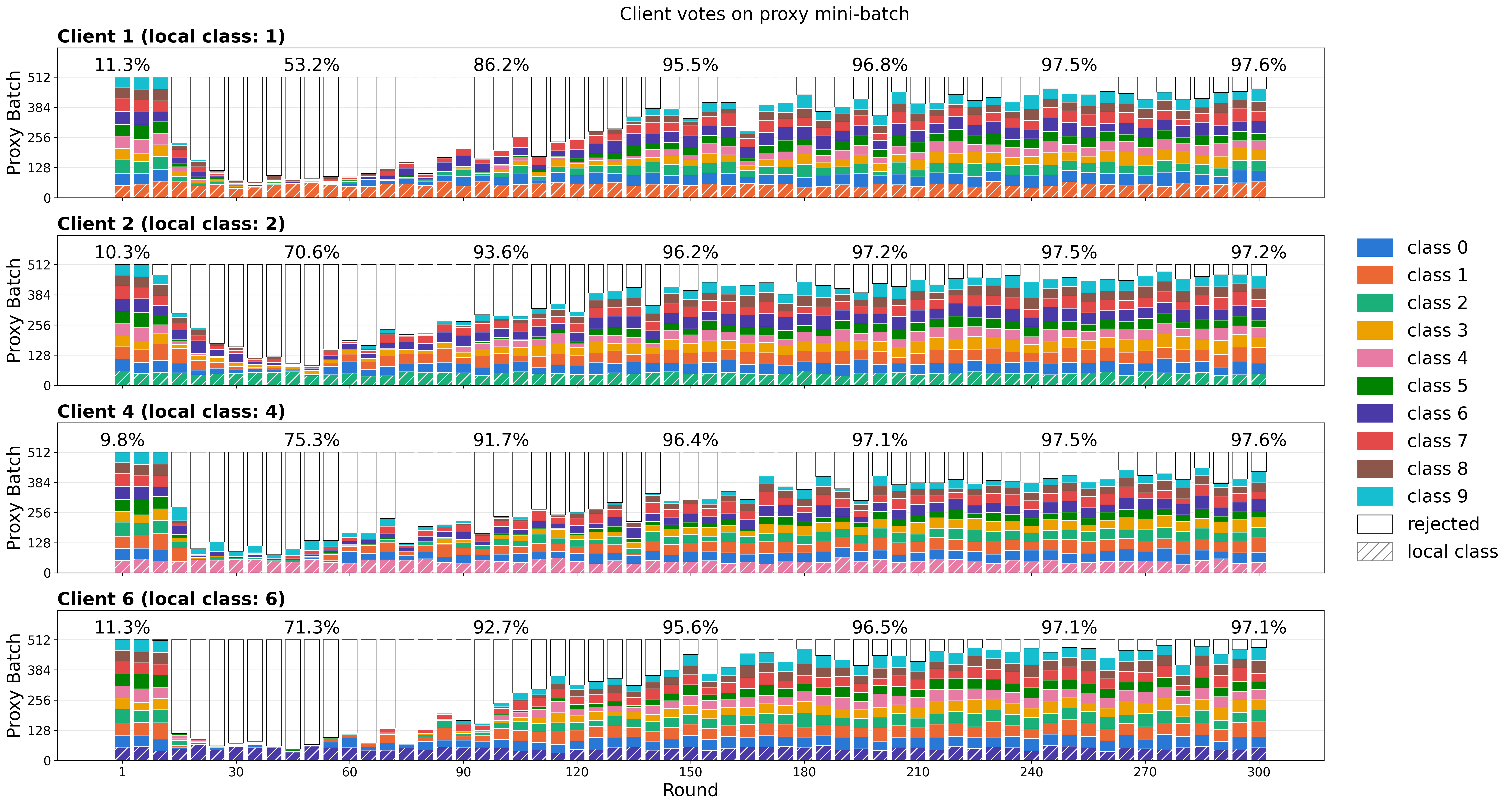}
        \label{fig:voting_mnist}
        \caption{MNIST}
    \end{subfigure}
    \vfill
    \begin{subfigure}{0.95\columnwidth}\centering\includegraphics[width=\linewidth, trim={0 0 0.6cm 1cm},clip]{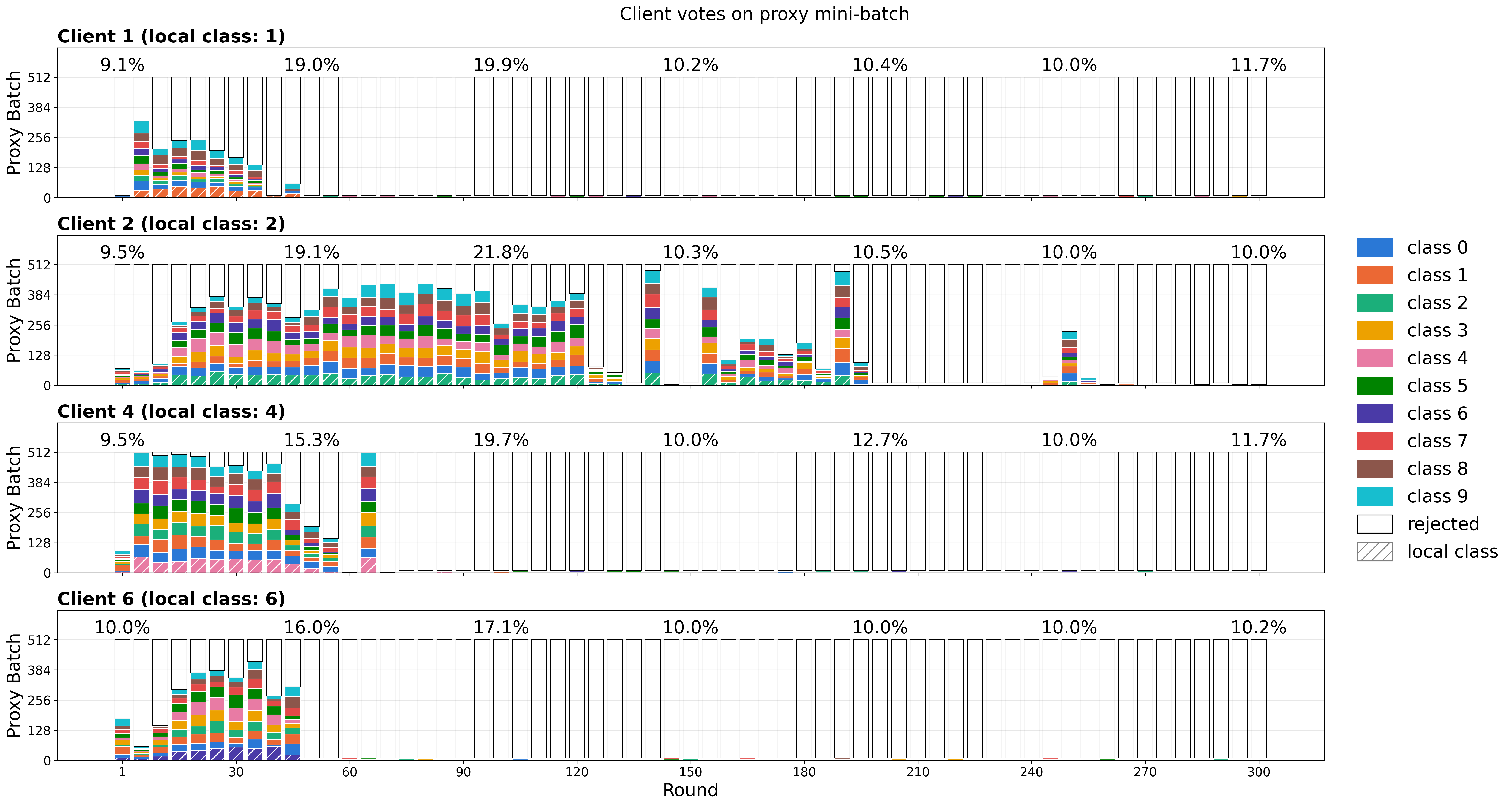}
        \label{fig:voting_cifar10}
        \caption{CIFAR-10}
    \end{subfigure}

    \caption{Evolution of client-side filtering in Fed-OOD at MSP@$\rho=0.95$ using the \texttt{scratch} regime under a strict non-IID ($\alpha \approx 0$) scenario. (a) MNIST and (b) CIFAR-10, where each row represents clients 1, 2, 4, and 6 (top to bottom). Each bar corresponds to one proxy mini-batch (\num{512}) plotted with a step size of 5 communication rounds. Colored segments show accepted proxy samples; no color denotes rejected samples, and the hatched segment marks the client’s local class. Individual test accuracy is shown for every $50^{\text{th}}$ round above the stacked bar chart. Early multi-class acceptance reflects poor score calibration, whereas later non-local acceptance indicates knowledge acquired through distillation.}
    \label{fig:voting}
\end{figure*}

\subsection{What Governs Distillation?}
Figure~\ref{fig:client_ensemble_matrix} reveals that the distillation quality in Fed-OOD is primarily governed by \emph{ensemble labels} generated by clients on proxy data. For MNIST, the ensemble agreement with the proxy ground truth (diagonal) improves from approximately 36.8\% at round \num{10} to 98.6\% at round \num{1000}. The client confusion matrices evolve accordingly, progressing from highly biased predictions on the local class to nearly diagonal structures, indicating that once the ensemble becomes accurate, the distillation enables clients to learn knowledge about classes absent from their local datasets. CIFAR-10 clearly exhibits mode collapse behavior. Ensemble agreement decreases from approximately 18.3\% to 10.0\% across the observed rounds, while both the ensemble and client predictions increasingly concentrate on a randomly dominated class, suggesting that less accurate ensemble supervision leads to slower/incorrect knowledge transfer.

\paragraph{The earlier distillation rounds are important:} The proxy-vote trajectories in Figure~\ref{fig:voting} further reveal three distinct stages under strict non-IID. During the initial rounds, client models are poorly calibrated on their local-ID samples and the ID/OOD score distributions for proxy samples are weakly separated; consequently, most clients initially accept nearly the entire proxy batch. As local training progresses, each client specializes in its local class, and the filtering decisions become more discriminative, causing accepted proxy samples to concentrate around the client's local class and improving test accuracy. For MNIST, subsequent distillation then expands client competence beyond its local class, and non-local proxy classes are progressively admitted again, reflecting knowledge acquired from the ensemble rather than initial score ambiguity. This transition is substantially weaker for CIFAR-10, where rejection remains dominant and non-local acceptance is sparse and unstable. Consequently, the server never receives a sufficiently broad and reliable set of client votes to form an accurate ensemble teacher (see Fig.~\ref{fig:client_ensemble_matrix} right-most column). Repeated distillation therefore reinforces the resulting bias, explaining the severe degradation of Fed-OOD and other FD methods on CIFAR-10 under strict non-IID conditions in Table~\ref{tab:sota_comparison}. This performance degradation pertains to high inter-class similarity among samples from different classes.
This can be measured by leveraging the off-diagonal energy share of the normalized similarity between classes. Our reported inter-class similarity among samples from different classes using Euclidean distance is: Imagenette (74.65\%), CIFAR10 (72.08\%), MNIST (57.50\%), FashionMNIST (55.67\%), and SVHN (55.22\%).
Under a strict non-IID setting, the classifier is itself trained on a very limited subset of the global label space, and the known overconfidence of neural classifiers on OOD inputs~\cite{nguyen2015deep} becomes more pronounced. Consequently, high inter-class energy proxy samples produce confident logits or activations, and the resulting ID threshold therefore admits unreliable proxy predictions or rejects useful knowledge, as observed in Figure~\ref{fig:voting}.

\paragraph{Key Takeaway: What Governs Distillation?}
The performance of Fed-OOD and other FD methods in Table~\ref{tab:sota_comparison} depends on several factors that must work synergistically to enable high-quality distillation across clients. However, the main takeaway is that when OOD filtering allows competent clients to construct accurate ensemble labels, distillation propagates reliable knowledge to clients whose local datasets contain only a restricted label subset, as observed for MNIST and FashionMNIST. Conversely, when the ensemble is systematically incorrect (strict non-IID case of CIFAR-10), the same distillation mechanism propagates and amplifies erroneous knowledge. This issue can be mitigated in two ways: (1) \textit{Pretrained backbones} from the same distribution can mitigate this issue, as seen in the case of Imagenette. Despite having high off-diagonal energy of 74.65\%, the pretrained ImageNet-1K backbone helps in differentiating ID and OOD proxy samples under strict non-IID ($\alpha \approx 0$); and (2) \textit{Feature extractors} could help in identifying useful features to guide OOD detection methods. EdgeFD~\cite{edgefd} and Selective-FD~\cite{shao2024selective} utilize this approach to help their DREs to differentiate high inter-class energy proxy samples for effective OOD detection. Hence, effective OOD filtering is critical for rejecting individual OOD predictions and maintaining sufficiently accurate ensemble labels as a teacher throughout federated training.

\subsection{Is Fed-OOD Really Lightweight on Edge Platforms?}
\begin{figure}[!b]
    \centering
    \begin{subfigure}[b]{0.49\columnwidth}\centering\includegraphics[width=\linewidth, trim={0 2.1cm 0 0}, clip]{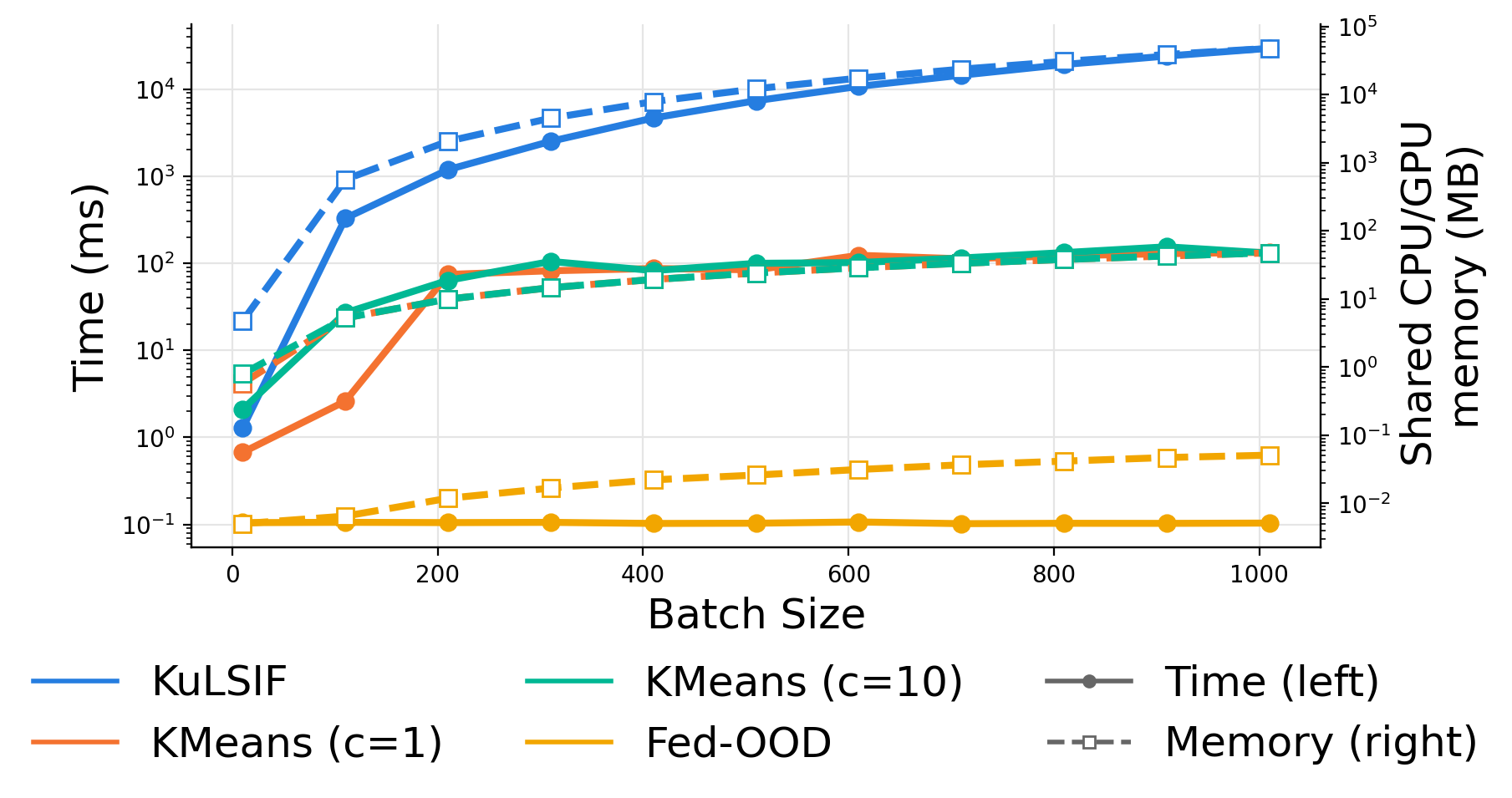}\end{subfigure}
    \begin{subfigure}[b]{0.49\columnwidth}\centering\includegraphics[width=\linewidth, trim={0 2.1cm 0 0}, clip]{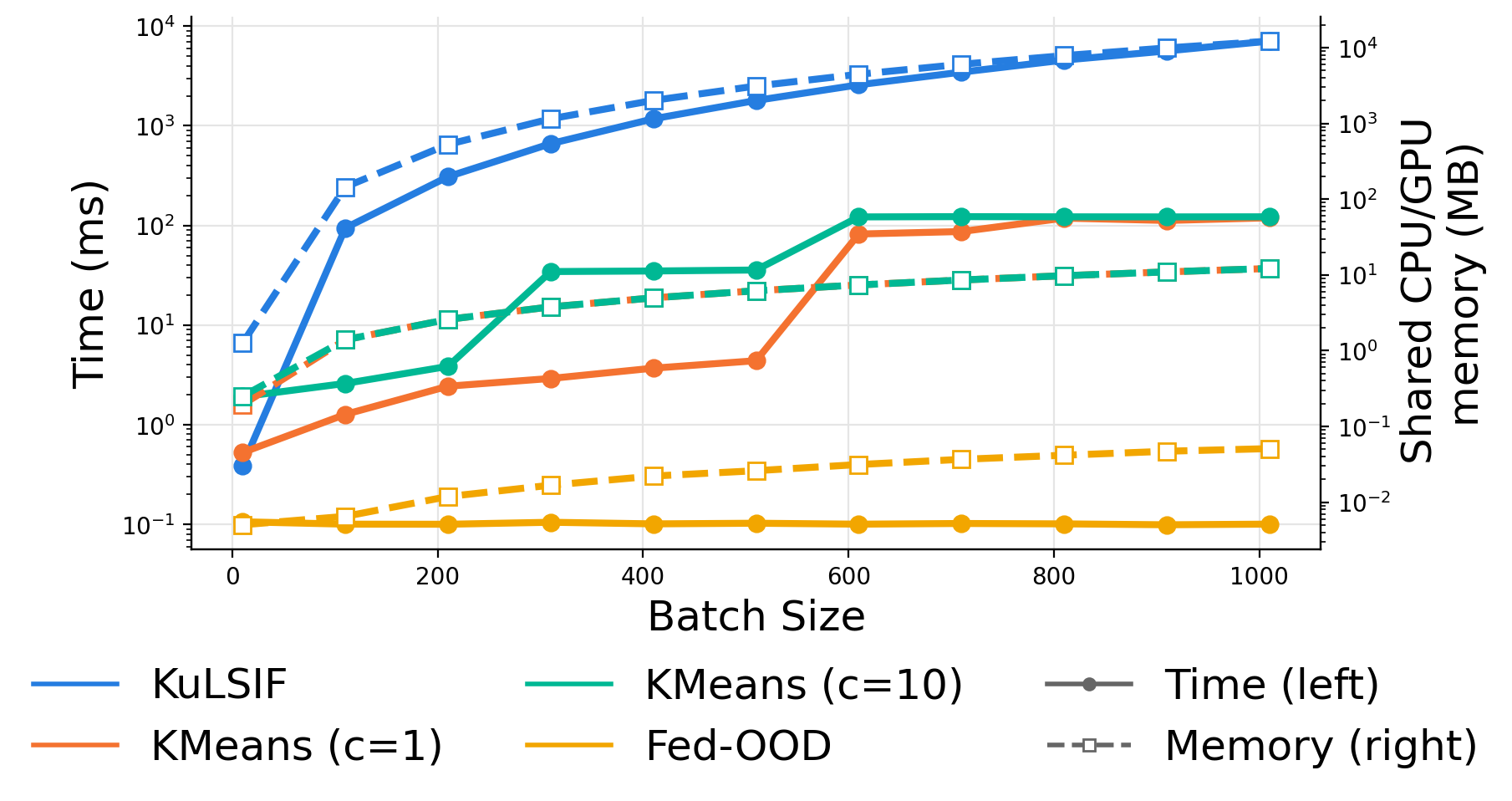}\end{subfigure}
    \begin{subfigure}[b]{0.49\columnwidth}\centering\includegraphics[width=\linewidth]{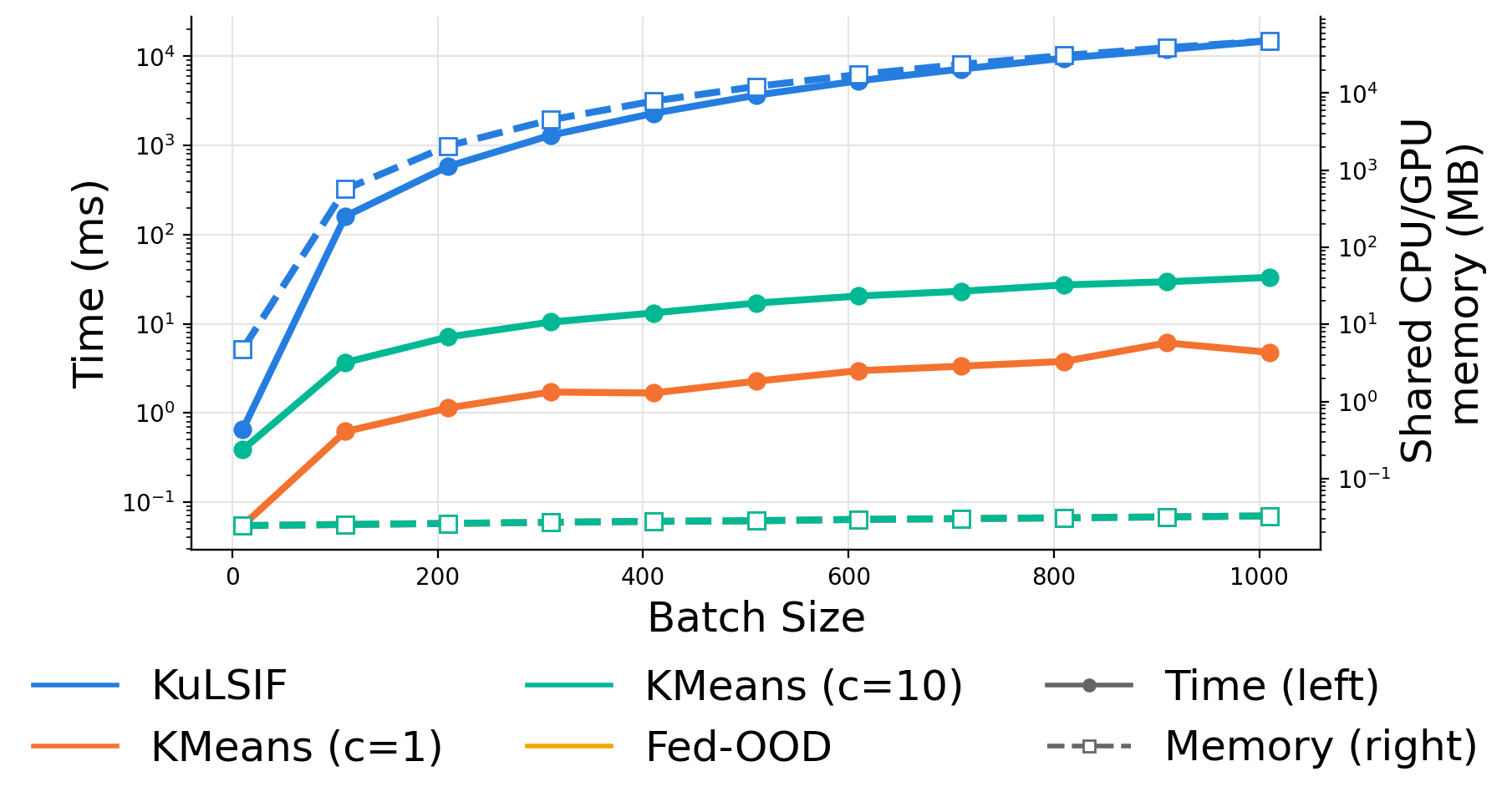}
        \caption{CIFAR-10}
    \end{subfigure}
    \begin{subfigure}[b]{0.49\columnwidth}\centering\includegraphics[width=\linewidth]{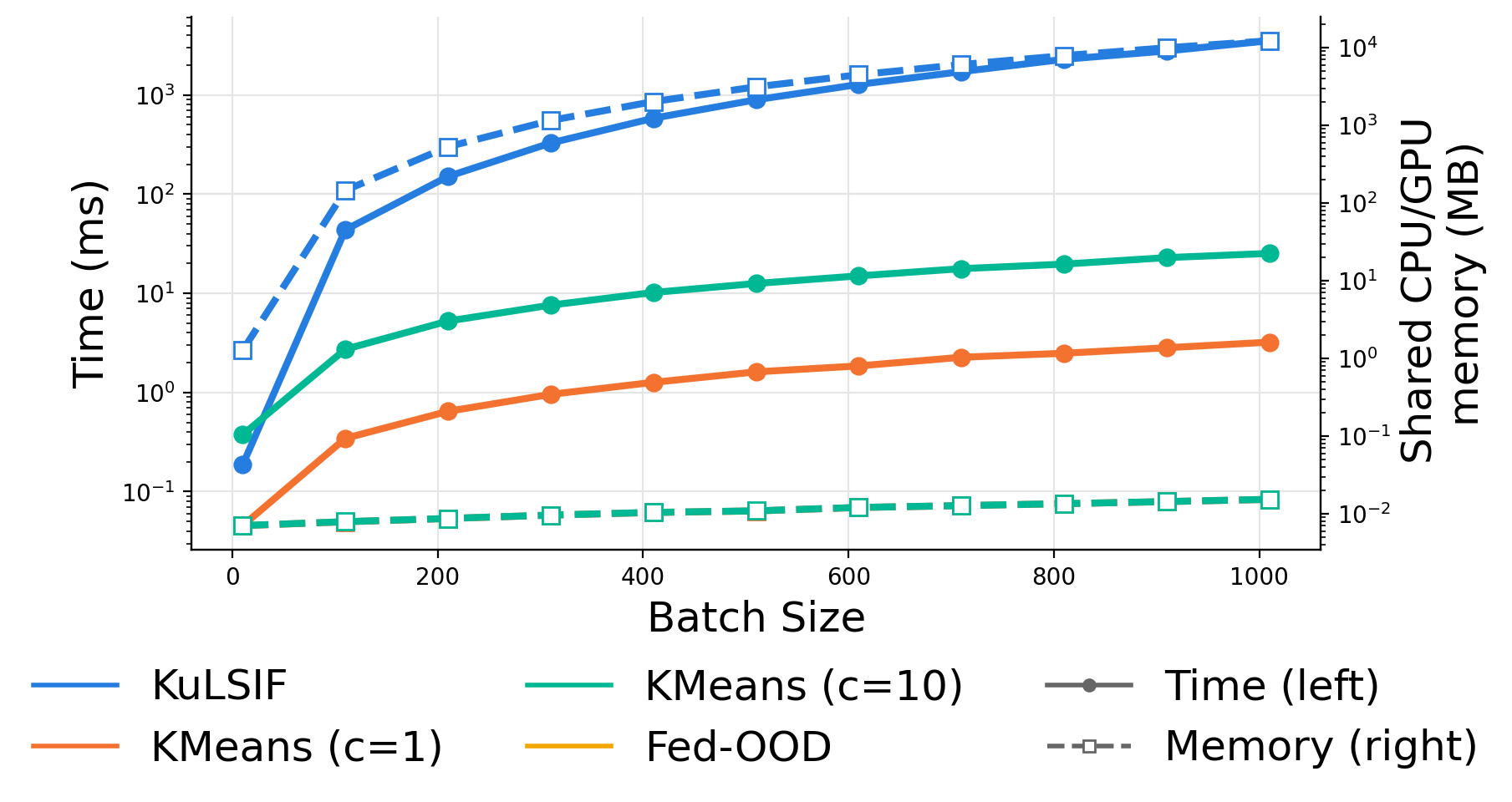}
        \caption{MNIST/FashionMNIST}
    \end{subfigure}
    \caption{Execution time (solid, left axis) and peak shared CPU/GPU memory (dashed, right axis) of client-side filtering methods on an NVIDIA H200 server. Top row: distribution learning (threshold calibration for Fed-OOD using MSP); bottom row: ID/OOD estimation of proxy samples.
    }
    \label{fig:profil_h200}
\end{figure}

We benchmarked the post-hoc filtering of Fed-OOD against KuLSIF-DRE~\cite{KulSIF} and KMeans-DRE~\cite{edgefd}, which are used by two state-of-the-art FD baselines, Selective-FD~\cite{shao2024selective} and EdgeFD~\cite{edgefd}, respectively. Table~\ref{tab:ood_complexity} summarises their asymptotic cost. KuLSIF-DRE constructs kernel matrices and inverts an $m \times m$ matrix, giving cubic time in the auxiliary set size, while its reference implementation materializes pairwise difference tensors whose space grows with $m^2d$. KMeans-DRE represents the local distribution with $c$ centroids, yielding linear dependence on $n$ for fixed $i_k$, $c$, and $d$. Fed-OOD removes the distribution estimator altogether: ID scores are computed from logits produced during local training, so calibration costs $\mathcal{O}(nL + n\log n)$ and filtering a proxy batch of $t$ samples costs $\mathcal{O}(tL)$. Since $K$ is the number of output classes, Fed-OOD's filtering cost is independent of the input dimensionality $d$. Figure~\ref{fig:profil_h200} verifies these trends for batch sizes of up to \num{1000} samples on an NVIDIA H200 server. During distribution learning, the batch size denotes the local samples used to fit the estimator, with an equally sized auxiliary set for KuLSIF-DRE; during estimation, it denotes the proxy samples evaluated for ID/OOD membership. Because NVIDIA Jetson modules use a single memory pool shared by the CPU and GPU, we report the sum of CPU and GPU memory, which projects directly to the footprint on these devices. KuLSIF-DRE's memory grows quadratically and exceeds \qty{10000}{\mega\byte}, whereas KMeans-DRE and Fed-OOD grow linearly; Fed-OOD calibration remains near \qty{0.1}{\milli\second} and below \qty{1}{\mega\byte} at every batch size.

\begin{table}[t]
\centering
\caption{Time and space complexity of client-side OOD filtering methods, where $n$ denotes local ID samples, $m$ auxiliary samples, $t$ proxy samples, $d$ input/feature dimensionality, $c$ KMeans centroids, $i_k$ KMeans iterations, and $K$ the number of output classes. Space excludes input data storage. ($\ast$) Confidence scores are computed from logits produced during local training; therefore, Fed-OOD requires no separate distribution-model learning stage. ($\dagger$) The reference KuLSIF-DRE implementation materializes pairwise difference tensors, raising its space to $\mathcal{O}(m^2d+n(n+m)d)$ for learning and $\mathcal{O}(t(n+m)d)$ for estimation.}
\label{tab:ood_complexity}
\begin{tabular}{l@{\hspace{6em}}c@{\hspace{4em}}c}
\toprule
\textit{Method / Phase} & \textit{Time} & \textit{Space} \\
\midrule
\multicolumn{3}{l}{\textbf{KuLSIF-DRE}}\\
Learning &
$\mathcal{O}(m^3+m^2d+n(n+m)d)$ &
$\mathcal{O}(m^2+n(n+m))$\textsuperscript{$\dagger$} \\
Estimation &
$\mathcal{O}(t(n+m)d)$ &
$\mathcal{O}(t(n+m))$\textsuperscript{$\dagger$} \\
\midrule
\multicolumn{3}{l}{\textbf{KMeans-DRE}}\\
Learning &
$\mathcal{O}(i_k\cdot~n\cdot~c\cdot~d)$ &
$\mathcal{O}(c\cdot~d+n)$ \\
Estimation &
$\mathcal{O}(t\cdot~c\cdot~d)$ &
$\mathcal{O}(c\cdot~d+t)$ \\
\midrule
\multicolumn{3}{l}{\textbf{Fed-OOD (Confidence/MSP)}}\\
Threshold calibration &
$\mathcal{O}(n\cdot~L+n\log n)$\textsuperscript{$\ast$} &
$\mathcal{O}(n)$ \\
Estimation &
$\mathcal{O}(t\cdot~L)$ &
$\mathcal{O}(t+L)$ \\
\bottomrule
\end{tabular}
\end{table}

Table~\ref{tab:profiling_agx} reports the corresponding costs on an NVIDIA Jetson AGX Orin at the proxy batch size of 512 used in our experiments, and confirms both analyses. The forward pass that produces logits on proxy samples, common to all FD clients, is excluded for every method; Fed-OOD reuses its logits for scoring. KuLSIF-DRE requires \qty{3.1}{\giga\byte} on MNIST/FashionMNIST and \qty{12.3}{\giga\byte} on CIFAR-10, matching its $m^2d$ space and the four-fold increase of $d$ from 784 to 3072; its learning time grows by the same factor (\qtyrange{4.5}{17.8}{\second}), indicating that the $m^2d$ term dominates at this scale. KMeans-DRE learning memory likewise scales with $d$ (\qtyrange{6.2}{24.1}{\mega\byte}), and its estimation time grows with both $d$ and $c$ (\qtyrange{3.9}{5.7}{\milli\second} for $c=1$, and \qtyrange{25.5}{39.2}{\milli\second} for $c=10$), as $\mathcal{O}(tcd)$ predicts. In contrast, Fed-OOD calibrates its threshold in \qtyrange{0.50}{1.27}{\milli\second}, \numrange{20}{130}$\times$ faster than KMeans-DRE learning and over 3500$\times$ faster than KuLSIF-DRE, and filters a proxy batch in \qtyrange{0.13}{0.46}{\milli\second}, \numrange{8}{44}$\times$ faster than KMeans-DRE ($c=1$) and over 4800$\times$ faster than KuLSIF-DRE, with memory of at most \qty{1.11}{\mega\byte} in both phases. Both costs are nearly identical across datasets, as expected, since they depend on $K$ rather than $d$. ReAct is the most expensive post-hoc method because it additionally retains penultimate-layer activations to estimate $c_i$ and recomputes the final layer on the rectified activations. These measurements determine their feasibility on edge platforms. For instance, considering \qty{1.5}{\giga\byte} per Jetson module reserved for the OS and CUDA runtime, KuLSIF-DRE's quadratic memory limits one call to about \num{460} samples on the \qty{4}{\giga\byte} Orin Nano and \num{3300} on the \qty{128}{\giga\byte} Thor T5000 for MNIST/FashionMNIST, and \num{230}-\num{1660} for CIFAR-10. Consequently, a \num{512}-sample proxy batch exceeds the \qty{4}{\giga\byte} Orin Nano on MNIST/FashionMNIST and requires at least a \qty{16}{\giga\byte} module on CIFAR-10. In contrast, KMeans-DRE and Fed-OOD scale linearly, processing over \num{50000} samples even on the smallest module, and remain deployable across the entire Jetson family.

\subsection{When is Fed-OOD Applicable?}
Fed-OOD is particularly relevant when sharing model parameters is restricted or undesirable. Conventional FL relies on parameter aggregation and therefore assumes same model architectures and that participants are willing to expose their model weights to a coordinating server. This assumption may not hold when the model itself represents a proprietary or key commercial asset (OpenAI-ChatGPT, Anthropic-Claude, etc.). For instance, collaborative learning among independently developed LLMs, SLMs, or agentic AI systems could involve participants that can exchange inputs, outputs, or task-specific knowledge, but cannot share their underlying models. In such settings, prediction-level knowledge exchange provides a practical alternative to parameter-level federation. A second use case arises when \emph{model heterogeneity is unavoidable}. Edge devices may differ substantially in compute capability, memory, and energy budget, naturally leading to different model architectures~\cite{mujtaba2022low} and making FL-based methods inapplicable. Therefore, the choice between FL and FD should follow the design choices and deployment constraints. When models can be shared and parameter aggregation is acceptable, conventional FL remains a natural choice. When model sharing is restricted, or architectural heterogeneity is intrinsic to the system, FD provides an alternative collaborative-learning mechanism, while Fed-OOD further addresses the reliability and edge-computation costs associated with proxy-based knowledge exchange under non-IID settings.

\begin{table}[t]
\centering
\caption{Average memory and computation profiling on NVIDIA \num{64}GB Jetson AGX Orin with a batch size of 512, also used in our experiments. Distribution-learning time and memory correspond to the explicit fitting stage required by DRE-based methods, whereas estimation time and memory correspond to proxy-sample ID/OOD evaluation. Fed-OOD requires no separate distribution-learning stage; we report values from its ID calibration during local training. For all methods, the forward pass that produces logits on proxy samples is excluded; Fed-OOD reuses its for ID/OOD evaluation.}
\label{tab:profiling_agx}
\resizebox{\columnwidth}{!}{%
\begin{tabular}{llcccc}
\toprule
\textit{Dataset} &
\textit{Method} &
\textit{Learning Time (ms)} &
\textit{Estimation Time (ms)} &
\textit{Learning Memory (MB)} &
\textit{Estimation Memory (MB)} \\
\midrule
MNIST/FashionMNIST & KuLSIF-DRE & $4465.3$ & $2253.8$ & $3142.0$ & $3142.0$ \\
MNIST/FashionMNIST & KMeans-DRE (c=1) & $26.87$ & $3.89$ & $6.20$ & $0.01$ \\
MNIST/FashionMNIST & KMeans-DRE (c=10) & $28.96$ & $25.46$ & $6.20$ & $0.01$ \\
MNIST/FashionMNIST & Fed-OOD (MSP, EBO, ReAct) & $0.54, 0.70, 1.27$ & $0.14, 0.28, 0.46$ & $0.02, 0.04, 1.11$ & $0.02, 0.02, 1.11$ \\ \midrule
CIFAR-10 & KuLSIF-DRE & $17842.8$ & $8951.9$ & $12294.0$ & $12294.0$ \\
CIFAR-10 & KMeans-DRE (c=1) & $64.94$ & $5.71$ & $24.11$ & $0.02$ \\
CIFAR-10 & KMeans-DRE (c=10) & $64.66$ & $39.16$ & $24.11$ & $0.02$ \\
CIFAR-10 & Fed-OOD (MSP, EBO, ReAct) & $0.50, 0.72, 1.27$ & $0.13, 0.27, 0.46$ & $0.02, 0.04, 1.11$ & $0.02, 0.04, 1.11$ \\
\bottomrule
\end{tabular}%
}
\end{table}

Proxy data is a critical factor influencing the performance of many FD methods. However, proxy construction is not standardized across the literature, which broadly distinguishes FD methods into data-free and data-based approaches~\cite{qin2024knowledge}. Data-free methods generate synthetic proxy samples, typically using generative models on the server, whereas data-based methods rely on real samples obtained from publicly available datasets or subsets of clients' local data. Publicly sourced proxy data may exhibit distributional mismatch with clients' private data, potentially leading to catastrophic forgetting or inaccurate knowledge transfer~\cite{alballa2023first}. Consequently, constructing the proxy dataset from a small subset of client data has been widely adopted in existing FD studies~\cite{FedMD,FedED,DS-FL,fedaux,sattler22,bistritz2020distributed,edgefd,shao2024selective,fedadas}. Moreover, imbalanced class representation in the proxy dataset may bias the knowledge transferred during distillation~\cite{shao2024selective}. From a privacy perspective, exchanging prediction-level information rather than model parameters can reduce the practical attack surface compared with parameter-sharing FL, as shown in prior work~\cite{shao2024selective}. However, \emph{logit sharing should not be regarded as providing guaranteed privacy}. Recent attacks~\cite{xiao2024privacy} demonstrate that an active malicious server can recover class-level information by adaptively injecting generated proxy samples and repeatedly querying client-specific logits. Therefore, the privacy guarantees of both FL and FD ultimately depend on the assumed adversarial capabilities and threat model. Our work primarily focuses on improving knowledge distillation quality across clients and addressing practical deployment challenges for FD in resource-constrained edge environments. Future work will extend Fed-OOD to more sophisticated OOD detection methods~\cite{muller2025mahalanobis++,guglielmo2026ranked} and investigate server-side ensemble strategies for proxy predictions to further improve distillation quality under severe non-IID conditions.

\section{Methods}
\label{sec:methodology}
ML models tend to deliver overconfident predictions on samples that are OOD relative to their ID training data~\cite{hendrycks2016baseline, nguyen2015deep}. If these OOD inputs are assigned high-confidence soft labels, the resulting ensemble labels aggregated on the server will be corrupted by spurious predictions, degrading knowledge transfer and ultimately driving mode collapse. Let each client model $M_i$ train only on its local dataset \(D_i\), which under a Dirichlet non-IID split (\(\alpha \ll 1\)) may contain samples from a subset of all classes, while the remaining constitute OOD samples with respect to $D_i$.

Fed-OOD employs three well-known post-hoc OOD detection methods (MSP, EBO, and ReAct) without modifying the client's model architecture or training objective. First, ID scores are calculated during local training on sampled mini-batches from $D_i$. These local ID scores define the client-specific reference distribution to calibrate the ID threshold ($\delta_i$). During a communication round, the same scoring function is applied to proxy samples to classify them as ID or OOD based on the ID threshold.

\paragraph{Maximum Softmax Probability (MSP)~\cite{hendrycks2016baseline}.} For a client model $M_i$ with logits $f^{(i)}(\mathbf{x}) \in \mathbb{R}^K$, the predicted probability of class $k$ is given by the softmax function:
\begin{equation}
    p(y = k \mid \mathbf{x}; M_i) =
    \frac{\exp\!\left(f_k^{(i)}(\mathbf{x})\right)}
    {\sum_{j=1}^{K} \exp\!\left(f_j^{(i)}(\mathbf{x})\right)} \,.
    \label{eq:softmax}
\end{equation}

\noindent MSP is based on the observation that ID samples generally receive higher maximum softmax probabilities than OOD samples. Fed-OOD therefore computes the MSP score on the client's local ID samples as $S_{\text{MSP}}(\mathbf{x}; M_i) = \max_{k \in \{1,\dots, K\}} p(y = k \mid \mathbf{x}; M_i)$, and uses the resulting score distribution to calibrate the client-specific ID threshold to be used on proxy samples for ID/OOD filtering.

\paragraph{Energy-based OOD (EBO)~\cite{liu2020energy}.} For an input $\mathbf{x}$,the Helmholtz free energy can be expressed as:

\begin{equation}
    E(\mathbf{x}; M_i) =
    -T \cdot \log \sum_{k=1}^{K}
    \exp\left(\frac{f_k^{(i)}(\mathbf{x})}{T}\right),
    \label{eq:energy}
\end{equation}

\noindent where $T$ is the temperature parameter. ID samples typically exhibit lower energy than OOD samples. To maintain a common convention across Fed-OOD, where larger scores indicate stronger ID membership, we use the negative of this energy: $S_{\text{EBO}}(\mathbf{x}; M_i) = -E(\mathbf{x}; M_i)$. Fed-OOD evaluates $S_{\text{EBO}}$ on the client's local data to obtain an ID score distribution, which it uses to calibrate the ID threshold. Proxy samples are then scored using the same function and compared against this threshold.

\paragraph{Rectified Activation (ReAct)~\cite{sun2021react}.} ReAct operates on the penultimate-layer activations $\mathbf{h}(\mathbf{x}) \in \mathbb{R}^h$, exploiting the tendency of OOD inputs to produce unusually large activations. These activations are truncated element-wise at an upper threshold $c_i$:

\begin{equation}
    \bar{\mathbf{h}}(\mathbf{x}) =
    \text{ReAct}(\mathbf{h}(\mathbf{x}); c_i) =
    \min(\mathbf{h}(\mathbf{x}), c_i).
    \label{eq:react_a}
\end{equation}

\noindent In Fed-OOD, $c_i$ is calibrated directly from the client's local ID activations during local training over the sampled mini-batches:

\begin{equation}
    c_i =
    \text{Quantile}_{p/100}
    \left(
    \{\mathbf{h}(\mathbf{x})_j :
    \mathbf{x} \in D_i,\,
    j = 1,\dots,h\}
    \right),
    \label{eq:react_b}
\end{equation}

\noindent where $p=90$. The rectified representation produces \(\bar{f}^{\text{ReAct}}(\mathbf{x}) = W^{\top}\bar{\mathbf{h}}(\mathbf{x}) + \mathbf{b},\) from which the ReAct score is computed as $S_{\text{ReAct}}(\mathbf{x}; M_i) = T \cdot \log \sum_{k=1}^{K} \exp\left(\bar{f}_k^{\text{ReAct}}(\mathbf{x})/T\right)$. As in MSP and EBO, Fed-OOD first evaluates this score on the client's local ID data to calibrate its acceptance threshold, then applies the same scoring function to proxy samples. ReAct additionally suppresses abnormally large activations before scoring, which can increase the separation between ID and OOD inputs.

\begin{algorithm}[t]
\caption{Fed-OOD Framework}
\label{alg:edgefd2}
\footnotesize
\begin{algorithmic}[1]

\Require
Client datasets $\{D_i\}_{i=1}^{N}$,
heterogeneous client models $\{M_i\}_{i=1}^{N}$ for \enquote{$K$} class classification,
number of clients $N$,
proxy data $D_{\mathrm{pub}}$,
communication rounds $R$,
local training steps $E_{\mathrm{local}}$,
distillation steps $E_{\mathrm{distill}}$,
TPR target $\rho$,
and OOD method $\phi \in \{\mathrm{MSP},\mathrm{EBO},\mathrm{ReAct}\}$.
\vspace{0.3em}
\Procedure{CommunicationRounds}{}
    \For{$t=1,2,\ldots,R$}
        \State $\Call{LocalTraining}{E_{\mathrm{local}},\phi,\rho}$
        \State  $\Call{FilterOOD}{\phi}$
        \State $y^{t}_{\mathrm{pub}}\gets\Call{ServerEnsembleLabels}{\{D_{\mathrm{pub}}^{i}\}_{i=1}^{N}}$
        \State $\Call{SendToClients}{N,y_{\mathrm{pub}}^{t}}$
        \State $\Call{KnowledgeDistillation}{E_{\mathrm{distill}}}$
    \EndFor
\EndProcedure
\vspace{0.3em}

\Function{LocalTraining}{$E_{\mathrm{local}},\phi,\rho$}
    \For{each client $i\in\{1,\ldots,N\}$ \textbf{in parallel}}
        \State $S_i\gets[\,]$
        \For{$e=1,2,\ldots,E_{\mathrm{local}}$}
            \State $(X_{i}^{e},y_{i}^{e}) \gets \Call{SampleMiniBatch}{D_{i}}$
            \State $\mathit{logits} \gets \Call{TrainSupervised}{M_i, X_{i}^{e}, y_{i}^{e}}$
            \State $S_i \gets S_i \cup$ \Call{$\phi$}{$\mathit{logits}$}
        \EndFor
        \State $\delta_i\gets\Call{Quantile}{\mathbf{S}_i,1-\rho}$
    \EndFor
\EndFunction
\vspace{0.3em}

\Function{FilterOOD}{$\phi$}
    \State $I_{t}\gets\Call{ServerSelectRandomIndices}{B,D_{\mathrm{pub}}}$
    \For{each client $i\in\{1,\ldots,N\}$ \textbf{in parallel}}
        \State $D_{\mathrm{pub}}^{t}\gets D_{\mathrm{pub}}[I_{t}]$
        \State $\mathit{logits,~softmax\_logits} \gets \Call{Inference}{M_i, D_{\mathrm{pub}}^{t}}$
        \State $s_i \gets$ \Call{$\phi$}{$\mathit{logits}$}        
        \State $D_{\mathrm{pub}}^{i}[b] \gets []$
        \For{$b=1,2,\ldots,B$}
            \State \(D_{\mathrm{pub}}^{i}[b] \gets \mathit{softmax\_logits}~[b]~\textbf{if}~s_{b,i}\geq\delta_i~\textbf{else}~\text{0}\)
        \EndFor
        \State $\Call{SendToServer}{i,D_{\mathrm{pub}}^{i}}$
    \EndFor
\EndFunction
\vspace{0.3em}

\Function{KnowledgeDistillation}{$E_{\mathrm{distill}}$}
    \For{each client $i\in\{1,\ldots,N\}$ \textbf{in parallel}}
        \State $M_i\gets\Call{TrainDistillation}{M_i,D_{\mathrm{pub}}^{t},y^{t}_{\mathrm{pub}},E_{\mathrm{distill}}}$
    \EndFor
\EndFunction

\end{algorithmic}
\end{algorithm}

\subsection*{Fed-OOD Workflow and Algorithm}
\label{subsec:edgefd_workflow_and_algo}
The proposed framework is formalized in Algorithm~\ref{alg:edgefd2} and illustrated in Fig.~\ref{fig:fed_ood}. The framework couples $N$ clients with local data $\{D_i\}_{i=1}^{N}$ and mutually heterogeneous models $\{M_i\}_{i=1}^{N}$ with a backbone from FZ, FT, or scratch for a $K$-class classification task. Each communication round ($t$) consists of four stages (lines 1--9): local training with ID threshold calibration, client-side OOD filtering, server-side ensembling, and knowledge distillation. Clients' models $M_i$ never leave the device; only ID softmax proxy predictions are exchanged during each communication round.

\paragraph{Local training and ID threshold calibration (lines 10--20).}Each client executes $E_{\mathrm{local}}$ steps on mini-batches drawn from its local data. Subsequently, the ID scores are calculated using the chosen $\phi$ and appended to a per-round score buffer $\mathbf{S}_i$. After local training, the client sets its ID threshold $\delta_i$ to the $(1-\rho)$ empirical quantile of $S_i$, as defined in Eq.~\eqref{eq:threshold}; under the TPR95 setting ($\rho = 0.95$), this admits $95\%$ of the local samples. When $\phi=\mathrm{ReAct}$, the rectification level $c_i$ of Eq.~\eqref{eq:react_b} is recomputed from the penultimate-layer activations observed over the same mini-batches. The ID threshold ($\delta_i$) is calibrated as the model evolves during local training in the current round.

\paragraph{Client-side OOD filtering (lines 21--33).}In each round, the server samples a random index set ($I_t$) of magnitude $B$ from $D_{\mathrm{pub}}$. Each client samples $D_{\mathrm{pub}}^{t}$, performs inference, and calculates an OOD score ($s_i$) using the same $\phi$ used for ID threshold calibration. A proxy sample is ID when $s_{b, i} \geq \delta_i$. After filtering out OOD proxy samples, each client uploads softmax probabilities $D_{\mathrm{pub}}^{i}$ to the server. The server aggregates $\{D_{\mathrm{pub}}^{i}\}_{i=1}^{N}$ and constructs ensemble labels ($y^{t}_{\mathrm{pub}}$); all clients download ensemble labels for knowledge distillation (lines 5 and 6).  

\paragraph{Knowledge distillation (lines 34--38).}Using ensemble labels, each client ($i$) performs knowledge distillation on proxy data ($D_{\mathrm{pub}}^{t}$) for $E_{\mathrm{distill}}$ distillation steps. Consensus knowledge is thereby propagated through ensemble labels without any sharing of model parameters.

\noindent\textbf{Acknowledgements}\\
This work received funding from the European Union MSCA-COFUND project CRYSTALLINE (grant num. 101126571) and the Austrian Research Promotion Agency (FFG grant agreement 909989 ``AIM AT Stiftungsprofessur für Edge AI''). This work was supported by Silicon Austria Labs (SAL), owned by the Republic of Austria; the Styrian Business Promotion Agency (SFG); the federal state of Carinthia; the Upper Austrian Research (UAR); and the Austrian Association for the Electric and Electronics Industry (FEEI). This research was partially funded by the Austrian Science Fund (FWF) 10.55776/COE12. The icons in Fig. 1 are from the following websites: \url{https://icons8.com/} and \url{https://www.flaticon.com/}. \\

\bibliographystyle{unsrt}
\bibliography{references}

\noindent\textbf{Author contributions}\\
Gleb Radchenko and Radu Prodan coordinated and supervised the research project. Ahmed Mujtaba and Marc Masana jointly conceived the idea of this work. Ahmed Mujtaba implemented the models for the experiments, while Marc Masana assisted in analyzing the results. All authors contributed to writing the manuscript.\\

\noindent\textbf{Competing interests}\\
The authors declare no competing interests. \\

\noindent\textbf{Ethics declaration} \\
Not applicable. This study uses only publicly available benchmark datasets and involves no human participants, human data or animals.\\

\noindent\textbf{Materials \& Correspondence}\\
Correspondence and requests for materials should be addressed to Ahmed Mujtaba (\href{mailto:ahmed.mujtaba@silicon-austria.com}{ahmed.mujtaba@silicon-austria.com}).

\newpage
\noindent\section*{Supplementary Discussion}
\renewcommand{\tablename}{Supplementary Table}
\renewcommand{\figurename}{Supplementary Figure}
\setcounter{section}{0}
\setcounter{figure}{0}
\setcounter{table}{0}
\setcounter{equation}{0}

\section{Sensitivity to the TPR Operating Point and Backbone Training Regime}
\label{subsec:appendix_tpr_backbone}
Supplementary Table~\ref{tab:threshold_sweep} reports the complete span of target TPR $\rho$ (\(0 - 1\)). Several insights are as follows:

\paragraph{Degenerate filtering at $\rho=0$.} Setting $\rho=0$ places $\delta_i$ at the upper extreme of the local score distribution, so a proxy sample is admitted only if it scores at least as high as the most confident local sample; otherwise, it is rejected. The outcome then depends on how the OOD score of proxy samples is distributed. Because MSP is bounded and saturates at $1.0$, many confident proxy samples tie with the local maximum and are still admitted; MNIST therefore retains $97.37\%$ accuracy at $\alpha\approx0$. EBO is unbounded and continuous, so ties are rare and acceptance becomes far more selective, reducing MNIST to $24.21\%$ in the same setting. The most severe case is FashionMNIST at $\alpha=0.1$, where both MSP and EBO collapse to chance level ($10.00\%$). Under mild heterogeneity, ReAct is the most fragile detector at $\rho=0$: with a fine-tuned backbone at $\alpha=1.0$ it reaches only $26.85\%$, $62.77\%$, and $56.44\%$ on CIFAR-10, SVHN, and Imagenette, which is below independent learning on CIFAR-10 ($63.07\%$, Supplementary Table~\ref{tab:sota_backbone_comparison}). In every such case, relaxing the operating point to $\rho=0.3$ recovers most of the lost accuracy (e.g., $71.00\%$, $88.29\%$, and $97.48\%$, respectively). A fully restrictive threshold is therefore rarely preferable.

\paragraph{Reduced sensitivity under mild heterogeneity.} For $\alpha\geq1.0$, the optimal operating point consistently lies at permissive values ($\rho=0.95$--$1.0$); however, the accuracy lost by deviating from this optimum is strongly dataset-dependent. On MNIST and FashionMNIST, every detector stays within $\approx 2$pp over $\rho\in[0.3,1.0]$; for example, FashionMNIST at $\alpha=100$ varies only between $87.26\%$ and $88.11\%$ with MSP. When client distributions cover most of the label space, many proxy samples are ID, and $\rho$ mainly determines whether the lowest-scoring proxy samples are retained in the ensemble label. Consequently, choosing a sub-optimal $\rho$ has only a minor effect on accuracy for these datasets. CIFAR-10 remains markedly more sensitive; for example, ReAct with a fine-tuned backbone at $\alpha=1.0$ improves steadily from $71.00\%$ at $\rho=0.3$ to $78.74\%$ at $\rho=1.0$. A plausible contributing factor is the higher inter-class similarity of CIFAR-10: low-scoring proxy samples then lie near ambiguous class boundaries, so their inclusion or exclusion alters the ensemble labels more substantially. Inter-class similarity alone, however, does not explain the trend, since SVHN has the lowest inter-class similarity yet remains more sensitive to $\rho$ than MNIST and FashionMNIST, indicating that the training regime and overall task difficulty also contribute.

\paragraph{Regime-imposed accuracy ceilings.} The training regime limits how much any choice of detector or threshold can achieve. With a frozen backbone, Fed-OOD never exceeds $47.22\%$ on CIFAR-10 or $35.59\%$ on SVHN across all $\alpha$, $\rho$, and detectors, whereas fine-tuning the same backbone reaches $79.91\%$ and $92.12\%$. The frozen ImageNet-1K features therefore form a representational bottleneck for these datasets, especially for digit images in SVHN, and filtering cannot overcome it. The opposite holds for Imagenette at $\alpha \approx0$: the frozen backbone reaches $95.63\%$, while the best fine-tuned configuration attains only $57.41\%$, a gap of nearly $38$ percentage points. This suggests that using a pretrained backbone from a distribution similar to the target task can mitigate the effect of severe data heterogeneity, since its frozen features already separate the target classes and do not depend on the client's restricted label coverage. When the pretraining and target domains differ, as for CIFAR-10 and SVHN, the backbone must instead be fine-tuned, which is effective only once clients hold sufficiently diverse local data ($\alpha\geq1.0$).

\section{Backbone training regime of the baseline FD methods}
Supplementary Table~\ref{tab:sota_backbone_comparison} lists the per-regime results across different state-of-the-art (SoTA) FD methods. With a frozen backbone, FedMD remains near chance on CIFAR-10 and SVHN up to $\alpha=1.0$ ($18.63\%$ and $18.54\%$). This is well below independent learning under the same regime ($47.55\%$ and $24.68\%$), whereas Fed-OOD attains $45.34\%$ and $31.64\%$ (Supplementary Table~\ref{tab:threshold_sweep}). For FedMD and Fed-OOD, fine-tuning the backbone matches or exceeds scratch training on SVHN once $\alpha\geq1.0$ (e.g., $92.34\%$ versus $91.12\%$ for FedMD at $\alpha=1.0$). In contrast, Selective-FD and EdgeFD lose substantial accuracy when switching from scratch training to fine-tuning on SVHN, dropping from $86.32\%$ to $70.31\%$ and from $86.90\%$ to $74.42\%$ at $\alpha=1.0$, with a similar gap at $\alpha=100.0$. Since density-ratio estimators are learned on a fixed view of local data with additional feature extraction for highly inter-class-overlapped samples, they do not track the changing representations of a fine-tuned backbone. Fed-OOD instead calibrates its ID threshold from the local model at every round. On Imagenette, the frozen backbone gives the best or near-best result for every method and every $\alpha$, and for $\alpha\geq0.1$ all FD methods lie within $\approx 2$pp. Under strict non-IID, however, FedMD reaches only $65.72\%$, compared with $96.71\%$ for Selective-FD, $96.98\%$ for EdgeFD, and $95.63\%$ for Fed-OOD. Even with strong pretrained features, competence-aware filtering of client votes remains necessary when local label spaces are disjoint.

\begin{table*}
\centering
\caption{Global Top-1 test accuracy (\%) of Fed-OOD across target TPR values \(\rho \in \{0.0, 0.3, 0.5, 0.7, 0.95, 1.0\}\) for the MSP, EBO, and ReAct scoring functions under strict non-IID (\(\alpha\approx0\)), strong non-IID (\(\alpha=0.1\)), weak non-IID (\(\alpha=1.0\)), and near-IID (\(\alpha=100\)) data. MNIST and FashionMNIST models are trained from scratch; CIFAR-10 and SVHN are additionally evaluated with an ImageNet-1K pretrained backbone that is either frozen (\texttt{FZ}) or fine-tuned (\texttt{FT}), and Imagenette with \texttt{FZ} and \texttt{FT} only. For each dataset and heterogeneity setting, bold marks the highest accuracy across all scoring functions, \(\rho\) values, and training regimes.}
\label{tab:threshold_sweep}
\resizebox{\textwidth}{!}{%
\begin{tabular}{c|cc|cccccc|cccccc|cccccc}
\toprule
\multirow[c]{2}{*}{\textbf{Dirichlet} (\boldmath$\alpha$\unboldmath)} & \multirow[c]{2}{*}{\textbf{Dataset}} & \multirow[c]{2}{*}{\textbf{Backbone}} & \multicolumn{6}{c|}{\textbf{MSP}} & \multicolumn{6}{c|}{\textbf{EBO}} & \multicolumn{6}{c}{\textbf{ReAct}} \\
\cmidrule(lr){4-9} \cmidrule(lr){10-15} \cmidrule(lr){16-21}
 & & & 0.0 & 0.3 & 0.5 & 0.7 & 0.95 & 1.0 & 0.0 & 0.3 & 0.5 & 0.7 & 0.95 & 1.0 & 0.0 & 0.3 & 0.5 & 0.7 & 0.95 & 1.0 \\
\midrule

\multirow[c]{12}{*}{$\approx 0$} & MNIST & scratch & 97.37 & 97.84 & 97.85 & 97.78 & 98.33 & \textbf{98.5} & 24.21 & 95.14 & 94.63 & 96.83 & 98.11 & 97.96 & 63.3 & 85.79 & 90.9 & 93.66 & 97.4 & 98.14 \\
\cmidrule(lr){2-21}
 & FashionMNIST & scratch & 45.14 & 72.94 & 80.93 & 84.24 & \textbf{86.89} & 85.15 & 24.49 & 73.36 & 79.83 & 76.83 & 78.96 & 77.5 & 86.72 & 85.89 & 83.8 & 82.12 & 80.16 & 80.13 \\
\cmidrule(lr){2-21}
 & \multirow[c]{3}{*}{CIFAR-10} & scratch & 11.62 & 17.47 & 12.87 & 13.03 & 14.46 & 17.21 & 11.76 & 12.56 & 17.02 & 12.67 & 10.62 & 12.56 & 14.04 & 13.59 & 13.65 & 13.14 & 11.09 & 10.75 \\
 & & FZ & 15.98 & 19.24 & 22.68 & 25.71 & 27.82 & \textbf{28.13} & 19 & 17.74 & 21.48 & 25.78 & 27.55 & 27.34 & 11.5 & 23.48 & 26.04 & 27.88 & 27.08 & 23.23 \\
 & & FT & 10.98 & 11.08 & 10.99 & 11.11 & 10.72 & 11.69 & 11.1 & 11.84 & 10.86 & 10.83 & 10.74 & 10.74 & 11.16 & 11.07 & 11.37 & 10.63 & 10.39 & 10.51 \\
\cmidrule(lr){2-21}
 & \multirow[c]{3}{*}{SVHN} & scratch & 18.75 & 16.07 & 20.41 & 29.85 & 21.23 & 33.12 & 17.25 & 16.61 & 23.94 & \textbf{66.64} & 60.06 & 38.1 & 17.35 & 15.22 & 16.74 & 17.54 & 17.06 & 15.63 \\
 & & FZ & 10.79 & 15.22 & 17.09 & 17.93 & 16.28 & 14.15 & 15.31 & 16.59 & 19.52 & 21.06 & 22.59 & 19.37 & 10.01 & 18.12 & 20.31 & 21.49 & 21.15 & 17.89 \\
 & & FT & 19.52 & 17.5 & 18.12 & 18.19 & 19.26 & 13.99 & 11.31 & 12.97 & 15.06 & 14.96 & 14.81 & 15.86 & 19.38 & 13.41 & 11.46 & 10.96 & 10.07 & 10.02 \\
\cmidrule(lr){2-21}
 & \multirow[c]{2}{*}{Imagenette} & FZ & 65.88 & 91.42 & 94.37 & \textbf{95.63} & 94.45 & 91.11 & 33.62 & 82.08 & 74.12 & 94.07 & 88.24 & 54.93 & 18.57 & 45.52 & 43.16 & 48.44 & 62.12 & 67.42 \\
 & & FT & 16.46	& 39.48	& 46.99 & 31.01 & 53.23	& 57.41 & 10.53	& 10.90	& 22.89	& 13.10	& 26.01	& 36.19 & 11.34	& 11.69	& 11.57	& 11.13	& 33.72	& 32.07 \\
\midrule

\multirow[c]{12}{*}{0.1} & MNIST & scratch & 96.89 & 96.9 & 98.29 & 98.22 & 98.38 & \textbf{98.58} & 52.93 & 91.65 & 96.94 & 97.44 & 98.24 & 98.41 & 87.36 & 96.58 & 97.76 & 98.08 & 98.51 & 98.52 \\
\cmidrule(lr){2-21}
 & FashionMNIST & scratch & 10 & 83.08 & 81.97 & 84.05 & \textbf{87.2} & 85.37 & 10 & 80.16 & 82.52 & 84.66 & 83.14 & 83.02 & 55.97 & 75.32 & 80.2 & 83.41 & 83.97 & 83.44 \\
\cmidrule(lr){2-21}
 & \multirow[c]{3}{*}{CIFAR-10} & scratch & 33.24 & 41.72 & 53.72 & 57.42 & 39.2 & 34.42 & 60.18 & 60.35 & \textbf{64.22} & 63.71 & 62.4 & 62.91 & 48.16 & 49.55 & 51.64 & 54.63 & 58.19 & 57.75 \\
 & & FZ & 29.06 & 39.42 & 40.34 & 40.34 & 38.3 & 35.09 & 29 & 37.67 & 37.5 & 38.29 & 37.4 & 34.9 & 17.7 & 36.78 & 37.36 & 37.43 & 38.48 & 37.03 \\
 & & FT & 49.13 & 30.88 & 34.28 & 39.35 & 39.05 & 34.55 & 48.19 & 35.75 & 26.08 & 31.66 & 37.66 & 36.8 & 21.84 & 42.19 & 46.52 & 47.64 & 46.75 & 46.87 \\
\cmidrule(lr){2-21}
 & \multirow[c]{3}{*}{SVHN} & scratch & 81.36 & 49.04 & 85.55 & 88.12 & \textbf{88.57} & 86.32 & 81.64 & 77.81 & 82.38 & 85.58 & 85.11 & 83.25 & 40.74 & 57.46 & 67.26 & 74.9 & 79.69 & 74.12 \\
 & & FZ & 15.94 & 25.88 & 26 & 25.35 & 22.25 & 19.37 & 16.56 & 24.18 & 24.62 & 25.29 & 22.11 & 19.14 & 14.23 & 23.07 & 23.74 & 24.73 & 23.78 & 22.32 \\
 & & FT & 71.31 & 18.48 & 28.04 & 72.85 & 71.7 & 78.52 & 74.81 & 72.99 & 68.34 & 77.68 & 87.03 & 84.13 & 20.9 & 60.96 & 68.1 & 69.18 & 62.77 & 60.24 \\
\cmidrule(lr){2-21}
 & \multirow[c]{2}{*}{Imagenette} & FZ & 88.44 & 96.91 & 97.45 & 97.76 & 97.79 & \textbf{97.80} & 97.40 & 95.49 & 97.05 & 97.37 & 97.57 & 97.46 & 45.86 & 96.93 & 97.38 & 97.09 & 97.15 & 96.50 \\
 & & FT & 74.36	& 95.62	& 96.14	& 96.33	& 96.74	& 96.64	& 81.15	& 93.16	& 91.07	& 93.96	& 96.42	& 96.09	& 20.67	& 95.57	& 96.37	& 96.60	& 95.11	& 92.91 \\
\midrule

\multirow[c]{12}{*}{1.0} & MNIST & scratch & 98.40 & 98.32 & 98.35 & 98.49 & 98.53 & 98.61 & 88.2 & 97.54 & 98.07 & 98.23 & 98.6 & 98.64 & 97 & 98.15 & 98.18 & 98.30 & 98.60 & \textbf{98.66} \\
\cmidrule(lr){2-21}
 & FashionMNIST & scratch & 86.38 & 86.14 & 86.87 & 87.17 & \textbf{87.59} & 87.23 & 76.33 & 85.44 & 86.21 & 87 & 87.28 & 87.15 & 84.2 & 86.22 & 86.73 & 86.89 & 87.26 & 87.33 \\
\cmidrule(lr){2-21}
 & \multirow[c]{3}{*}{CIFAR-10} & scratch & 68.44 & 46.05 & 53.82 & 63.27 & 70.04 & 72.47 & 72.57 & 71.54 & 72.68 & 72.76 & 73.29 & 74.22 & 71.04 & 72.86 & 73.67 & 74.1 & 74.89 & 75.25 \\
 & & FZ & 36.51 & 44.8 & 45.34 & 45.23 & 44.63 & 43.94 & 36.65 & 44.35 & 44.74 & 44.55 & 44.38 & 43.81 & 23.01 & 42.48 & 43.21 & 43.37 & 43.55 & 43.22 \\
 & & FT & 66.63 & 73 & 68.91 & 73.55 & 63.61 & 68.28 & 68.58 & 72.81 & 71.18 & 74.08 & 66.79 & 67.94 & 26.85 & 71 & 75.75 & 76.77 & 77.68 & \textbf{78.74} \\
\cmidrule(lr){2-21}
 & \multirow[c]{3}{*}{SVHN} & scratch & 88.02 & 87.66 & 88.74 & 89.3 & 89.19 & 89.96 & 89.94 & 87.15 & 88.38 & 88.99 & 89.42 & 89.90 & 88.91 & 88.9 & 89.22 & 89.3 & 89.4 & 89.67 \\
 & & FZ & 25.39 & 31.64 & 31.34 & 31.35 & 29.60 & 28.54 & 24.66 & 30.93 & 31.13 & 30.72 & 29.34 & 28.71 & 19.76 & 29.27 & 29.43 & 30.05 & 28.59 & 27.89 \\
 & & FT & 88.74 & 88.65 & 89.71 & 90.01 & 90.76 & 91.52 & 89.18 & 88.98 & 89.78 & 90.57 & 91.77 & 91.67 & 62.77 & 88.29 & 90.29 & 91.05 & 91.95 & \textbf{92.02} \\
\cmidrule(lr){2-21}
 & \multirow[c]{2}{*}{Imagenette} & FZ & 97.78 & 98.04	& 98.29	& 98.48	& 98.58	& \textbf{98.61}	& 98.56	& 98.08	& 98.32	& 98.50	& 98.57	& 98.59	& 96.13	& 98.16	& 98.37	& 98.47	& 98.51	& 98.57 \\
 & & FT & 96.03 & 97.57 & 97.76 & 97.84 & 97.88 & 97.85 & 95.69 & 97.50 & 97.67 & 97.81 & 97.85 & 97.82 & 56.44 & 97.48 & 97.74 & 97.83 & 97.90 & 97.83 \\
\midrule

\multirow[c]{12}{*}{100.0} & MNIST & scratch & 98.52 & 98.49 & 98.48 & 98.59 & 98.64 & 98.74 & 97.49 & 98.22 & 98.37 & 98.49 & 98.65 & \textbf{98.78} & 98.15 & 98.43 & 98.52 & 98.63 & 98.74 & 98.77 \\
\cmidrule(lr){2-21}
 & FashionMNIST & scratch & 87.28 & 87.26 & 87.48 & 87.60 & \textbf{88.11} & 88.08 & 83.33 & 86.65 & 87.17 & 87.71 & 87.99 & 87.83 & 87.07 & 87.45 & 87.49 & 87.64 & 87.93 & 87.99 \\
\cmidrule(lr){2-21}
 & \multirow[c]{3}{*}{CIFAR-10} & scratch & 71.16 & 68.16 & 62.78 & 67.90 & 72.84 & 73.45 & 73.86 & 73.33 & 74.13 & 74.45 & 74.4 & 73.88 & 72.5 & 74.91 & 75.21 & 75.66 & 76.43 & 76.71 \\
 & & FZ & 40.7 & 47.18 & 47.18 & 47.22 & 46.78 & 46.65 & 40.87 & 46.27 & 46.92 & 46.97 & 46.67 & 46.7 & 29.06 & 45.51 & 46.27 & 46.33 & 46.28 & 46.21 \\
 & & FT & 67.88 & 75.11 & 75.46 & 75.08 & 76.23 & 77.23 & 66.34 & 75.02 & 75.77 & 75.26 & 76.22 & 77.07 & 34.21 & 74.66 & 75.75 & 76.46 & 78.16 & \textbf{79.91} \\
\cmidrule(lr){2-21}
 & \multirow[c]{3}{*}{SVHN} & scratch & 88.98 & 88.28 & 88.91 & 89.40 & 89.35 & 90.14 & 90.58 & 88.11 & 88.81 & 89.13 & 89.64 & 90.1 & 88.08 & 89.53 & 89.18 & 89.56 & 89.86 & 90.04 \\
 & & FZ & 28.75 & 33.44 & 33.55 & 33.22 & 32.50 & 32.43 & 28.58 & 33.04 & 35.59 & 32.55 & 32.19 & 32.17 & 25.52 & 31.96 & 32.3 & 32.52 & 32.4 & 32.34 \\
 & & FT & 87.63 & 90.5 & 91.14 & 91.18 & 91.04 & 91.76 & 88.75 & 90.8 & 91.59 & 91.32 & 91.06 & 92.01 & 60.64 & 87.87 & 89.21 & 90.83 & 91.2 & \textbf{92.12} \\
\cmidrule(lr){2-21}
 & \multirow[c]{2}{*}{Imagenette} & FZ & 98.24 & 98.54 & 98.60 & 98.65 & 98.72 & 98.77 & 98.74 & 98.55 & 98.61 & 98.64 & 98.71 & \textbf{98.78} & 97.88 & 98.57 & 98.63 & 98.66 & 98.75 & 98.77 \\
 & & FT & 96.09	& 97.97	& 98.04	& 98.11	& 98.24	& 98.24 & 95.7 & 97.89 & 98.05 & 98.14 & 98.17 & 98.25 & 65.15 & 97.77 & 98.02 & 98.04 & 98.21 & 98.25 \\

\bottomrule
\end{tabular}
}
\end{table*}

\begin{table*}
\centering
\caption{Global Top-1 test accuracy (\%) of independent learning (IndLearn) and state-of-the-art (SoTA) FD methods across various benchmark image classification datasets, training backbones, and non-IID settings. Bold indicates the best result for each method across different training backbones. ($\dagger$) row is marked as a degenerate classification case.}
\label{tab:sota_backbone_comparison}
\vspace{1mm}
\begin{minipage}[t]{0.49\textwidth}
\centering


\textbf{(a) Strict Non-IID ($\alpha \approx 0$)}

\vspace{1mm}

\resizebox{\linewidth}{!}{%
\begin{tabular}{llccccc}
\toprule
\textbf{Method} & \textbf{Backbone} &
\textbf{MNIST} & \textbf{FashionMNIST} &
\textbf{CIFAR-10} & \textbf{SVHN} & \textbf{Imagenette} \\
\midrule

\multirow{3}{*}{IndLearn $\dagger$}
& scratch    & 10.00 & 10.00 & 10.00 & 10.00 & - \\
& FZ & - & - & 10.00 & 10.00 & 10.34 \\
& FT & - & - & 10.00 & 10.00 & 10.34 \\
\midrule

\multirow{3}{*}{FedMD}
& scratch    & \textbf{97.26} & \textbf{75.99} &
                 \textbf{11.66} & \textbf{14.35} & - \\
& FZ & - & - & 10.26 & 10.08 & \textbf{65.72} \\
& FT & - & - & 10.00 & 10.00 & 54.90 \\
\midrule

\multirow{3}{*}{Selective-FD}
& scratch    & \textbf{93.29} & \textbf{79.83} &
                 \textbf{32.20} & \textbf{58.49} & - \\
& FZ & - & - & 23.82 & 17.29 & \textbf{96.71} \\
& FT & - & - & 16.04 & 19.12 & 96.21 \\
\midrule

\multirow{3}{*}{EdgeFD}
& scratch    & \textbf{97.69} & \textbf{86.45} &
                 \textbf{63.09} & \textbf{85.12} & - \\
& FZ & - & - & 40.30 & 27.66 & 96.94 \\
& FT & - & - & 61.46 & 43.07 & \textbf{96.98} \\
\bottomrule
\end{tabular}%
}
\end{minipage}
\hfill
\begin{minipage}[t]{0.49\textwidth}
\centering
\textbf{(b) Strong Non-IID ($\alpha = 0.1$)}

\vspace{1mm}

\resizebox{\linewidth}{!}{%
\begin{tabular}{llccccc}
\toprule
\textbf{Method} & \textbf{Backbone} &
\textbf{MNIST} & \textbf{FashionMNIST} &
\textbf{CIFAR-10} & \textbf{SVHN} & \textbf{Imagenette} \\
\midrule

\multirow{3}{*}{IndLearn}
& scratch    & \textbf{45.02} & \textbf{45.16} & 25.93 & 35.72 & - \\
& FZ & - & - & 28.21 & 16.13 & \textbf{47.36} \\
& FT & - & - & \textbf{33.22} & \textbf{39.58} & 45.14 \\
\midrule

\multirow{3}{*}{FedMD}
& scratch    & \textbf{98.55} & \textbf{82.85} & 29.95 & 40.93 & - \\
& FZ & - & - & 11.25 & 10.65 & \textbf{98.33} \\
& FT & - & - & \textbf{30.13} & \textbf{84.79} & 97.47 \\
\midrule

\multirow{3}{*}{Selective-FD}
& scratch    & \textbf{97.93} & \textbf{83.01} & \textbf{59.80} &
                 \textbf{81.15} & - \\
& FZ & - & - & 37.10 & 21.86 & \textbf{97.91} \\
& FT & - & - & 44.21 & 35.51 & 96.78 \\
\midrule

\multirow{3}{*}{EdgeFD}
& scratch    & \textbf{98.53} & \textbf{82.94} & \textbf{57.16} &
                 \textbf{81.27} & - \\
& FZ & - & - & 32.89 & 19.61 & \textbf{96.90} \\
& FT & - & - & 35.47 & 37.69 & 95.98 \\
\bottomrule
\end{tabular}%
}
\end{minipage}

\vspace{3mm}


\begin{minipage}[t]{0.49\textwidth}
\centering
\textbf{(c) Weak Non-IID ($\alpha = 1.0$)}

\vspace{1mm}

\resizebox{\linewidth}{!}{%
\begin{tabular}{llccccc}
\toprule
\textbf{Method} & \textbf{Backbone} &
\textbf{MNIST} & \textbf{FashionMNIST} &
\textbf{CIFAR-10} & \textbf{SVHN} & \textbf{Imagenette} \\
\midrule

\multirow{3}{*}{IndLearn}
& scratch    & \textbf{93.35} & \textbf{80.05} & 49.15 & \textbf{78.57} & - \\
& FZ & - & - & 47.55 & 24.68 & \textbf{94.59} \\
& FT & - & - & \textbf{63.07} & 73.31 & 90.55 \\
\midrule

\multirow{3}{*}{FedMD}
& scratch    & \textbf{98.59} & \textbf{86.14} & 73.65 & 91.12 & - \\
& FZ & - & - & 18.63 & 18.54 & \textbf{98.59} \\
& FT & - & - & \textbf{75.50} & \textbf{92.34} & 98.13 \\
\midrule

\multirow{3}{*}{Selective-FD}
& scratch    & \textbf{98.44} & \textbf{86.84} & \textbf{68.35} & \textbf{86.32} & - \\
& FZ & - & - & 44.15 & 29.24 & \textbf{98.47} \\
& FT & - & - & 62.92 & 70.31 & 97.69 \\
\midrule

\multirow{3}{*}{EdgeFD}
& scratch    & \textbf{98.62} & \textbf{87.33} & 69.09 & \textbf{86.90} & - \\
& FZ & - & - & 43.45 & 28.87 & \textbf{98.57} \\
& FT & - & - & \textbf{70.03} & 74.42 & 97.86 \\
\bottomrule
\end{tabular}%
}
\end{minipage}
\hfill
\begin{minipage}[t]{0.49\textwidth}
\centering
\textbf{(d) Near-IID ($\alpha = 100.0$)}

\vspace{1mm}

\resizebox{\linewidth}{!}{%
\begin{tabular}{llccccc}
\toprule
\textbf{Method} & \textbf{Backbone} &
\textbf{MNIST} & \textbf{FashionMNIST} &
\textbf{CIFAR-10} & \textbf{SVHN} & \textbf{Imagenette} \\
\midrule

\multirow{3}{*}{IndLearn}
& scratch    & \textbf{97.37} & \textbf{85.74} & 57.99 & 87.18 & - \\
& FZ & - & - & 56.93 & 28.53 & \textbf{98.50} \\
& FT & - & - & \textbf{69.78} & \textbf{88.70} & 96.36 \\
\midrule

\multirow{3}{*}{FedMD}
& scratch    & \textbf{98.72} & \textbf{87.20} & 72.10 & 91.39 & - \\
& FZ & - & - & 42.99 & 30.14 & \textbf{98.77} \\
& FT & - & - & \textbf{77.75} & \textbf{92.81} & 98.41 \\
\midrule

\multirow{3}{*}{Selective-FD}
& scratch    & \textbf{98.71} & \textbf{87.64} & \textbf{69.48} & \textbf{86.74} & - \\
& FZ & - & - & 47.29 & 32.79 & \textbf{98.70} \\
& FT & - & - & 64.92 & 73.69 & 98.28 \\
\midrule

\multirow{3}{*}{EdgeFD}
& scratch    & \textbf{98.74} & \textbf{87.88} & 70.12 & \textbf{87.26} & - \\
& FZ & - & - & 47.05 & 32.79 & \textbf{98.73} \\
& FT & - & - & \textbf{74.09} & 76.14 & 98.37 \\
\bottomrule
\end{tabular}%
}
\end{minipage}

\end{table*}

\section{Ensemble label fidelity and proxy acceptance dynamics on FashionMNIST}
\label{subsec:appendix_fmnist_dynamics}
\begin{figure}[t]
    \centering
    \setlength{\tabcolsep}{1pt} 

    \begin{tabular}{@{}*{5}{c}@{}}

        \textbf{Client 1} &
        \textbf{Client 2} &
        \textbf{Client 4} &
        \textbf{Client 6} &
        \textbf{Ensemble Labels} \\
        [-1mm]

        \begin{subfigure}[b]{0.2\columnwidth}\centering\includegraphics[width=\linewidth]{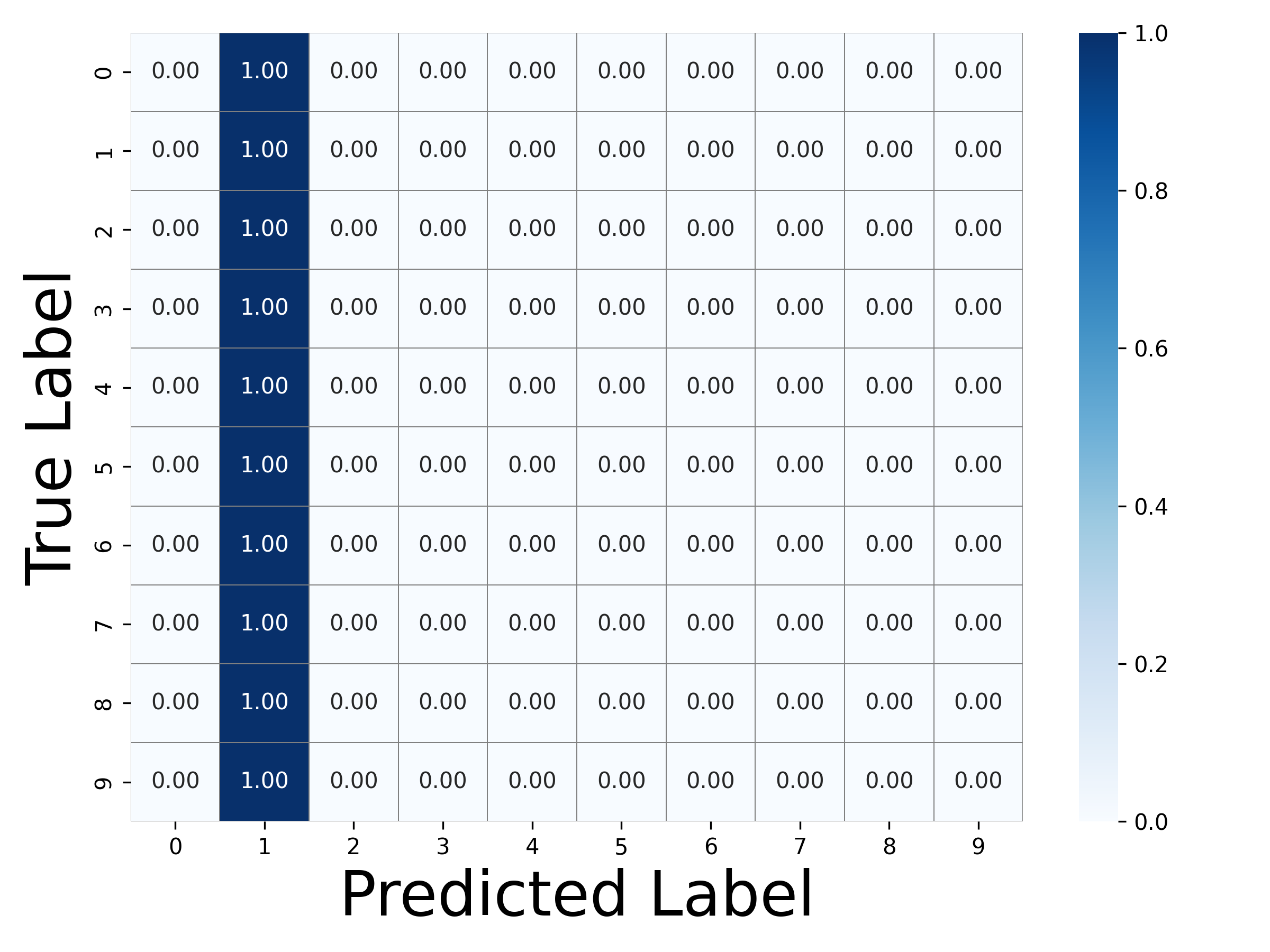}
        \end{subfigure}
        &
        \begin{subfigure}[b]{0.2\columnwidth}\centering\includegraphics[width=\linewidth]{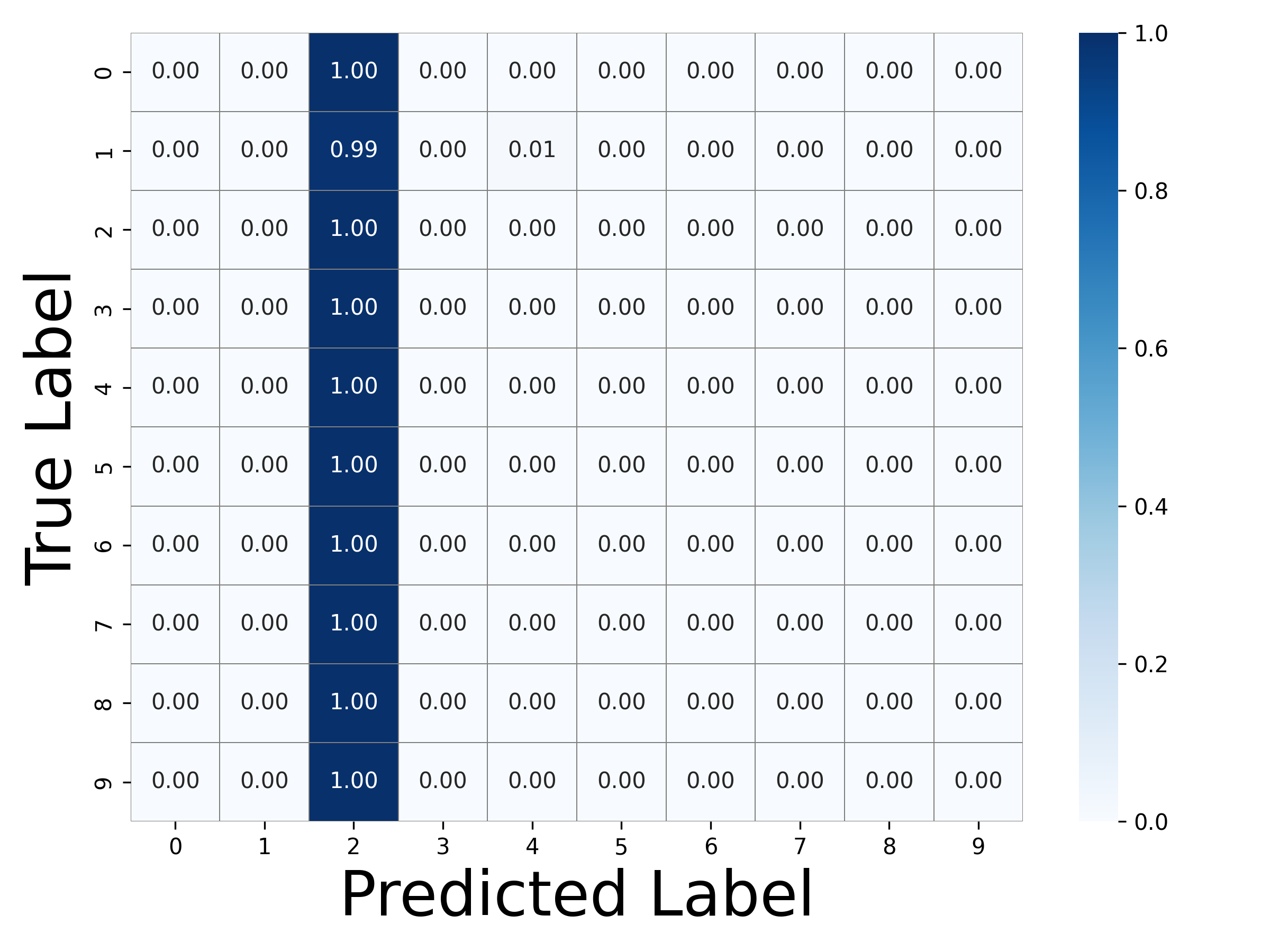}
        \end{subfigure}
        &
        \begin{subfigure}[b]{0.2\columnwidth}\centering\includegraphics[width=\linewidth]{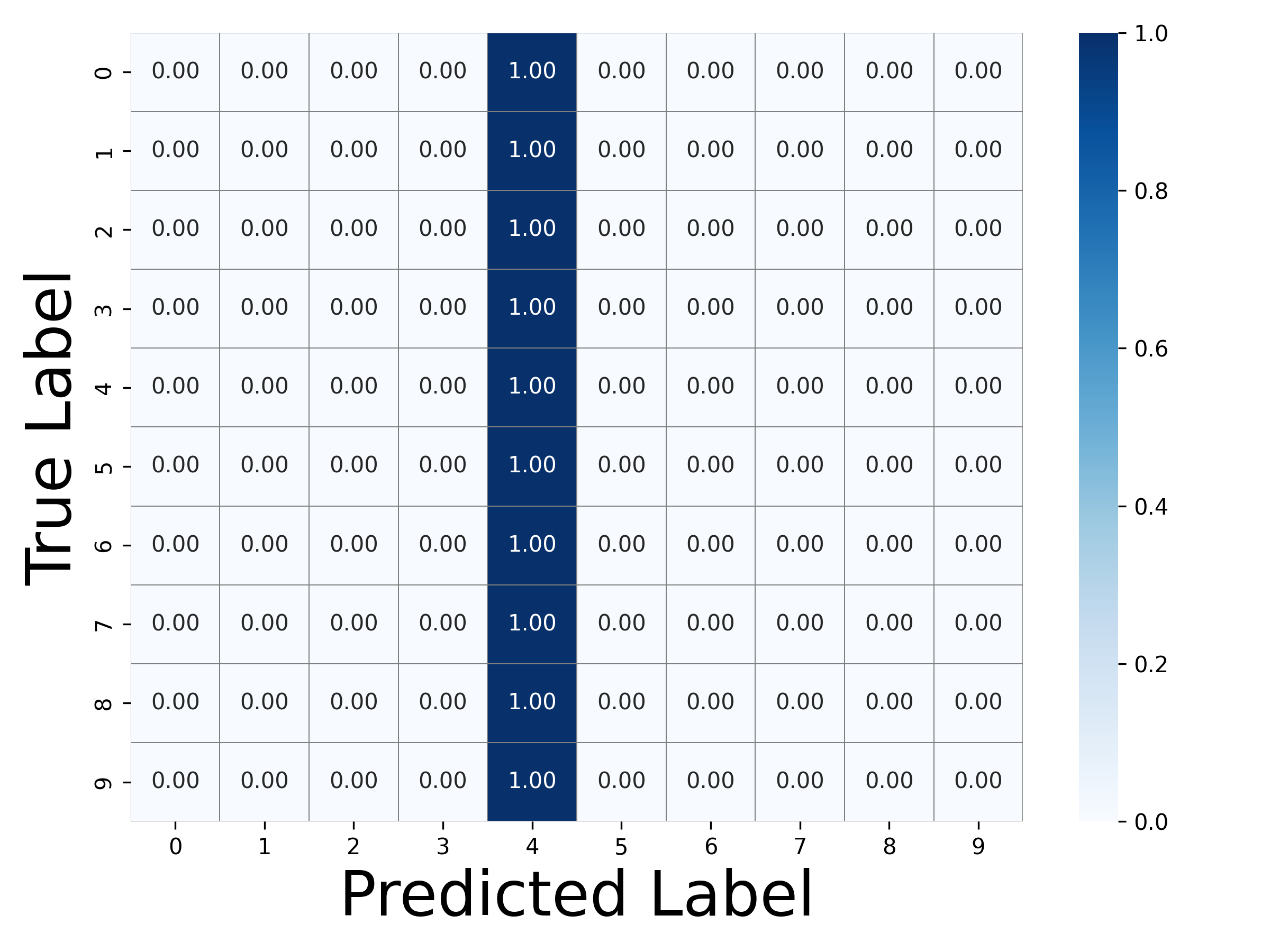}
        \end{subfigure}
        &
        \begin{subfigure}[b]{0.2\columnwidth}\centering\includegraphics[width=\linewidth]{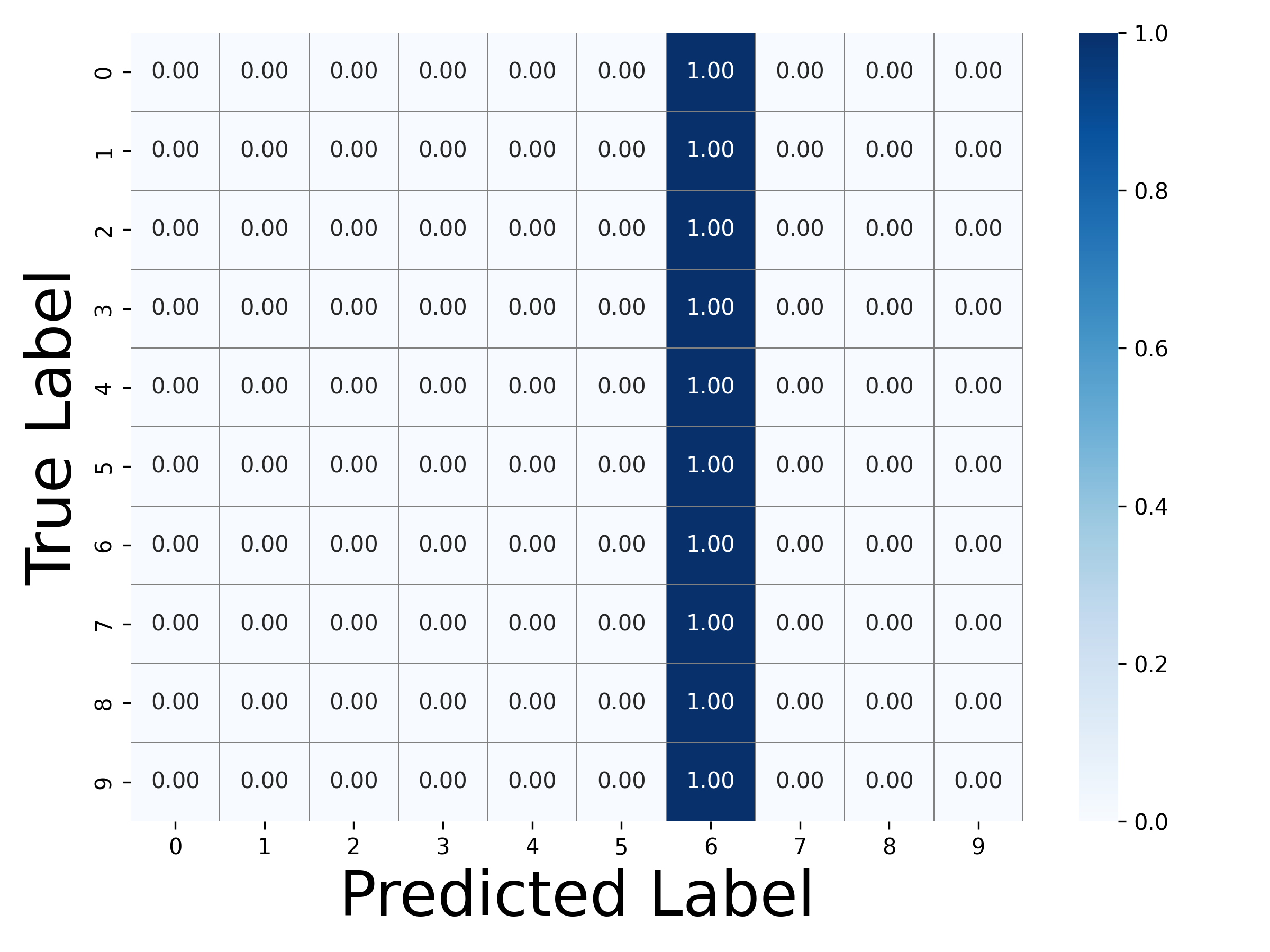}
        \end{subfigure}
        &
        \begin{subfigure}[b]{0.2\columnwidth}\centering\includegraphics[width=\linewidth]{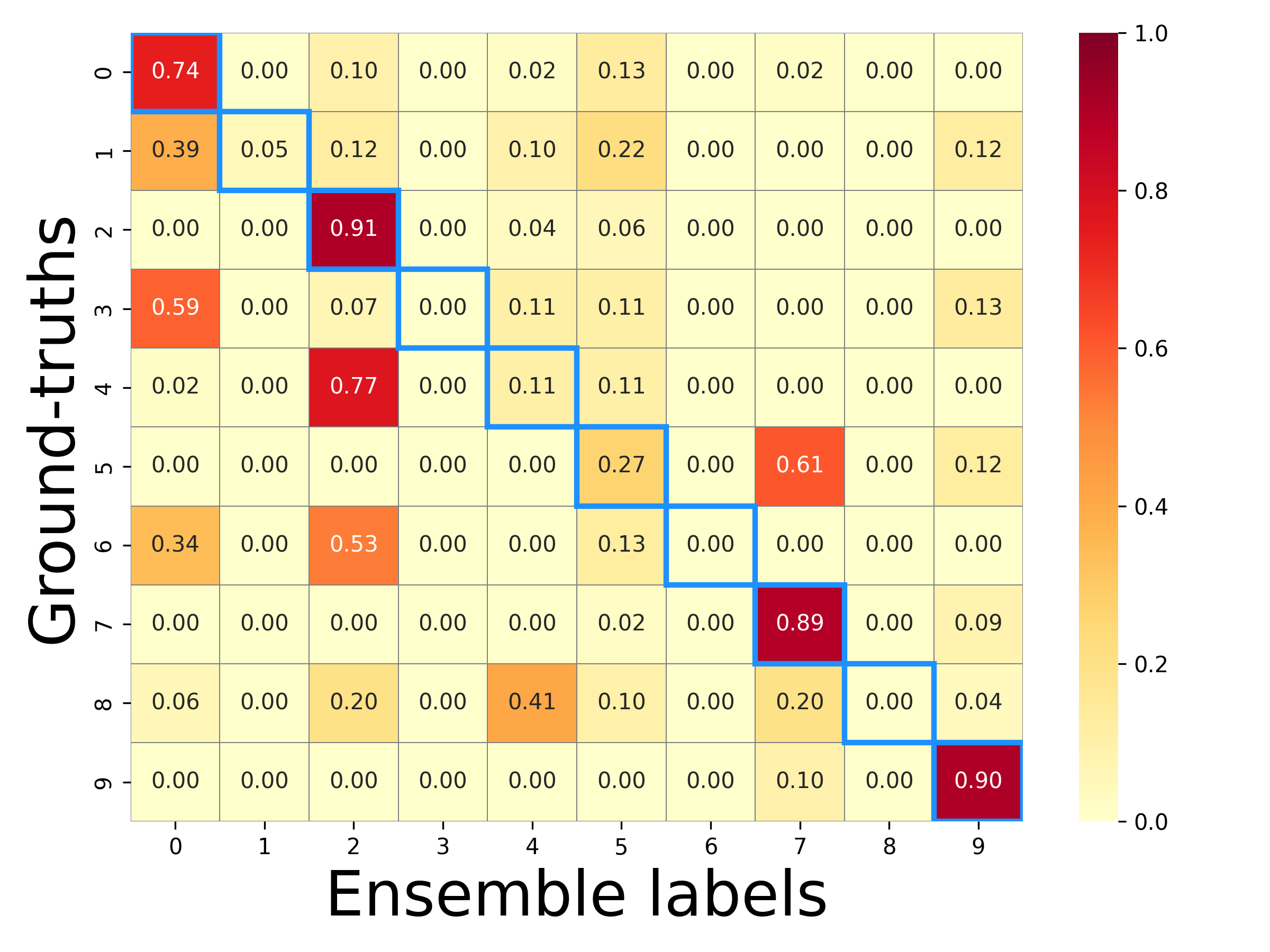}
        \end{subfigure}
        \\[1mm]

        \begin{subfigure}[b]{0.2\columnwidth}\centering\includegraphics[width=\linewidth]{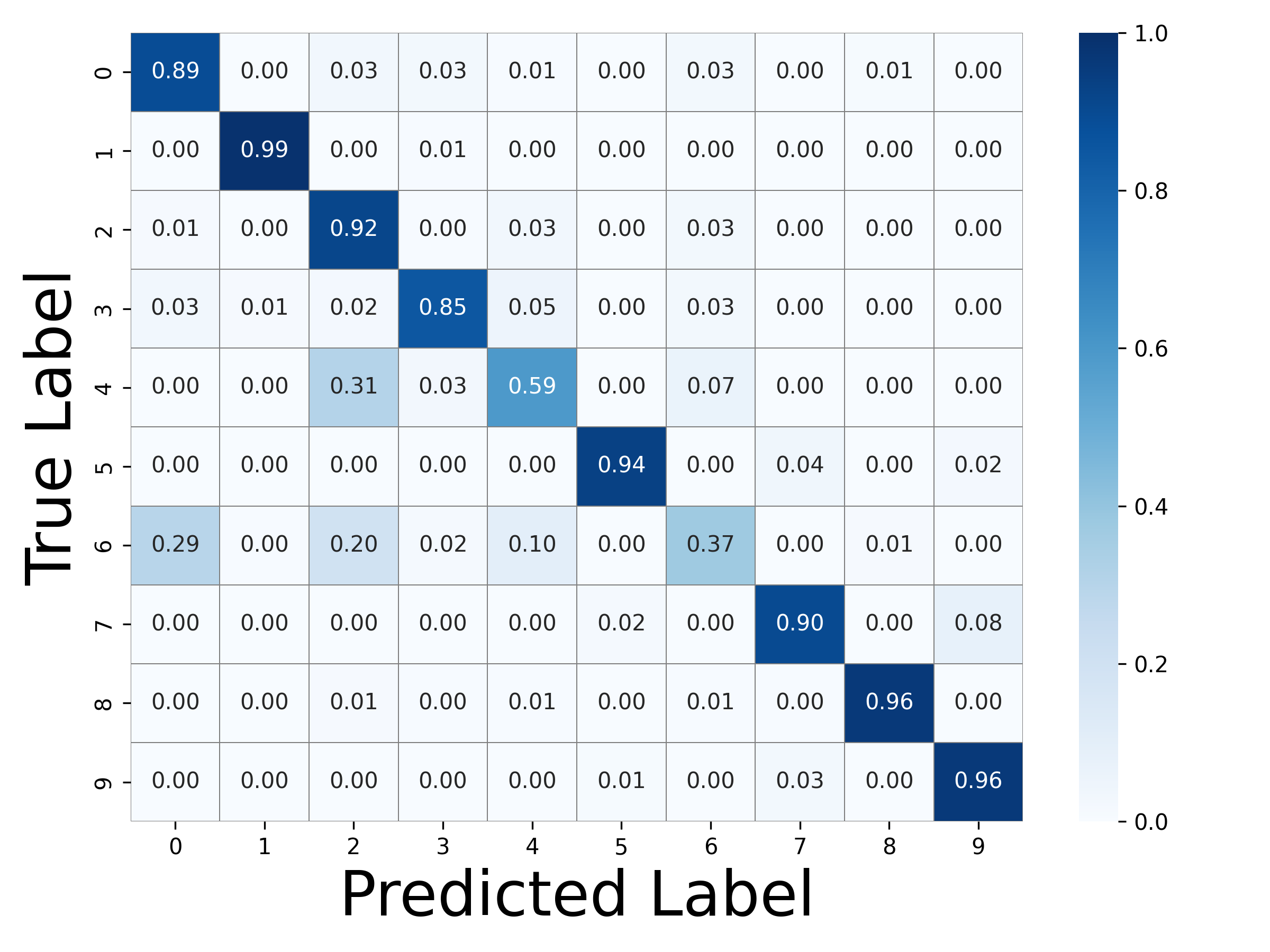}
        \end{subfigure}
        &
        \begin{subfigure}[b]{0.2\columnwidth}\centering\includegraphics[width=\linewidth]{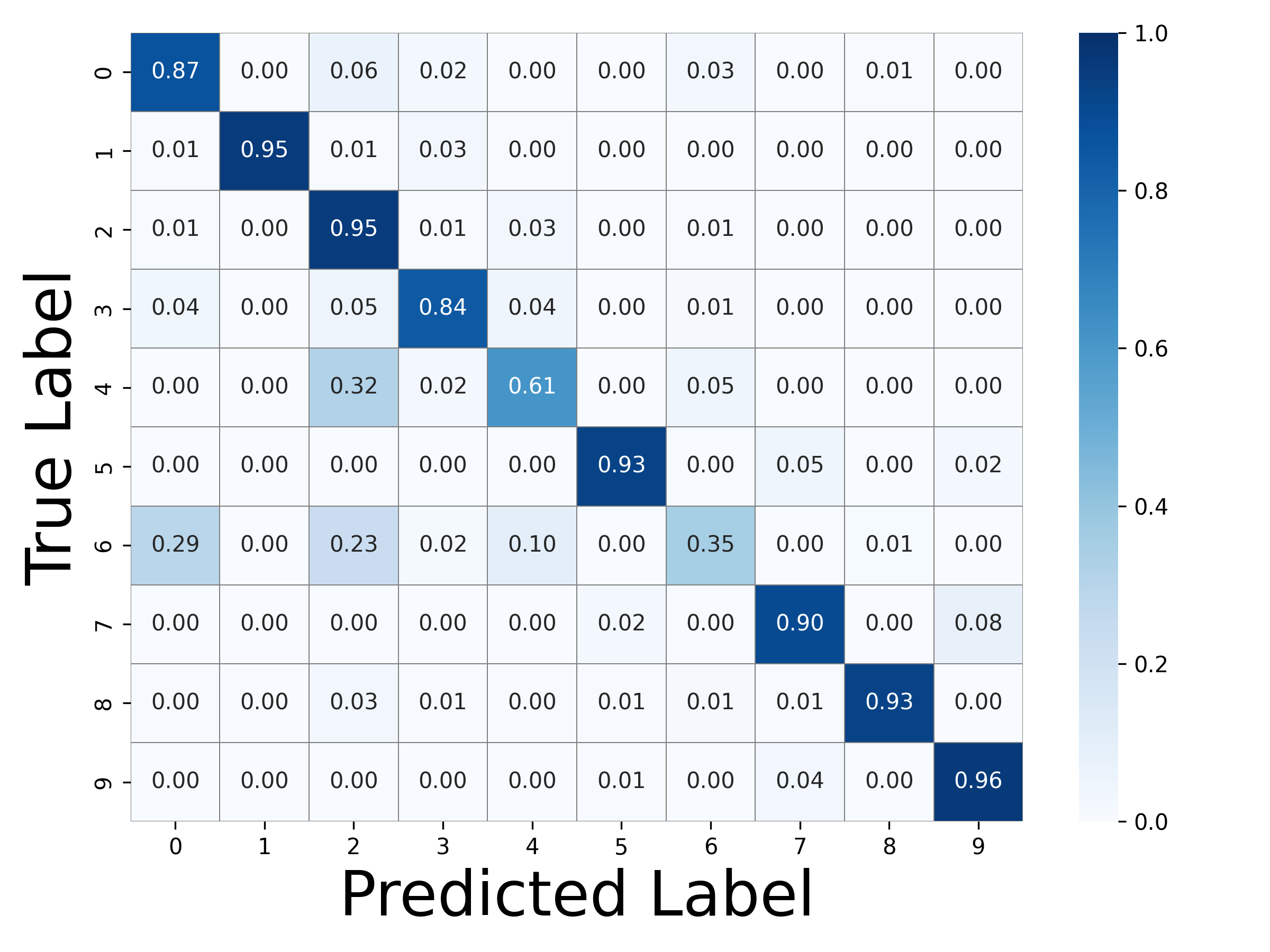}
        \end{subfigure}
        &
        \begin{subfigure}[b]{0.2\columnwidth}\centering\includegraphics[width=\linewidth]{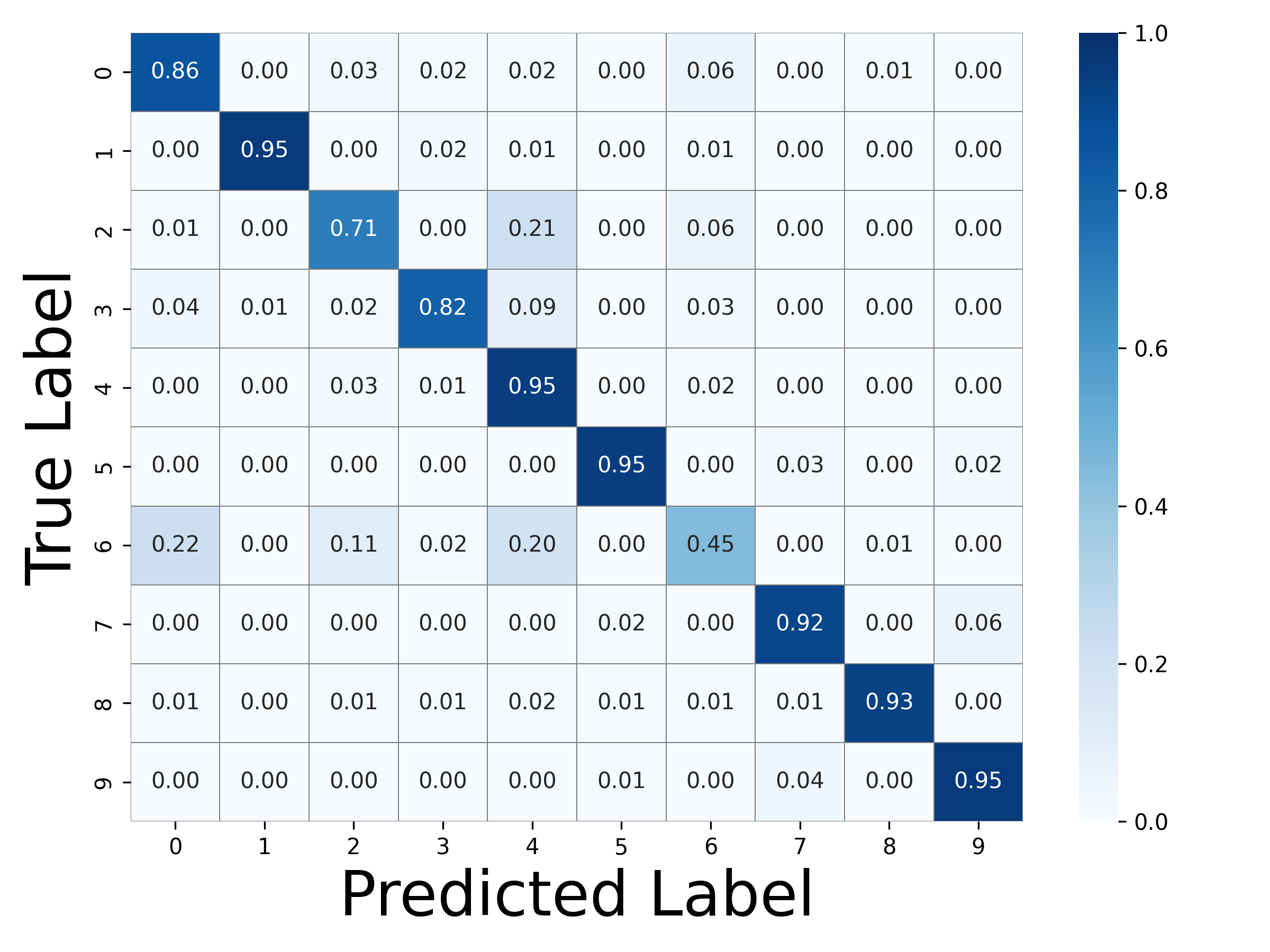}
        \end{subfigure}
        &
        \begin{subfigure}[b]{0.2\columnwidth}\centering\includegraphics[width=\linewidth]{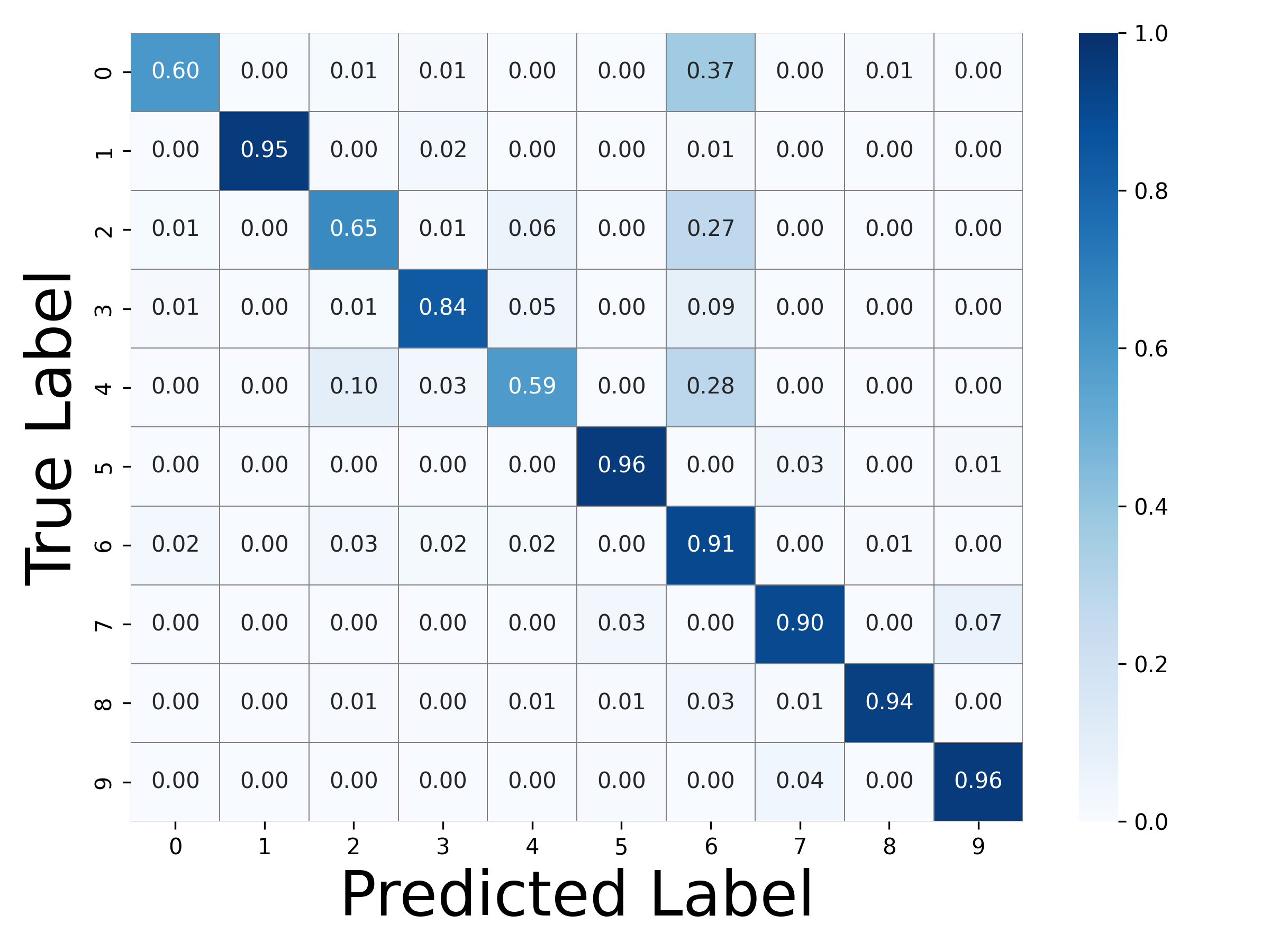}
        \end{subfigure}
        &
        \begin{subfigure}[b]{0.2\columnwidth}\centering\includegraphics[width=\linewidth]{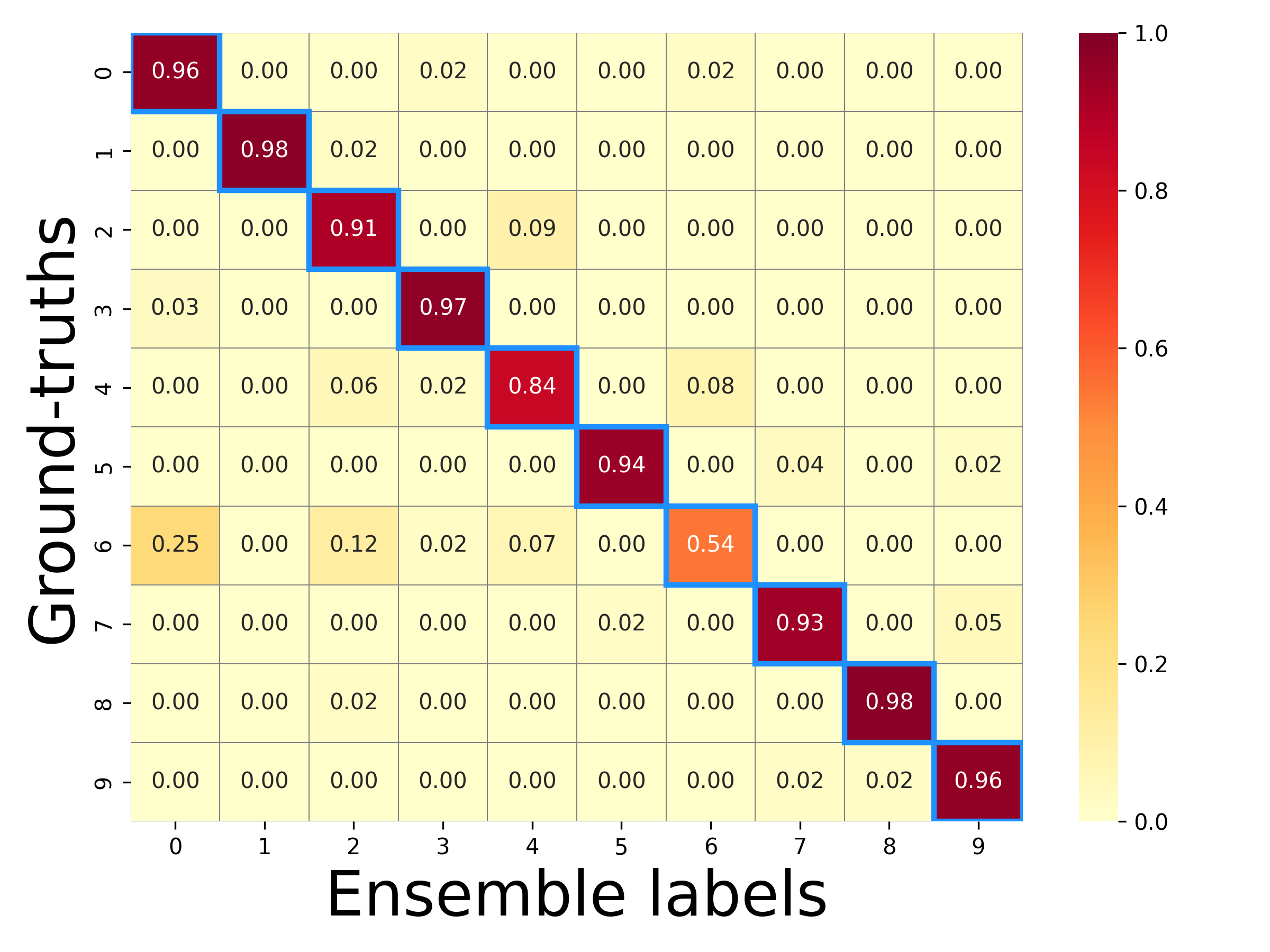}
        \end{subfigure}

    \end{tabular}

    \caption{Evolution of Fed-OOD clients at MSP@$\rho=0.95$ under the \texttt{scratch} training regime under strict non-IID ($\alpha \approx 0$) scenario for FashionMNIST. Rows 1 and 2 correspond to communication rounds 10 and 1000, respectively; columns 1 to 4 show the confusion matrices of clients 1, 2, 4, and 6, respectively. Column 5 corresponds to ensemble label fidelity compared against the ground truths of proxy samples for offline analysis only.}
    \label{fig:fmnist_client_ensemble_matrix}
\end{figure}

\begin{figure*}[t]
    \centering
    \includegraphics[width=\linewidth, trim={0 0 0.6cm 1cm},clip]{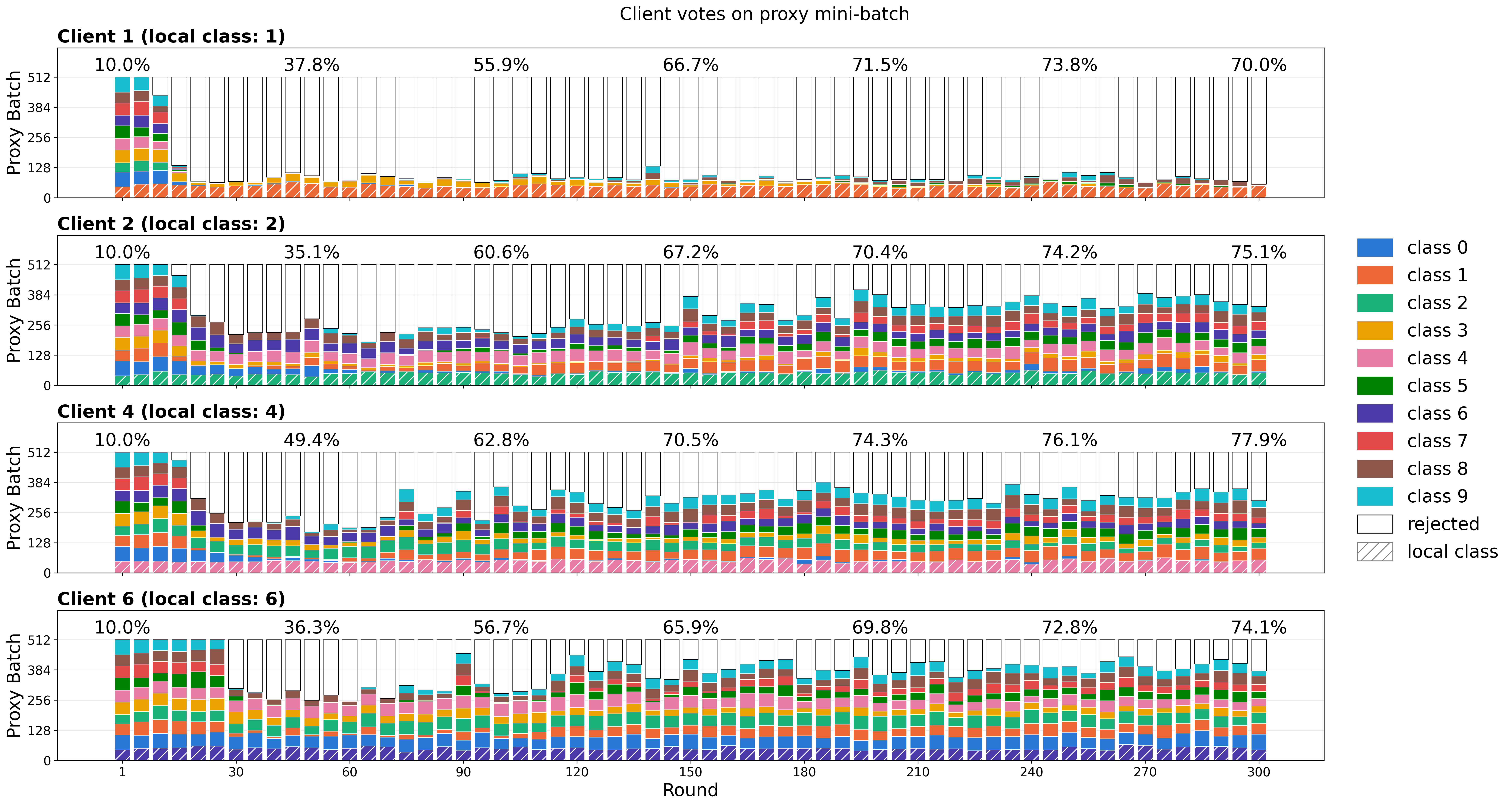}
    \caption{Evolution of client-side filtering in Fed-OOD at MSP@$\rho=0.95$ using \texttt{scratch} regime under strict non-IID ($\alpha \approx 0$) scenario for FashionMNIST. Each row represents clients 1, 2, 4, and 6 (top to bottom). Each bar corresponds to one proxy mini-batch (\num{512}) plotted with a step size of 5 communication rounds. Colored segments show accepted proxy samples; no color denotes rejected samples, and the hatched segment marks the client’s local class. Individual test accuracy is shown for every $50^{\text{th}}$ round above the stacked bar chart. Early multi-class acceptance reflects poor score calibration, whereas later non-local acceptance indicates knowledge acquired through distillation.}
    \label{fig:voting_fmnist}
\end{figure*}

Supplementary Figs.~\ref{fig:fmnist_client_ensemble_matrix} and~\ref{fig:voting_fmnist} extend the MNIST and CIFAR-10 analyses of the main
text to FashionMNIST under strict non-IID data. Supplementary Fig.~\ref{fig:fmnist_client_ensemble_matrix} shows that the early ensemble is not uniformly noisy but systematically biased: at round~\num{10}, the ensemble labels agree with the proxy ground truth for only a subset of classes, while proxy samples of the remaining classes are concentrated on a few visually similar classes rather than spread across the label space. This suggests that, early in training, clients whose local class resembles a proxy sample are confident enough to pass their ID thresholds and therefore dominate the ensemble label. By round~\num{1000}, the ensemble labels are largely diagonal, with residual confusion confined to a small number of visually similar classes, and the client confusion matrices inherit this same pattern. Distillation therefore transfers the ensemble's residual confusion to the clients. This confusion reflects an intrinsic difficulty of FashionMNIST rather than a failure of filtering: even independent learning under near-IID data reaches only 85.74\% (Supplementary Table~\ref{tab:sota_backbone_comparison}), and no method in any setting exceeds approximately 88\%.

Supplementary Fig.~\ref{fig:voting_fmnist} follows the three-stage pattern described for FashionMNIST. All clients initially accept nearly the entire proxy batch; this permissive stage lasts only a few rounds all clients, roughly 20-30. The round-10 ensemble in Supplementary Fig.~\ref{fig:fmnist_client_ensemble_matrix} therefore reflects votes from poorly calibrated clients. Throughout training, the local class is retained, as expected under $\rho=0.95$. Non-local acceptance then diverges: clients~2,~4, and 6 admit a broad mix of classes, whereas clients~1 remains conservative. Individual test accuracies rise from $10\%$ to $70.0$--$77.9\%$ by round 300. FashionMNIST thus lies between MNIST and CIFAR-10: rejection still dominates each batch, but non-local acceptance grows steadily.

\end{document}